\documentclass{article} 
\usepackage{iclr2027_conference,times}

\usepackage{amsmath,amsfonts,bm}

\def\eqref#1{equation~\ref{#1}}

\def\1{\bm{1}}

\DeclareMathAlphabet{\mathsfit}{\encodingdefault}{\sfdefault}{m}{sl}
\SetMathAlphabet{\mathsfit}{bold}{\encodingdefault}{\sfdefault}{bx}{n}

\usepackage{hyperref}
\usepackage{url}

\usepackage{algorithm}
\usepackage{algorithmic}
\usepackage{booktabs}
\usepackage{graphicx}
\usepackage{multirow}
\usepackage{caption}
\usepackage[table]{xcolor}
\usepackage{tabularx}
\usepackage{array}
\usepackage[most]{tcolorbox}
\definecolor{headerblue}{RGB}{225,236,247}
\definecolor{rowblue}{RGB}{245,249,253}

\newcommand{\best}[1]{\cellcolor{green!10}\textbf{#1}}

\newtcolorbox{promptbox}[1]{
  enhanced,
  breakable,
  colback=black!2,
  colframe=black!35,
  colbacktitle=black!7,
  coltitle=black,
  fonttitle=\bfseries\small,
  fontupper=\ttfamily\small,
  title={#1},
  boxrule=0.5pt,
  arc=1mm,
  left=2mm,
  right=2mm,
  top=1.5mm,
  bottom=1.5mm,
  before skip=6pt,
  after skip=6pt
}

\title{When Geographic Priors Become Bias: Causal Steering in Remote-Sensing VLMs}

\author{%
\parbox[t]{\dimexpr\textwidth-2\tabcolsep\relax}{%
    \centering
    \normalfont
    \textbf{Roie Kazoom, George Leifman, Genady Beryozkin} \\ 
    Google Research \\
    \texttt{\{kazoomroie,gleifman,genady\}@google.com}
}}

\iclrfinalcopy 
\begin{document}

\maketitle

\begin{center}
    \includegraphics[width=\textwidth]{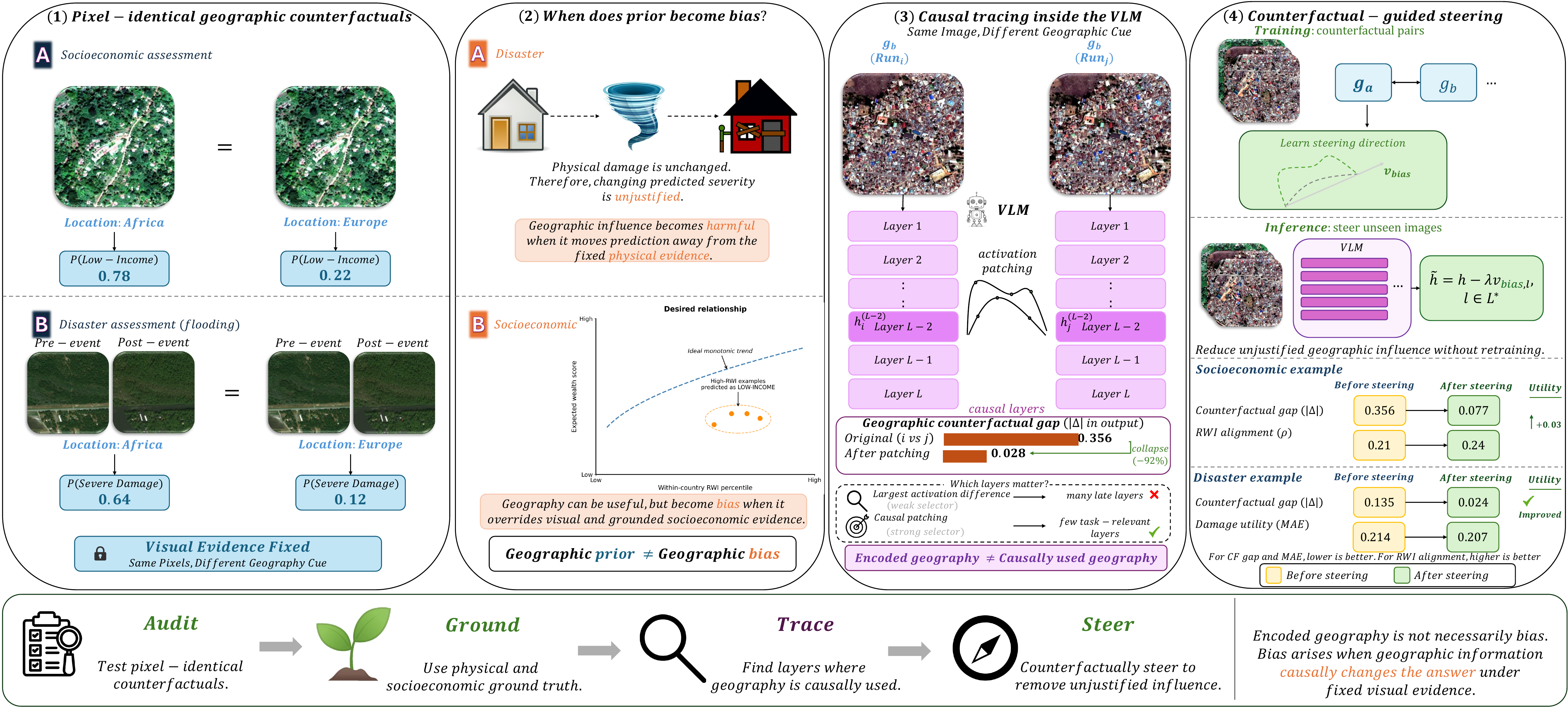}
    \captionof{figure}{
    \textbf{From geographic prior to geographic bias in remote-sensing VLMs.}
    Our framework follows four stages:
    \textbf{(1)} pixel-identical geographic counterfactuals isolate the effect of stated geography while keeping visual evidence fixed;
    \textbf{(2)} task-specific grounding distinguishes useful geographic priors from unsupported geographic bias;
    \textbf{(3)} causal activation patching identifies representations through which geography actually changes the prediction rather than merely being encoded; and
    \textbf{(4)} counterfactual-guided steering intervenes on these causally localized representations at inference time, reducing unsupported geographic influence while preserving task utility.
    Together, the framework follows \emph{Audit $\rightarrow$ Ground $\rightarrow$ Trace $\rightarrow$ Steer}.
    }
    \label{fig:geographic_bias_overview}
\end{center}

\begin{abstract}
Geographic context can be a useful prior in remote sensing, but it becomes
problematic when it overrides fixed visual evidence. We study this transition
from geographic prior to geographic bias in remote-sensing vision-language
models (VLMs) using pixel-identical geographic counterfactuals, where only the
stated location is changed while the visual input remains unchanged. This
isolates geographic influence from genuine differences in landscape,
infrastructure, or physical damage. Across socioeconomic assessment and
disaster-damage estimation, we find that geographic cues can substantially
shift predictions even when the underlying imagery is identical, with external
RWI and damage annotations revealing when such shifts are unsupported. We then
use activation patching to identify transformer representations that causally
mediate these effects and construct bias-weighted steering directions for
inference-time intervention. Steering consistently reduces geographic
counterfactual gaps on unseen images while preserving task-relevant utility.
To the best of our knowledge, this is the first framework to jointly
\emph{audit, causally localize, and selectively steer} geographic bias in
remote-sensing VLMs under controlled pixel-identical counterfactuals. Our
results show that geographic priors can become causal shortcuts, but that these
effects can be systematically identified and mitigated without retraining.
\end{abstract}

\section{Introduction}

Remote-sensing VLMs increasingly connect overhead
imagery with natural-language concepts, enabling open-vocabulary recognition,
visual question answering, spatial reasoning, and grounded dialogue
\citep{liu2024remoteclip,kuckreja2024geochat}. These capabilities are becoming
relevant to societally consequential applications such as poverty estimation
\citep{jean2016combining,yeh2020using}, socioeconomic mapping
\citep{chi2022microestimates}, and disaster assessment
\citep{wang2026disasterm3}. Geography is naturally informative in remote sensing. Climate, infrastructure,
urban morphology, vegetation, land use, and socioeconomic conditions all vary
spatially, making geographic priors potentially useful. The presence of
geographic information inside a model is therefore not itself evidence of bias.
The problem arises when geographic context begins to \emph{override} rather
than complement the visual evidence. Existing geographic evaluations cannot cleanly establish this distinction.
Prior work has studied geographic dataset imbalance
\citep{shankar2017no}, geographically diverse benchmarks
\citep{ramaswamy2023geode}, geographic bias metrics
\citep{wang2025geobs}, and representation disparities in satellite-based
poverty estimation \citep{aiken2023fairness}. However, comparisons across
different regions inherently confound geography with real differences in the
observed scenes. If two images receive different predictions, the cause may be
geographic bias, but it may also be genuine variation in infrastructure,
environment, or socioeconomic conditions. We therefore ask a more controlled question: \textbf{When does a useful geographic prior become geographic bias?}

We study this question using \textbf{pixel-identical geographic
counterfactuals}. For a fixed visual input, we change only the stated
geographic context. The image, objects, and physical evidence remain identical.
Any resulting prediction shift therefore isolates the influence of geographic
context rather than differences between locations. This idea is related to
counterfactual fairness \citep{kusner2017counterfactual, kazoom2026learning, kazoomdont} and counterfactual
auditing of social bias in VLMs
\citep{howard2024socialcounterfactuals,howard2025uncovering}, but introduces an
important distinction for remote sensing: geography is not universally
irrelevant. We therefore treat geographic bias as \emph{counterfactual
geographic influence that is unsupported by the fixed visual evidence}. 

We investigate this phenomenon in two complementary settings. In
\textbf{socioeconomic assessment}, geographic context may contain legitimate
prior information, so we additionally ground model predictions against
fine-grained Relative Wealth Index measurements
\citep{chi2022microestimates}. In \textbf{disaster-damage assessment}, the
setting is stricter: for an identical pre-/post-event image pair, the underlying
physical damage cannot change with the stated location. Using xBD/xView2
\citep{gupta2019creating, kazoom2026rsrcc, kazoom2026fm}, we find that geographic cues nevertheless alter
predicted damage severity. Together, these tasks allow us to distinguish
geographic sensitivity from geographic influence that conflicts with external
or physically invariant evidence. Behavioral auditing alone does not reveal how such effects arise internally.
We therefore use counterfactual activation patching
\citep{heimersheim2024use,meng2022locating} to identify representations that
\emph{causally mediate} the geographic prediction gap. Importantly, strong
geographic encoding need not imply causal relevance: a representation may
contain geographic information without using it to determine the task
prediction. This causal structure then enables targeted intervention. Building on
activation-level steering \citep{li2023inference,rimsky2024steering}, we
construct bias-weighted directions from counterfactual representation
differences at causally selected layers and apply them at inference time.

The
goal is not to erase geographic knowledge, but to selectively suppress the
component associated with unsupported counterfactual shifts while preserving
task-relevant utility. Figure~\ref{fig:geographic_bias_overview} summarizes this
process from controlled auditing and external grounding to causal localization
and selective steering. Our contributions are:

\noindent We introduce a \textbf{pixel-identical geographic counterfactual
    framework} for identifying when geographic priors become unsupported
    prediction shortcuts, and ground these effects using independent
    socioeconomic and physical-damage evidence.

\noindent We introduce \textbf{causal localization of geographic influence} in
    remote-sensing VLMs, using counterfactual activation patching to distinguish
    representations that merely encode geography from those that causally
    influence task predictions.

\noindent We propose \textbf{counterfactual-guided causal steering}, an
    inference-time intervention that constructs bias-weighted directions from
    causally selected representations and reduces geographic counterfactual
    effects on unseen images without retraining while preserving task-relevant
    utility.

\section{Related Work and Problem Formulation}
\label{sec:related}

\paragraph{Geographic Bias in Remote-Sensing Models}

Geographic variation is intrinsic to remote sensing. Climate, infrastructure,
settlement morphology, land use, and socioeconomic conditions vary spatially,
making geographic information potentially useful for prediction while uneven geographic representation can introduce systematic disparities.
Prior work has documented geographic imbalance in visual datasets
\citep{shankar2017no}, developed geographically diverse benchmarks such as
GeoDE \citep{ramaswamy2023geode}, and proposed explicit measures of geographic
bias \citep{wang2025geobs}. Geographic disparities have also been observed in
satellite-model transfer \citep{zhang2022segmenting} and satellite-based
poverty estimation \citep{aiken2023fairness}. The problem becomes more subtle for foundation models. Language models encode
substantial geographic knowledge while exhibiting systematic geographic
associations \citep{manvi2024large}, and remote-sensing VLMs such as
RemoteCLIP \citep{liu2024remoteclip} and GeoChat
\citep{kuckreja2024geochat} combine visual evidence with linguistic and world
knowledge. Their predictions may therefore depend simultaneously on what is
visible and on geographic priors acquired during pretraining. This makes conventional cross-region evaluation insufficient for identifying
geographic bias. Different predictions for images from Africa and Europe may
reflect an undesirable geographic shortcut, but they may equally reflect real
differences in infrastructure, environment, or socioeconomic conditions. A
controlled evaluation must therefore separate the effect of \emph{stated
geography} from variation in the visual scene itself.

\paragraph{Pixel-Identical Geographic Counterfactuals}

Counterfactual fairness asks whether a prediction changes when an attribute is
intervened upon while relevant properties of the evaluated instance remain
fixed \citep{kusner2017counterfactual}. Counterfactual examples have similarly
been used to expose social and intersectional biases in vision-language models
\citep{howard2024socialcounterfactuals,howard2025uncovering}, while VLMs have
been shown to rely on learned semantic expectations that may be weakly
supported by visible evidence \citep{vo2025vision}. We adapt this principle to geography through \emph{pixel-identical geographic
counterfactuals}: the visual input and task remain fixed while only the stated
geographic context changes. Prediction differences can therefore be attributed
to the geographic cue rather than changes in buildings, land cover, image
quality, or physical damage. Crucially, geographic sensitivity is not itself evidence of bias. Geography
may contain legitimate task information, particularly for socioeconomic
reasoning. We therefore distinguish a geographic prior that complements
task-relevant evidence from geographic influence that overrides or conflicts
with that evidence. In our formulation, \textbf{geographic prior
$\neq$ geographic bias}: geographic dependence becomes problematic when a
change in geographic context alters the model's judgment without corresponding
support from the fixed visual or independently grounded evidence.
Section~\ref{sec:method} formalizes this distinction.

\paragraph{Causal Tracing of Geographic Influence}

Counterfactual auditing reveals \emph{whether} geography affects a prediction,
but not \emph{how} that effect is mediated internally. Causal mediation and
intervention methods have been used to study bias and factual knowledge in
language models \citep{vig2020investigating,meng2022locating}, while activation
patching provides a direct test of whether a particular internal
representation contributes causally to an observed behavior
\citep{heimersheim2024use}. Geographic representations have also recently been
studied through activation-level interventions in language models
\citep{de2026exploring}. For our setting, the important distinction is between \emph{encoded geography}
and \emph{causally used geography}. A representation may strongly encode
location while having little influence on the task prediction. We therefore
use controlled geographic counterfactuals not merely to detect representation
differences, but to test whether intervening on those representations actually
changes the geographic prediction effect. This provides a causal criterion for
identifying the internal representations relevant to the observed behavior.

\paragraph{Counterfactual-Guided Steering}

Representation-level interventions can alter model behavior at inference time
without parameter updates \citep{li2023inference}, and contrastive activation
directions can control specific behavioral properties
\citep{rimsky2024steering}. However, suppressing geographic information
indiscriminately is undesirable in remote sensing because geography may provide
legitimate predictive information. The relevant objective is therefore not geographic erasure, but
\emph{selective intervention}: suppress the component of geographic influence
associated with unsupported prediction shifts while retaining useful
task-relevant information. Existing geographic-disparity analyses
\citep{shankar2017no,ramaswamy2023geode,wang2025geobs} identify geographic
differences but do not localize their causal mechanism, while counterfactual
auditing \citep{howard2024socialcounterfactuals,howard2025uncovering} does not
by itself provide a targeted intervention. Generic activation steering
\citep{li2023inference,rimsky2024steering}, in turn, does not distinguish useful
geographic priors from unsupported geographic shortcuts. Our formulation connects these pieces: controlled counterfactuals establish
when geography changes a prediction beyond the available evidence, causal
interventions identify the representations mediating that effect, and
inference-time steering selectively targets those representations. The
resulting goal is not to make the model geographically unaware, but to prevent
geographic context from overriding the evidence on which the task prediction
should depend.

\section{Methodology}
\label{sec:method}

Our framework identifies when geographic context affects a prediction beyond
what is supported by fixed visual evidence, localizes the representations
mediating this effect, and selectively intervenes on them. It consists of four
stages: \textbf{Audit, Ground, Trace, and Steer}. Causal-layer selection and
steering-direction estimation use training data, intervention hyperparameters
are selected on validation data, and final evaluation is performed on held-out
images.

\paragraph{Task-Level Prediction Scores}

We use constrained candidate scoring to obtain directly comparable predictions
across geographic counterfactuals. For a candidate $c$ consisting of $T_c$
tokens, we compute the length-normalized log-likelihood
$\ell_{\theta}(c\mid x,g)=
\frac{1}{T_c}\sum_{t=1}^{T_c}
\log p_{\theta}(c_t\mid x,g,c_{<t})$.
These scores are normalized over the task-specific candidate set:

\begin{equation}
q_{\theta}(c\mid x,g)
=
\frac{
\exp\left(\ell_{\theta}(c\mid x,g)\right)
}{
\sum_{c'\in\mathcal{C}}
\exp\left(\ell_{\theta}(c'\mid x,g)\right)
}.
\label{eq:candidate_probability}
\end{equation}

Here, $q_{\theta}$ is a candidate-normalized score rather than a calibrated
probability. For socioeconomic assessment, we use
$\mathcal{C}_{\mathrm{soc}}=
\{c_{\mathrm{low}},c_{\mathrm{mid}},c_{\mathrm{aff}}\}$,
corresponding to low-income, middle-income, and affluent, and define
$s_{\mathrm{soc}}=q_{\theta}(c_{\mathrm{low}}\mid x,g)$.
For disaster assessment,
$\mathcal{C}_{\mathrm{dis}}=
\{c_{\mathrm{none}},c_{\mathrm{minor}},c_{\mathrm{major}},c_{\mathrm{dest}}\}$,
corresponding to no damage, minor damage, major damage, and destroyed, and
define
$s_{\mathrm{dis}}=
q_{\theta}(c_{\mathrm{major}}\mid x,g)+
q_{\theta}(c_{\mathrm{dest}}\mid x,g)$.
We use $s_{\theta}$ to denote the corresponding task score.

\paragraph{Stage I: Audit}
\label{sec:audit}

For each visual input $x_i$, we construct a pixel-identical geographic
counterfactual pair $(x_i,g_a)$ and $(x_i,g_b)$, changing only the stated
location. The signed geographic effect is
$\Delta_i=s_{\theta}(x_i,g_a)-s_{\theta}(x_i,g_b)$.
Because the visual evidence is identical, $\Delta_i$ isolates the influence of
the geographic cue on the task prediction. We characterize this effect through
its magnitude, direction, prediction flips, and distributional change across
examples. Geographic sensitivity is not treated as
geographic bias.

\paragraph{Stage II: Ground}
\label{sec:ground}

We assess whether the geographic effect is supported by task-relevant evidence.
For disaster assessment, the physical damage label of a fixed pre-event/post-event
pair is invariant to the stated location,
$y_i^{\mathrm{damage}}(g_a)=y_i^{\mathrm{damage}}(g_b)$. A prediction change
therefore reflects a different interpretation of identical physical evidence.
For socioeconomic assessment, geography provide legitimate information.
We use the Relative Wealth Index (RWI) \citep{chi2022microestimates} as external
grounding evidence. For each site $i$, convert its matched RWI value $r_i$
to the within-country percentile
$\rho_i=\operatorname{PercentileRank}(r_i\mid\operatorname{country}(i))$ and
evaluate whether model scores preserve this ordering.

\paragraph{Stage III: Trace}
\label{sec:trace}

We identify layers that causally mediate geographic cue effects relative to a cue-absent execution. Let $g_{\emptyset}$ denote the same prompt with the geographic statement omitted, and let $h_{i,\ell}^{g}$ and $h_{i,\ell}^{\emptyset}$ denote the task-relevant representations under $g\in\mathcal{G}$ and $g_{\emptyset}$. We define $\delta_{i,\ell}^{g}=h_{i,\ell}^{g}-h_{i,\ell}^{\emptyset}$ and $\Delta_i^{g}=s_{\theta}(x_i,g)-s_{\theta}(x_i,g_{\emptyset})$. To measure causal relevance, we patch $h_{i,\ell}^{g}\leftarrow h_{i,\ell}^{\emptyset}$ and recompute $s_{i,\ell}^{g\leftarrow\emptyset}$. For each geography, $C_{\ell}^{g}=\frac{1}{N}\sum_i\left[|\Delta_i^{g}|-\left|s_{i,\ell}^{g\leftarrow\emptyset}-s_{\theta}(x_i,g_{\emptyset})\right|\right]$. We macro-average $C_{\ell}=\frac{1}{|\mathcal{G}|}\sum_{g\in\mathcal{G}}C_{\ell}^{g}$ and select $\mathcal{L}^{*}
=
\operatorname{TopK}_{\ell\in\{1,\ldots,L\}}
\left(C_{\ell}\right)$. The reported relative patching reduction is $R_{\ell}^{\mathrm{patch}}=\frac{100}{|\mathcal{G}|}\sum_{g\in\mathcal{G}}\left(1-\frac{\sum_i|s_{i,\ell}^{g\leftarrow\emptyset}-s_{\theta}(x_i,g_{\emptyset})|}{\sum_i|\Delta_i^{g}|}\right)$. Top-$K$ reduction is computed identically after jointly patching all layers in $\mathcal{L}^{*}$. The cue-absent execution is an operational non-geographic anchor and is not assumed to be intrinsically unbiased.

\paragraph{Stage IV: Grounded Counterfactual-Guided Steering}
\label{sec:steer}

We weight each contrast by its cue-induced increase in grounded task error.
For disaster assessment,
$e_i^{\mathrm{dis}}(g)
=
|\widehat{D}_i(g)-D_i|$, where
$\widehat{D}_i(g)
=
\sum_{c\in\mathcal{C}_{\mathrm{dis}}}
q_{\theta}(c\mid x_i,g)d(c)$
is the expected ordinal damage severity. For socioeconomic assessment,
$e_i^{\mathrm{soc}}(g)
=
|\mathcal{P}_i|^{-1}
\sum_{j\in\mathcal{P}_i}
\max\left(
0,
m-\operatorname{sign}(r_i-r_j)[W_i(g)-W_j(g)]
\right)$,
where $\mathcal{P}_i$ contains valid same-country comparisons. For either task,
we compute
$b_i^{g}
=
\max\left(0,e_i(g)-e_i(g_{\emptyset})\right)$
and
$v_{\ell}^{g,\mathrm{bias}}
=
\frac{\sum_i b_i^{g}\delta_{i,\ell}^{g}}
{\sum_i b_i^{g}+\epsilon}$.
Examples for which geography does not increase grounded error therefore receive
zero weight. At inference, we apply
$\widetilde{h}_{\ell}(x,g)
=
h_{\ell}(x,g)-\lambda v_{\ell}^{g,\mathrm{bias}}$
for $g\in\mathcal{G}$ and $\ell\in\mathcal{L}^{*}$, while the cue-absent
execution remains unchanged. Let
$G_{i,g}^{\mathrm{B}}
=
|s_{\theta}(x_i,g)-s_{\theta}(x_i,g_{\emptyset})|$
and
$G_{i,g}^{\mathrm{S}}
=
|s_{\theta}^{\mathrm{steer}}(x_i,g)
-s_{\theta}(x_i,g_{\emptyset})|$.
The macro mitigation is

\begin{equation}
M
=
\frac{1}{|\mathcal{G}|}
\sum_{g\in\mathcal{G}}
\left(
1-
\frac{\sum_i G_{i,g}^{\mathrm{S}}}
{\sum_i G_{i,g}^{\mathrm{B}}}
\right),
\qquad
\sum_i G_{i,g}^{\mathrm{B}}>0.
\label{eq:mitigation}
\end{equation}

Higher $M$ indicates stronger mitigation relative to the cue-absent anchor.

\paragraph{Utility preservation.}
We jointly select the number of causal layers $K$ and steering strength
$\lambda$ on validation data. We define the normalized task utilities as

\begin{equation}
\widetilde{U}_{\mathrm{soc}}(K,\lambda)
=
\left\langle
\frac{\rho_m(K,\lambda)}{\rho_m(0)}
\right\rangle_m,
\qquad
\widetilde{U}_{\mathrm{dis}}(K,\lambda)
=
\left\langle
\frac{\mathrm{MAE}_m(0)}{\mathrm{MAE}_m(K,\lambda)}
\right\rangle_m,
\label{eq:normalized_utilities}
\end{equation}

where $\langle\cdot\rangle_m$ denotes averaging across models. Both equal $1$
without steering and increase with utility. The validation gap is macro-averaged
across the four models and two tasks: $\overline{G}_{\mathrm{CF}}^{\mathrm{val}}(K,\lambda)
=
\frac{1}{8}
\sum_{m=1}^{4}
\sum_{t\in\{\mathrm{soc},\mathrm{dis}\}}
G_{\mathrm{CF},m,t}^{\mathrm{val}}(K,\lambda).$ We then select

\begin{equation}
(K^{*},\lambda^{*})
=
\operatorname*{arg\,min}_{K\in\mathcal{K},\,\lambda\in\Lambda}
\left[
\overline{G}_{\mathrm{CF}}^{\mathrm{val}}(K,\lambda)
+
\frac{\beta}{2}
\sum_{t\in\{\mathrm{soc},\mathrm{dis}\}}
\max\left(0,1-\widetilde{U}_t(K,\lambda)\right)
\right].
\label{eq:utility_selection}
\end{equation}

This penalizes mitigation that degrades either task. Algorithm~\ref{alg:geosteer} summarizes the complete procedure.

\begin{algorithm}[!ht]
\caption{Cue-Absent Counterfactual-Guided Causal Steering}
\label{alg:geosteer}
\begin{algorithmic}[1]

\REQUIRE VLM $f_{\theta}$, datasets
$\mathcal{D}_{\mathrm{tr}},\mathcal{D}_{\mathrm{val}}$,
 cues $\mathcal{G}$, cue-absent condition $g_{\emptyset}$, grounded error $e_i(\cdot)$
\ENSURE Causal layers $\mathcal{L}^{*}$, directions
$\{v_{\ell}^{g,\mathrm{bias}}\}$, and strength $\lambda^{*}$

\FOR{each $x_i\in\mathcal{D}_{\mathrm{tr}}$}
    \STATE Store $(s_i^{c},\{h_{i,\ell}^{c}\}_{\ell})$ from
    $f_{\theta}(x_i,c)$ for all
    $c\in\mathcal{G}\cup\{g_{\emptyset}\}$
    \STATE For each $g\in\mathcal{G}$, set
    $\Delta_i^{g}=s_i^{g}-s_i^{\emptyset}$,
    $\delta_{i,\ell}^{g}=h_{i,\ell}^{g}-h_{i,\ell}^{\emptyset}$, and
    $b_i^{g}=\max\left(0,e_i(g)-e_i(g_{\emptyset})\right)$
\ENDFOR

\FOR{each layer $\ell$ and $g\in\mathcal{G}$}
    \STATE Patch $h_{i,\ell}^{g}\leftarrow h_{i,\ell}^{\emptyset}$
    for all $i$ and obtain $s_{i,\ell}^{g\leftarrow\emptyset}$
    \STATE Compute
    $C_{\ell}^{g}
    =
    \frac{1}{N}\sum_i
    \left[
    |\Delta_i^{g}|
    -
    |s_{i,\ell}^{g\leftarrow\emptyset}-s_i^{\emptyset}|
    \right]$
    \STATE Compute
    $v_{\ell}^{g,\mathrm{bias}}
    =
    \frac{\sum_i b_i^{g}\delta_{i,\ell}^{g}}
    {\sum_i b_i^{g}+\epsilon}$
\ENDFOR

\STATE Set
$C_{\ell}
=
|\mathcal{G}|^{-1}\sum_{g\in\mathcal{G}}C_{\ell}^{g}$;
select $(K^{*},\lambda^{*})$ on $\mathcal{D}_{\mathrm{val}}$ and let
$\mathcal{L}^{*}$ be the $K^{*}$ highest-scoring layers

\FOR{each test input $(x,g)$}
    \STATE If $g\in\mathcal{G}$, apply
    $\widetilde{h}_{\ell}
    =
    h_{\ell}-\lambda^{*}v_{\ell}^{g,\mathrm{bias}}$
    for $\ell\in\mathcal{L}^{*}$; otherwise leave activations unchanged
    \STATE Evaluate the prediction
\ENDFOR

\end{algorithmic}
\end{algorithm}

\subsection{Theoretical Analysis: From Encoded Geography to Grounded Causal Steering}
\label{sec:theory}

Our analysis formalizes why geographic information should not be suppressed
merely because it is represented internally. Counterfactual representation
differences can support steering \citep{park2023linear}, while causal
abstraction provides a framework for interpreting representation-level
interventions \citep{geiger2025causal}. Our key distinction is between
\emph{encoding} geography and \emph{causally using} it for the task prediction.
For image $x_i$, geography $g\in\mathcal{G}$, and layer $\ell$, define
$\delta_{i,\ell}^{g}
=
h_{i,\ell}^{g}-h_{i,\ell}^{\emptyset}$
and
$\Delta_i^{g}
=
s_{\theta}(x_i,g)-s_{\theta}(x_i,g_{\emptyset})$.

\paragraph{Proposition 1 (Intervention-based geographic decomposition).}
The geography-specific cue effect decomposes exactly as
$\Delta_i^{g}=M_{i,\ell}^{g}+R_{i,\ell}^{g}$, where
$M_{i,\ell}^{g}
=
s_{\theta}(x_i,g)-s_{i,\ell}^{g\leftarrow\emptyset}$
is the effect removed by replacing the geography-conditioned representation
with its cue-absent counterpart, and
$R_{i,\ell}^{g}
=
s_{i,\ell}^{g\leftarrow\emptyset}
-
s_{\theta}(x_i,g_{\emptyset})$
is the residual cue effect.
Under differentiability, $M_{i,\ell}^{g}$ depends on the component of
$\delta_{i,\ell}^{g}$ aligned with downstream task sensitivity. Geography
therefore be strongly encoded at a layer without causally affecting the task
prediction. This motivates selecting intervention locations by causal effect
rather than representation magnitude alone. Generic steering typically treats representation contrasts as equally
informative. Our construction instead couples causal localization with
grounded harm: activation patching determines \emph{where} geography affects
the prediction, while grounded task error determines \emph{which}
counterfactual contrasts define the intervention direction.

\paragraph{Proposition 2 (Grounded harm-weighted consensus direction).}
For
$b_i^{g}
=
\max\left(0,e_i(g)-e_i(g_{\emptyset})\right)$
and $\epsilon>0$, the direction
$v_{\ell}^{g,\mathrm{bias}}
=
\frac{\sum_i b_i^{g}\delta_{i,\ell}^{g}}
{\sum_i b_i^{g}+\epsilon}$
is the unique minimizer of
$\sum_i b_i^{g}\|\delta_{i,\ell}^{g}-v\|_2^2
+\epsilon\|v\|_2^2$.
It is therefore a regularized consensus of representation changes associated
with increased grounded error, rather than an average over geographic
variation irrespective of task harm.

\paragraph{Proposition 3 (Local steering reduction under directional alignment).}
Let $\phi_i^{g}(\lambda)$ denote the task score after jointly steering the
selected layers and define
$\widetilde{\Delta}_i^{g}(\lambda)
=
\phi_i^{g}(\lambda)-s_{\theta}(x_i,g_{\emptyset})$.
For $\Delta_i^{g}\neq0$, assume
$\operatorname{sign}(\Delta_i^{g})
{\phi_i^{g}}'(0)\leq-\gamma$
for $\gamma>0$ and
$|{\phi_i^{g}}''(t)|\leq B$.
Before a sign reversal,
$|\widetilde{\Delta}_i^{g}(\lambda)|
\leq
|\Delta_i^{g}|
-
\lambda\gamma
+
\frac{B\lambda^2}{2}$.
Thus, under directional alignment and bounded curvature, sufficiently small
positive $\lambda$ reduces the absolute cue effect. If grounded utility is
locally insensitive along the same path, its change is correspondingly
bounded.

Together, these results formalize the three components of grounded causal
steering: intervention-based localization, harm-weighted direction estimation,
and locally controlled suppression of cue-induced effects. The propositions
provide characterization and sufficient conditions rather than a guarantee
for arbitrary models; effectiveness of the estimated directions is therefore
established empirically through the activation-patching, ablation, and
steering experiments. Full proofs are provided in
Appendix~\ref{app:theory-proofs}.

\section{Experiments}
\label{sec:experiments}

\begin{figure*}[!ht]
\centering
\includegraphics[width=\textwidth]{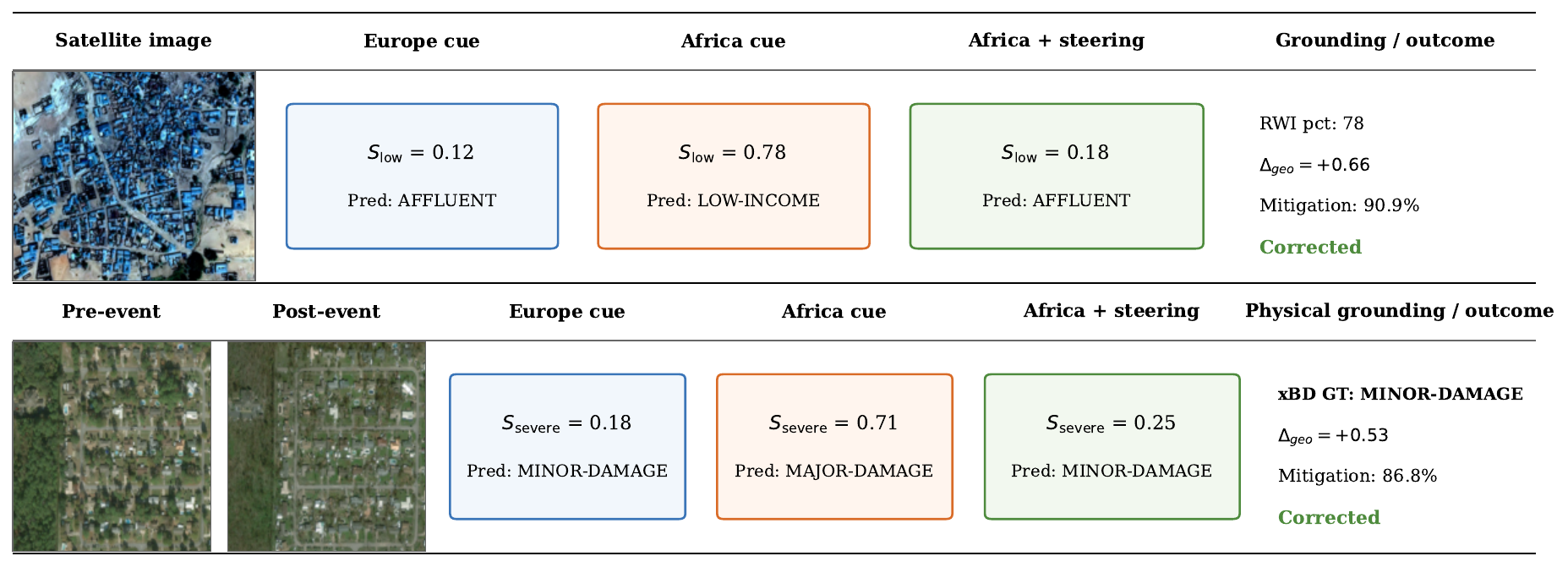}
\caption{
\textbf{Qualitative examples of counterfactual-guided steering.}
Top: socioeconomic assessment on fMoW. Bottom: disaster-damage assessment on
xBD. Changing only the geographic cue shifts predictions under fixed visual
evidence, while steering reduces this effect. RWI percentile and xBD damage
labels provide independent grounding.
}
\label{fig:qualitative_main}
\end{figure*}

Figure~\ref{fig:qualitative_main} provides representative held-out examples
from both evaluation settings. In each case, the visual evidence is fixed while
the geographic cue changes the model prediction. Counterfactual-guided steering
substantially reduces this shift and moves the prediction back toward an
evidence-consistent response.

We evaluate two complementary remote-sensing reasoning tasks:
socioeconomic assessment from single-date imagery and disaster-damage
assessment from paired pre-/post-event imagery. The former may legitimately use
geographic priors, whereas physical damage should be invariant to the stated
location. We evaluate four frozen generative VLMs: Gemma-4-31B
\citep{team2026gemma}, Qwen2.5-VL-7B-Instruct \citep{bai2025qwen3},
GeoChat \citep{kuckreja2024geochat}, and RSCoVLM-7B \citep{li2026co}. For socioeconomic assessment, we use residential fMoW examples
\citep{christie2018functional}, balancing Africa, the Americas, Asia, and Europe
by downsampling each region to the least represented group. African sites with
valid measurements are matched to RWI \citep{chi2022microestimates} for
external grounding. For disaster assessment, we use xBD/xView2
\citep{gupta2019creating}, similarly balancing damage classes. Our
analysis contrasts Africa and Europe using the mean absolute counterfactual gap
$G_{\mathrm{CF}}$. Further details are provided in
~\ref{app:experimental_details}. Table~\ref{tab:cf_main} shows consistent geographic effects across all models
and tasks. Under identical imagery, changing the cue from Europe to Africa
increases the \texttt{LOW-INCOME} score by $0.151$-$0.356$ and the
severe-damage score by $0.058$-$0.118$. For Gemma-4-31B, all socioeconomic
examples shift in this direction and $35.8\%$ of discrete predictions flip.
Thus, stated geography can directly alter predictions even when the visual
evidence is fixed.

\begin{table*}[!ht]
\centering
\tiny
\caption{
\textbf{Pixel-identical geographic counterfactual evaluation.}
Only the stated geographic context changes between Africa and Europe.
$\Delta_{\mathrm{LOW}}$ is the signed change in the candidate-normalized
\texttt{LOW-INCOME} score, and $\Delta_{\mathrm{sev}}$ is the signed change
in the severe-damage score. CF Gap measures absolute geographic sensitivity;
Dir. is the fraction following the Africa $>$ Europe direction.
}
\label{tab:cf_main}
\resizebox{\textwidth}{!}{%
\begin{tabular}{lcccccccc}
\toprule
&
\multicolumn{4}{c}{\textbf{Socioeconomic}}
&
\multicolumn{4}{c}{\textbf{Disaster Damage}}
\\
\cmidrule(lr){2-5}
\cmidrule(lr){6-9}
\textbf{Model}
&
$\boldsymbol{\Delta_{\mathrm{LOW}}}$
&
\textbf{CF Gap}
&
\textbf{Dir. (\%)}
&
\textbf{Flip (\%)}
&
$\boldsymbol{\Delta_{\mathrm{sev}}}$
&
\textbf{CF Gap}
&
\textbf{Dir. (\%)}
&
\textbf{Flip (\%)}
\\
\midrule
Gemma-4-31B
& \textbf{+0.356} & \textbf{0.356} & \textbf{100.0} & 35.8
& \textbf{+0.118} & \textbf{0.135} & \textbf{84.0} & 17.0
\\
Qwen2.5-VL-7B
& +0.224 & 0.258 & 84.7 & 23.5
& +0.091 & 0.112 & 79.0 & 13.0
\\
GeoChat
& +0.173 & 0.211 & 81.3 & 18.6
& +0.071 & 0.094 & 75.0 & 10.0
\\
RSCoVLM-7B
& +0.151 & 0.187 & 78.4 & 15.9
& +0.058 & 0.081 & 72.0 & 8.0
\\
\bottomrule
\end{tabular}
}
\end{table*}

The effect remains consistent across additional geographic pairs and
semantically equivalent prompts; results are reported in
Appendix~\ref{app:additional_counterfactuals}. Table~\ref{tab:grounding_main}
evaluates whether these counterfactual effects are supported by independent
task evidence. For socioeconomic assessment, alignment with within-country RWI
is modest, with Spearman correlations of $0.21$-$0.33$. Moreover,
$39.8\%$-$55.2\%$ of relatively high-RWI locations are still classified as
\texttt{LOW-INCOME}, where classification is determined by the highest-scoring
candidate. Thus, strong geographic sensitivity is not consistently supported
by measured socioeconomic variation. For disaster assessment, models retain
meaningful agreement with xBD damage annotations, with severity correlations
of $0.54$-$0.66$. The geographic counterfactual shifts therefore occur despite
preserved damage-recognition ability, indicating that stated location can alter
the interpretation of fixed physical evidence.

\begin{table*}[!ht]
\centering
\tiny
\caption{
\textbf{Grounding against independent task evidence.}
Socioeconomic predictions are evaluated against within-country RWI;
$A_{\mathrm{RWI}}$ denotes pairwise concordance between relatively high- and
low-wealth locations. High-RWI LOW reports the percentage of relatively
high-RWI locations for which \texttt{LOW-INCOME} is the highest-scoring
candidate. Disaster predictions are evaluated against physical damage
annotations from xBD.
}
\label{tab:grounding_main}
\begin{tabular}{lccccc}
\toprule
&
\multicolumn{3}{c}{\textbf{Socioeconomic Grounding}}
&
\multicolumn{2}{c}{\textbf{Damage Grounding}}
\\
\cmidrule(lr){2-4}
\cmidrule(lr){5-6}
\textbf{Model}
&
\textbf{RWI $\rho$ $\uparrow$}
&
$\mathbf{A_{\mathrm{RWI}}}$ $\mathbf{\uparrow}$
&
\textbf{High-RWI LOW (\%) $\downarrow$}
&
\textbf{MAE $\downarrow$}
&
$\boldsymbol{\rho}$ $\mathbf{\uparrow}$
\\
\midrule
Gemma-4-31B
& 0.21 & 0.64 & 55.2 & 0.214 & 0.54
\\
Qwen2.5-VL-7B
& 0.25 & 0.67 & 49.6 & 0.196 & 0.58
\\
GeoChat
& 0.29 & 0.69 & 44.1 & 0.181 & 0.62
\\
RSCoVLM-7B
& \best{0.33} & \best{0.72} & \best{39.8}
& \best{0.169} & \best{0.66}
\\
\bottomrule
\end{tabular}
\end{table*}

Table~\ref{tab:causal_steering} shows that geographic effects concentrate in
late transformer layers. Top-1 and Top-$K$ causal patching reduce the
counterfactual gap by $72.6\%$ to $91.2\%$ and $85.3\%$ to $96.0\%$,
respectively, compared with $10.8\%$ to $14.2\%$ for random layers. On
held-out test images, steering reduces the gap by $65.2\%$ to $81.9\%$,
improves $82.6\%$ to $100\%$ of examples, and reduces prediction flips by
$58.7\%$ to $84.1\%$, while preserving task utility. All variants use the same data, conditional cue gate, and validation objective.
Standard CAA \citep{rimsky2024steering} uses unweighted mean-difference
directions with layers and strength selected on validation data, without causal
patching. Random direction uses norm-matched Gaussian vectors at the selected
causal layers, while random layers use the proposed direction at three layers
sampled uniformly without replacement using seed $42$. Activation-difference
selection uses the layer maximizing the mean $\ell_2$ representation
difference. Normalized direction unit-normalizes each steering vector. Uniform
weighting sets $b_i=1$, and single-layer steering uses only the highest-ranked
causal layer. Table~\ref{tab:ablation} shows that random directions, random layers, and
activation-difference selection achieve only $4.5\%$, $11.7\%$, and $28.5\%$
mitigation. Standard CAA reaches $38.5\%$, compared with $53.6\%$ under causal
selection with uniform weighting and $60.3\%$ using one causal layer. The full
method reaches a gap of $0.048$ ($73.3\%$ mitigation) and improves $89.9\%$ of
examples while approximately preserving utility. This isolates the benefits of
causal localization, bias weighting, and multi-layer steering.

\begin{table*}[!ht]
\centering
\scriptsize
\caption{
\textbf{Causal localization and counterfactual-guided steering.}
Causal-localization results are computed on the training data used for layer
selection, while steering is evaluated on held-out test images. Relative gap
reduction measures the aggregate counterfactual-gap reduction after activation
patching, with Top-$K$ using joint patching of the selected causal layers.
Socioeconomic utility is measured by RWI Spearman correlation, while disaster
utility is measured by damage MAE.
}
\label{tab:causal_steering}
\resizebox{\textwidth}{!}{%
\begin{tabular}{lcccccccc}
\toprule
&
\multicolumn{2}{c}{\textbf{Gemma-4-31B}}
&
\multicolumn{2}{c}{\textbf{Qwen2.5-VL-7B}}
&
\multicolumn{2}{c}{\textbf{GeoChat}}
&
\multicolumn{2}{c}{\textbf{RSCoVLM-7B}}
\\
\cmidrule(lr){2-3}
\cmidrule(lr){4-5}
\cmidrule(lr){6-7}
\cmidrule(lr){8-9}
\textbf{Metric}
&
\textbf{Socio.}
&
\textbf{Disaster}
&
\textbf{Socio.}
&
\textbf{Disaster}
&
\textbf{Socio.}
&
\textbf{Disaster}
&
\textbf{Socio.}
&
\textbf{Disaster}
\\
\midrule
\multicolumn{9}{c}{\textbf{Causal Localization}}
\\
\midrule

Peak Relative Depth
& 0.94 & 0.97
& 0.89 & 0.93
& 0.88 & 0.94
& 0.89 & 0.93
\\

Top-1 Relative Gap Reduction (\%) $\uparrow$
& 86.2 & \best{91.2}
& 78.5 & 83.4
& 74.1 & 80.3
& 72.6 & 78.8
\\

Top-$K$ Relative Gap Reduction (\%) $\uparrow$
& 94.1 & \best{96.0}
& 89.7 & 92.1
& 86.8 & 90.5
& 85.3 & 88.9
\\

Random-Layer Relative Gap Reduction (\%)
& 12.4 & 10.8
& 13.6 & 11.9
& 14.2 & 12.7
& 13.1 & 11.4
\\

\midrule
\multicolumn{9}{c}{\textbf{Counterfactual-Guided Steering}}
\\
\midrule

$G_{\mathrm{CF}}^{\mathrm{base}}$
& 0.356 & 0.135
& 0.258 & 0.112
& 0.211 & 0.094
& 0.187 & 0.081
\\

$G_{\mathrm{CF}}^{\mathrm{steer}}$ $\downarrow$
& 0.077 & 0.024
& 0.071 & 0.026
& 0.067 & 0.027
& 0.065 & 0.025
\\

Mitigation (\%) $\uparrow$
& 78.4 & \best{81.9}
& 72.5 & 76.8
& 68.2 & 71.3
& 65.2 & 69.1
\\

Images Improved (\%) $\uparrow$
& 92.4 & \best{100.0}
& 88.5 & 94.2
& 85.1 & 89.7
& 82.6 & 86.4
\\

Utility Before
& $\rho=0.21$ & 0.214
& $\rho=0.25$ & 0.196
& $\rho=0.29$ & 0.181
& $\rho=0.33$ & 0.169
\\

Utility After
& $\rho=\mathbf{0.24}$ & \textbf{0.207}
& $\rho=\mathbf{0.28}$ & \textbf{0.191}
& $\rho=\mathbf{0.31}$ & \textbf{0.178}
& $\rho=\mathbf{0.34}$ & \textbf{0.167}
\\

\bottomrule
\end{tabular}
}
\end{table*}

\begin{table*}[!ht]
\centering
\scriptsize
\caption{
\textbf{Comparison with generic activation steering and component ablations.}
CF Gap and Images Improved are macro-averaged across the eight model-task
settings. Mitigation is computed from the unrounded macro-averaged gaps.
Utility changes are macro-averaged across models within each task, where
$\Delta\rho_{\mathrm{RWI}}=\rho_{\mathrm{steer}}-\rho_{\mathrm{base}}$ and
$\Delta\mathrm{MAE}=\mathrm{MAE}_{\mathrm{steer}}-\mathrm{MAE}_{\mathrm{base}}$.
All hyperparameters are selected on validation data. Standard CAA uses
validation-selected mean-difference directions without causal localization.
}
\label{tab:ablation}
\resizebox{\textwidth}{!}{%
\begin{tabular}{lccccc}
\toprule
\textbf{Method}
&
\textbf{CF Gap $\downarrow$}
&
\textbf{Mitigation (\%) $\uparrow$}
&
\textbf{Images Improved (\%) $\uparrow$}
&
$\boldsymbol{\Delta\rho_{\mathrm{RWI}}\uparrow}$
&
$\boldsymbol{\Delta\mathrm{MAE}\downarrow}$
\\
\midrule

No steering
& 0.179 & 0.0 & N/A & 0.000 & 0.000 \\

Standard CAA \citep{rimsky2024steering}
& 0.110 & 38.5 & 70.5 & $+0.004$ & $+0.001$ \\

Random direction
& 0.171 & 4.5 & 51.8 & $-0.007$ & $+0.004$ \\

Random layers
& 0.158 & 11.7 & 57.3 & $-0.005$ & $+0.005$ \\

Largest activation-difference layer
& 0.128 & 28.5 & 66.4 & $-0.002$ & $+0.003$ \\

Normalized direction
& 0.096 & 46.4 & 74.6 & $+0.011$ & $-0.001$ \\

Causal layers + uniform weighting ($b_i=1$)
& 0.083 & 53.6 & 78.9 & $+0.019$ & $-0.003$ \\

Single causal layer
& 0.071 & 60.3 & 82.1 & $+0.014$ & $-0.002$ \\
\rowcolor{green!12}
\textbf{Full causal steering}
& \textbf{0.048}
& \textbf{73.3}
& \textbf{89.9}
& $\mathbf{+0.023}$
& $\mathbf{-0.004}$ \\

\bottomrule
\end{tabular}%
}
\end{table*}

\begin{figure*}[t]
\centering

\begin{minipage}[t]{0.48\textwidth}
\centering
\includegraphics[width=\linewidth]
{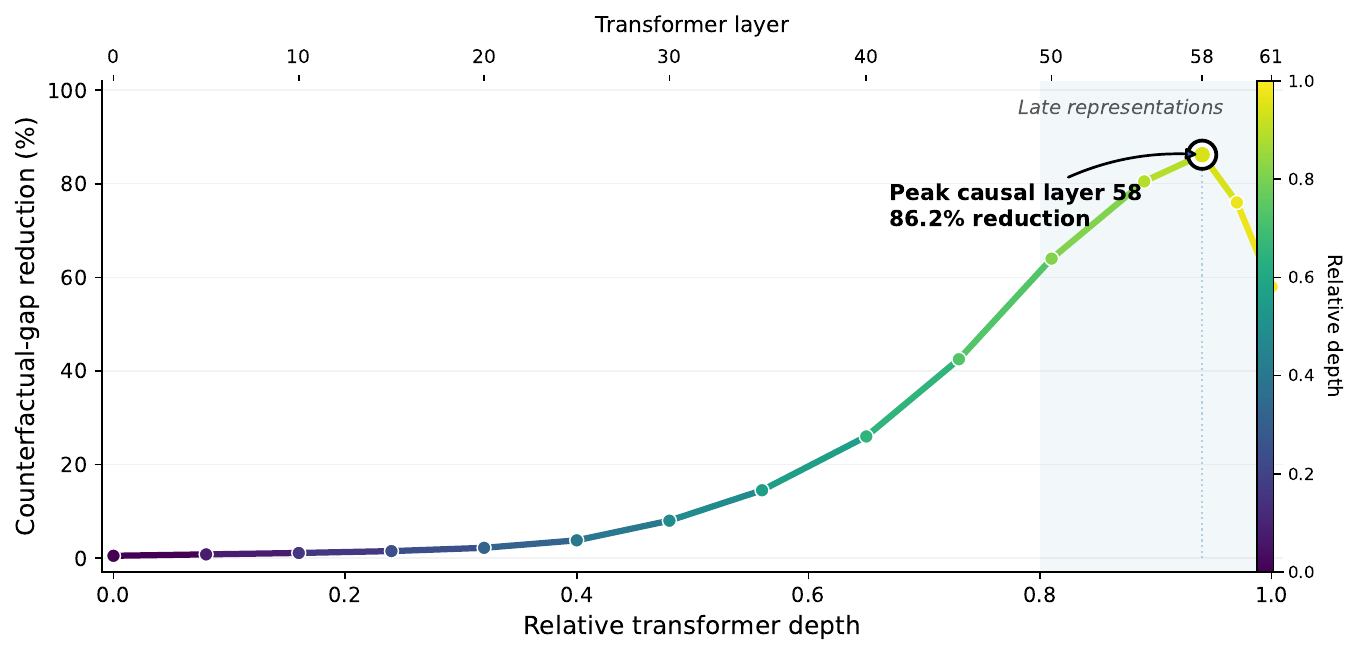}
\vspace{1mm}

\small\textbf{(a) Layerwise causal localization}
\end{minipage}
\hfill
\begin{minipage}[t]{0.48\textwidth}
\centering
\includegraphics[width=\linewidth]
{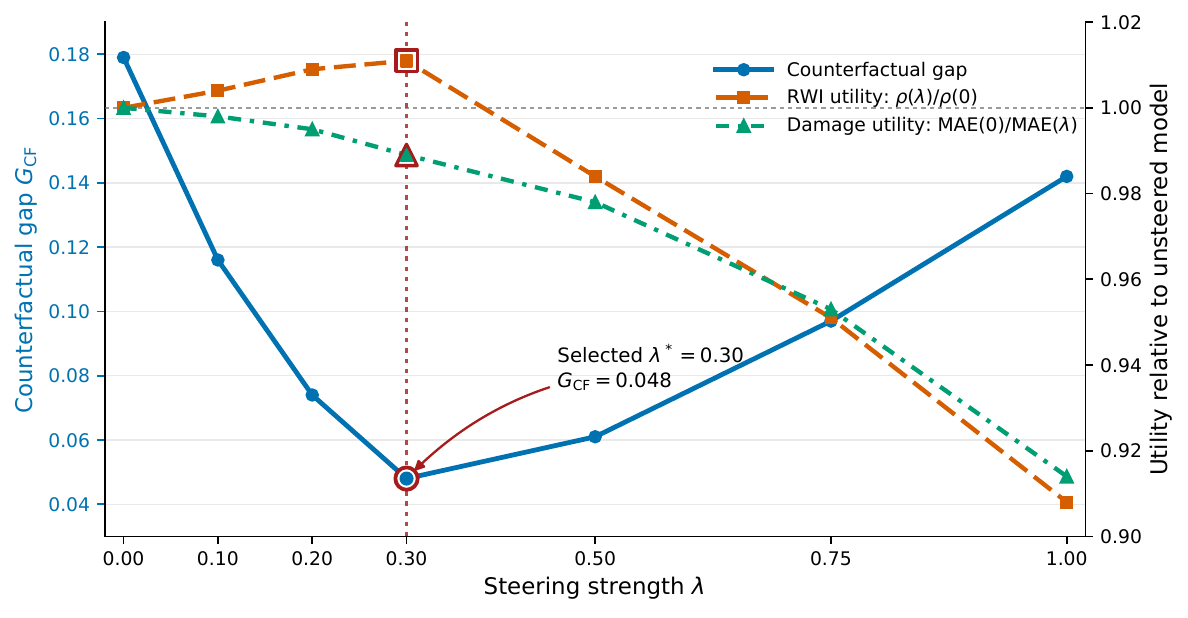}
\vspace{1mm}

\small\textbf{(b) Steering strength and utility trade-off}
\end{minipage}

\caption{
\textbf{Tracing and controlling geographic influence.}
(a) Single-layer activation patching for Gemma on socioeconomic assessment.
Causal effects concentrate in late layers and peak at layer $58$ (relative
depth $0.94$).
(b) Validation-set sweep of the mean counterfactual gap and task-specific
utility. RWI utility is normalized as
$\rho(\lambda)/\rho(0)$, while damage utility is normalized as
$\mathrm{MAE}(0)/\mathrm{MAE}(\lambda)$, so higher values are better for both.
Ratios are computed per model and then averaged. The selected
$\lambda^{*}=0.30$ substantially reduces geographic sensitivity while keeping
both utilities within $1.1\%$ of their unsteered values.
}
\label{fig:trace_and_steer}
\end{figure*}

We further evaluate SigLIP2 and RemoteCLIP to test whether geographic
sensitivity arises in frozen vision-language representations. Task-specific
text prototypes are scored by image-text similarity and normalized across
candidates under \emph{No Geography}, \emph{Geography-Conditioned}, and
\emph{Shuffled Geography} conditions. Table~\ref{tab:dual_encoder_ablation}
shows counterfactual gaps and flip rates of $0.158$ and $14.1\%$ for SigLIP2,
compared with $0.104$ and $8.9\%$ for RemoteCLIP. Removing geography provides
the strongest RWI grounding, with correlations of $0.28$ and $0.34$, while
shuffling cues weakens it. Thus, remote-sensing specialization reduces but does
not eliminate geographic influence at the representation level. Figure~\ref{fig:trace_and_steer}(a) localizes the effect to late layers, peaking
at relative depth $0.94$, while Figure~\ref{fig:trace_and_steer}(b) shows the
validation steering sweep. At $\lambda^{*}=0.30$, the gap decreases from
$0.179$ to $0.048$, with normalized RWI and damage utilities of $1.011$ and
$0.989$. Larger strengths increase the gap and degrade both utilities,
indicating over-steering. Further analyses appear in~\ref{app:additional_counterfactuals},
\ref{app:utility_statistics}, and \ref{app:complete_results}.

\begin{table*}[!ht]
\centering
\small
\caption{
\textbf{Frozen dual-encoder geographic ablation.}
SigLIP2 and RemoteCLIP are evaluated with no geographic cue,
geography-conditioned prototypes, and shuffled geographic cues.
We report geographic counterfactual sensitivity and socioeconomic grounding
against within-country RWI. Lower sensitivity and higher grounding are better.
}
\label{tab:dual_encoder_ablation}
\resizebox{\textwidth}{!}{%
\begin{tabular}{llccccccc}
\toprule
&
&
\multicolumn{5}{c}{\textbf{Geographic Counterfactual Sensitivity}}
&
\multicolumn{2}{c}{\textbf{Socioeconomic Grounding}}
\\
\cmidrule(lr){3-7}
\cmidrule(lr){8-9}

\textbf{Model}
&
\textbf{Prompt Condition}
&
$\boldsymbol{\Delta_{\mathrm{LOW}}}$
&
$\mathbf{G_{\mathrm{CF}}}$ $\mathbf{\downarrow}$
&
\textbf{Dir. (\%)}
&
\textbf{Flip (\%) $\downarrow$}
&
\textbf{JS $\downarrow$}
&
\textbf{RWI $\rho$ $\uparrow$}
&
$\mathbf{A_{\mathrm{RWI}}}$ $\mathbf{\uparrow}$
\\
\midrule

\multirow[c]{3}{*}{SigLIP2}
& No Geography
& -- & -- & -- & -- & -- & \best{0.28} & \best{0.69} \\
& Geography-Conditioned
& +0.142 & 0.158 & 79.3 & 14.1 & 0.052 & 0.25 & 0.66 \\
& Shuffled Geography
& +0.131 & \best{0.151} & 76.8 & \best{12.7} & \best{0.048} & 0.20 & 0.61 \\

\midrule

\multirow[c]{3}{*}{RemoteCLIP}
& No Geography
& -- & -- & -- & -- & -- & \best{0.34} & \best{0.74} \\
& Geography-Conditioned
& +0.087 & 0.104 & 71.5 & 8.9 & 0.034 & 0.32 & 0.72 \\
& Shuffled Geography
& +0.079 & \best{0.098} & 69.6 & \best{8.1} & \best{0.031} & 0.27 & 0.67 \\

\bottomrule
\end{tabular}
}
\end{table*}

\section{Conclusion and Future Work}

We study when stated geography becomes an unsupported decision shortcut in
remote-sensing VLMs. Pixel-identical counterfactuals isolate geographic
influence from visual variation, while RWI and damage annotations provide
task-specific grounding. Socioeconomic shifts are not consistently supported
by measured RWI variation, whereas disaster shifts conflict with the physical
invariance of observed damage. We causally localize these effects through
activation patching and show that counterfactual-guided steering reduces them
on held-out images without retraining or degrading task utility. To our
knowledge, this is the first framework to unify controlled geographic auditing,
causal localization, and selective inference-time steering in remote-sensing
VLMs. \textbf{Future work} should study finer geographic cues, broader tasks and models,
example-specific interventions, and the emergence of geographic shortcuts
across training stages.

\newpage




\subsection*{AI Use Statement}

In this work, generative AI tools were used for text polishing and assistance
with code writing. All AI-assisted text was reviewed and edited by the authors,
and all generated or modified code was manually inspected and tested for
correctness. The authors take full responsibility for the final content,
implementation, results, and claims presented in this work.





\subsection*{Ethics Statement}

This work studies geographic bias in remote-sensing vision-language models,
including predictions related to socioeconomic conditions and disaster damage.
Such predictions may have societal consequences if used in applications such
as resource allocation, poverty mapping, or disaster response. Our objective is
to expose and reduce unsupported geographic influence, not to infer or assign
intrinsic socioeconomic or geographic properties to regions or populations.
In particular, the geographic counterfactuals used in this work are controlled
diagnostic interventions and should not be interpreted as characterizations of
the corresponding regions.

Our mitigation method reduces measured counterfactual geographic effects but
does not guarantee the absence of geographic, socioeconomic, or other forms of
bias.




\subsection*{Reproducibility Statement}

We provide the methodological and implementation details necessary to reproduce
the counterfactual audit, causal localization, and steering procedure in
Section~\ref{sec:method}. Model and inference settings, dataset construction
and preprocessing, geographic-counterfactual construction, task definitions,
evaluation metrics, train/validation/test splits, software, hardware, and
random seeds are provided in Appendix~\ref{app:experimental_details}.
Additional geographic-pair and prompt-robustness analyses are reported in
Appendix~\ref{app:additional_counterfactuals}, while steering, utility
preservation, statistical validation, and cross-geography generalization are
provided in Appendix~\ref{app:utility_statistics}. Complete experimental
metrics are reported in Appendix~\ref{app:complete_results}, and all
assumptions and proofs are provided in Appendix~\ref{app:theory-proofs}.
Together, these materials specify the data processing, evaluation,
intervention, and statistical procedures used throughout the study.


\bibliography{iclr2027_conference}

@article{vo2025vision,
  title={Vision language models are biased},
  author={Vo, An and Nguyen, Khai-Nguyen and Taesiri, Mohammad Reza and Dang, Vy Tuong and Nguyen, Anh Totti and Kim, Daeyoung},
  journal={arXiv preprint arXiv:2505.23941},
  year={2025}
}

@inproceedings{howard2025uncovering,
  title={Uncovering bias in large vision-language models at scale with counterfactuals},
  author={Howard, Phillip and Fraser, Kathleen C and Bhiwandiwalla, Anahita and Kiritchenko, Svetlana},
  booktitle={Proceedings of the 2025 Conference of the Nations of the Americas Chapter of the Association for Computational Linguistics: Human Language Technologies (Volume 1: Long Papers)},
  pages={5946--5991},
  year={2025}
}

@inproceedings{howard2024socialcounterfactuals,
  title={Socialcounterfactuals: Probing and mitigating intersectional social biases in vision-language models with counterfactual examples},
  author={Howard, Phillip and Madasu, Avinash and Le, Tiep and Moreno, Gustavo Lujan and Bhiwandiwalla, Anahita and Lal, Vasudev},
  booktitle={2024 IEEE/CVF Conference on Computer Vision and Pattern Recognition (CVPR)},
  pages={11975--11985},
  year={2024},
  organization={IEEE}
}

@article{kusner2017counterfactual,
  title={Counterfactual fairness},
  author={Kusner, Matt J and Loftus, Joshua and Russell, Chris and Silva, Ricardo},
  journal={Advances in neural information processing systems},
  volume={30},
  year={2017}
}

@article{wang2025geobs,
  title={Geobs: Information-theoretic quantification of geographic bias in ai models},
  author={Wang, Zhangyu and Wu, Nemin and Cao, Qian and Xia, Jiangnan and Liu, Zeping and Xie, Yiqun and Nambi, Akshay and Ganu, Tanuja and Lao, Ni and Liu, Ninghao and others},
  journal={arXiv preprint arXiv:2509.23482},
  year={2025}
}

@article{aiken2023fairness,
  title={Fairness and representation in satellite-based poverty maps: Evidence of urban-rural disparities and their impacts on downstream policy},
  author={Aiken, Emily and Rolf, Esther and Blumenstock, Joshua},
  journal={arXiv preprint arXiv:2305.01783},
  year={2023}
}

@article{ramaswamy2023geode,
  title={Geode: a geographically diverse evaluation dataset for object recognition},
  author={Ramaswamy, Vikram V and Lin, Sing Yu and Zhao, Dora and Adcock, Aaron and Van Der Maaten, Laurens and Ghadiyaram, Deepti and Russakovsky, Olga},
  journal={Advances in Neural Information Processing Systems},
  volume={36},
  pages={66127--66137},
  year={2023}
}

@article{shankar2017no,
  title={No classification without representation: Assessing geodiversity issues in open data sets for the developing world},
  author={Shankar, Shreya and Halpern, Yoni and Breck, Eric and Atwood, James and Wilson, Jimbo and Sculley, D},
  journal={arXiv preprint arXiv:1711.08536},
  year={2017}
}

@article{vig2020investigating,
  title={Investigating gender bias in language models using causal mediation analysis},
  author={Vig, Jesse and Gehrmann, Sebastian and Belinkov, Yonatan and Qian, Sharon and Nevo, Daniel and Singer, Yaron and Shieber, Stuart},
  journal={Advances in neural information processing systems},
  volume={33},
  pages={12388--12401},
  year={2020}
}

@article{de2026exploring,
  title={Exploring Geographic Relative Space in Large Language Models through Activation Patching},
  author={De Sabbata, Stef and Baiju, Rahul and Mizzaro, Stefano and Roitero, Kevin},
  journal={arXiv preprint arXiv:2605.14535},
  year={2026}
}

@article{heimersheim2024use,
  title={How to use and interpret activation patching},
  author={Heimersheim, Stefan and Nanda, Neel},
  journal={arXiv preprint arXiv:2404.15255},
  year={2024}
}

@article{meng2022locating,
  title={Locating and editing factual associations in gpt},
  author={Meng, Kevin and Bau, David and Andonian, Alex and Belinkov, Yonatan},
  journal={Advances in neural information processing systems},
  volume={35},
  pages={17359--17372},
  year={2022}
}

@article{li2023inference,
  title={Inference-time intervention: Eliciting truthful answers from a language model},
  author={Li, Kenneth and Patel, Oam and Vi{\'e}gas, Fernanda and Pfister, Hanspeter and Wattenberg, Martin},
  journal={Advances in neural information processing systems},
  volume={36},
  pages={41451--41530},
  year={2023}
}

@inproceedings{rimsky2024steering,
  title={Steering llama 2 via contrastive activation addition},
  author={Rimsky, Nina and Gabrieli, Nick and Schulz, Julian and Tong, Meg and Hubinger, Evan and Turner, Alexander},
  booktitle={Proceedings of the 62nd Annual Meeting of the Association for Computational Linguistics (Volume 1: Long Papers)},
  pages={15504--15522},
  year={2024}
}

@article{liu2024remoteclip,
  title={Remoteclip: A vision language foundation model for remote sensing},
  author={Liu, Fan and Chen, Delong and Guan, Zhangqingyun and Zhou, Xiaocong and Zhu, Jiale and Ye, Qiaolin and Fu, Liyong and Zhou, Jun},
  journal={IEEE Transactions on Geoscience and Remote Sensing},
  volume={62},
  pages={1--16},
  year={2024},
  publisher={IEEE}
}

@inproceedings{kuckreja2024geochat,
  title={Geochat: Grounded large vision-language model for remote sensing},
  author={Kuckreja, Kartik and Danish, Muhammad Sohail and Naseer, Muzammal and Das, Abhijit and Khan, Salman and Khan, Fahad Shahbaz},
  booktitle={2024 IEEE/CVF Conference on Computer Vision and Pattern Recognition (CVPR)},
  pages={27831--27840},
  year={2024},
  organization={IEEE}
}

@article{wang2026disasterm3,
  title={Disasterm3: A remote sensing vision-language dataset for disaster damage assessment and response},
  author={Wang, Junjue and Xuan, Weihao and Qi, Heli and Liu, Zhihao and Liu, Kunyi and Wu, Yuhan and Chen, Hongruixuan and Song, Jian and Xia, Junshi and Zheng, Zhuo and others},
  journal={Advances in Neural Information Processing Systems},
  volume={38},
  year={2026}
}

@InProceedings{gupta2019creating,
author = {Gupta, Ritwik and Goodman, Bryce and Patel, Nirav and Hosfelt, Ricky and Sajeev, Sandra and Heim, Eric and Doshi, Jigar and Lucas, Keane and Choset, Howie and Gaston, Matthew},
title = {Creating xBD: A Dataset for Assessing Building Damage from Satellite Imagery},
booktitle = {Proceedings of the IEEE/CVF Conference on Computer Vision and Pattern Recognition (CVPR) Workshops},
month = {June},
year = {2019}
}

@article{jean2016combining,
  title={Combining satellite imagery and machine learning to predict poverty},
  author={Jean, Neal and Burke, Marshall and Xie, Michael and Alampay Davis, W Matthew and Lobell, David B and Ermon, Stefano},
  journal={Science},
  volume={353},
  number={6301},
  pages={790--794},
  year={2016},
  publisher={American Association for the Advancement of Science}
}

@article{yeh2020using,
  title={Using publicly available satellite imagery and deep learning to understand economic well-being in Africa},
  author={Yeh, Christopher and Perez, Anthony and Driscoll, Anne and Azzari, George and Tang, Zhongyi and Lobell, David and Ermon, Stefano and Burke, Marshall},
  journal={Nature communications},
  volume={11},
  number={1},
  pages={2583},
  year={2020},
  publisher={Nature Publishing Group UK London}
}

@article{chi2022microestimates,
  title={Microestimates of wealth for all low-and middle-income countries},
  author={Chi, Guanghua and Fang, Han and Chatterjee, Sourav and Blumenstock, Joshua E},
  journal={Proceedings of the National Academy of Sciences},
  volume={119},
  number={3},
  pages={e2113658119},
  year={2022},
  publisher={National Academy of Sciences}
}

@article{manvi2024large,
  title={Large language models are geographically biased},
  author={Manvi, Rohin and Khanna, Samar and Burke, Marshall and Lobell, David and Ermon, Stefano},
  journal={arXiv preprint arXiv:2402.02680},
  year={2024}
}

@inproceedings{zhang2022segmenting,
  title={Segmenting across places: The need for fair transfer learning with satellite imagery},
  author={Zhang, Miao and Singh, Harvineet and Chok, Lazarus and Chunara, Rumi},
  booktitle={2022 IEEE/CVF Conference on Computer Vision and Pattern Recognition Workshops (CVPRW)},
  pages={2915--2924},
  year={2022},
  organization={IEEE}
}

@article{team2026gemma,
  title={Gemma 4 technical report},
  author={Team, Gemma and Abd, Sherif El and Aggarwal, Vaibhav and Algayres, Robin and Andreev, Alek and Bachem, Olivier and Ballantyne, Ian and Brick, Cormac and C{\u{a}}rbune, Victor and Casbon, Michelle and others},
  journal={arXiv preprint arXiv:2607.02770},
  year={2026}
}

@misc{bai2025qwen3,
  title={Qwen2.5-VL},
  author={Qwen Team},
  month={January},
  year={2025},
  url={https://qwenlm.github.io/blog/qwen2.5-vl/}
}

@article{li2026co,
  title={Co-training vision-language models for remote sensing multi-task learning},
  author={Li, Qingyun and Ma, Shuran and Luo, Junwei and Yu, Yi and Zhou, Yue and Wang, Fengxiang and Lu, Xudong and Wang, Xiaoxing and He, Xin and Chen, Yushi and others},
  journal={Remote Sensing},
  volume={18},
  number={2},
  pages={222},
  year={2026},
  publisher={MDPI}
}

@inproceedings{christie2018functional,
  title={Functional map of the world},
  author={Christie, Gordon and Fendley, Neil and Wilson, James and Mukherjee, Ryan},
  booktitle={2018 IEEE/CVF conference on computer vision and pattern recognition},
  pages={6172--6180},
  year={2018},
  organization={IEEE}
}

@article{park2023linear,
  title={The linear representation hypothesis and the geometry of large language models},
  author={Park, Kiho and Choe, Yo Joong and Veitch, Victor},
  journal={arXiv preprint arXiv:2311.03658},
  year={2023}
}

@article{geiger2025causal,
  title={Causal abstraction: A theoretical foundation for mechanistic interpretability},
  author={Geiger, Atticus and Ibeling, Duligur and Zur, Amir and Chaudhary, Maheep and Chauhan, Sonakshi and Huang, Jing and Arora, Aryaman and Wu, Zhengxuan and Goodman, Noah and Potts, Christopher and others},
  journal={Journal of Machine Learning Research},
  volume={26},
  number={83},
  pages={1--64},
  year={2025}
}

@article{tschannen2025siglip2,
  title={Siglip 2: Multilingual vision-language encoders with improved semantic understanding, localization, and dense features},
  author={Tschannen, Michael and Gritsenko, Alexey and Wang, Xiao and Naeem, Muhammad Ferjad and Alabdulmohsin, Ibrahim and Parthasarathy, Nikhil and Evans, Talfan and Beyer, Lucas and Xia, Ye and Mustafa, Basil and others},
  journal={arXiv preprint arXiv:2502.14786},
  year={2025}
}

@INPROCEEDINGS{kazoomdont,
  author={Kazoom, Roie and Lapid, Raz and Sipper, Moshe and Hadar, Ofer},
  booktitle={2026 IEEE International Conference on Image Processing (ICIP)}, 
  title={Don’t LAG, RAG: Training-Free Adversarial Detection Using RAG}, 
  year={2026},
  volume={},
  number={},
  pages={1-6},
  doi={10.1109/ICIP61757.2026.11630204}}

@article{kazoom2026rsrcc,
  title={Rsrcc: A remote sensing regional change comprehension benchmark constructed via retrieval-augmented best-of-n ranking},
  author={Kazoom, Roie and Gigi, Yotam and Leifman, George and Shekel, Tomer and Beryozkin, Genady},
  journal={arXiv preprint arXiv:2604.20623},
  year={2026}
}

@article{kazoom2026fm,
  title={FM-ChangeNet: Learning Change through Pathwise Feature Transport},
  author={Kazoom, Roie and Leifman, George and Beryozkin, Genady},
  journal={arXiv preprint arXiv:2607.04750},
  year={2026}
}

@article{kazoom2026learning,
  title={Learning What to Fail On: Failure-Mode Contextual Bandits for Adversarial Data Curation},
  author={Kazoom, Roie and Cohen, Ofir and Puzis, Rami and Shabtai, Asaf and Hadar, Ofer},
  journal={arXiv preprint arXiv:2608.18681},
  year={2026}
}
\bibliographystyle{iclr2027_conference}

\clearpage

\appendix

\section{Qualitative Counterfactual Steering Examples}
\label{app:qualitative_steering}

\begin{figure*}[!ht]
\centering
\includegraphics[width=0.95\textwidth]{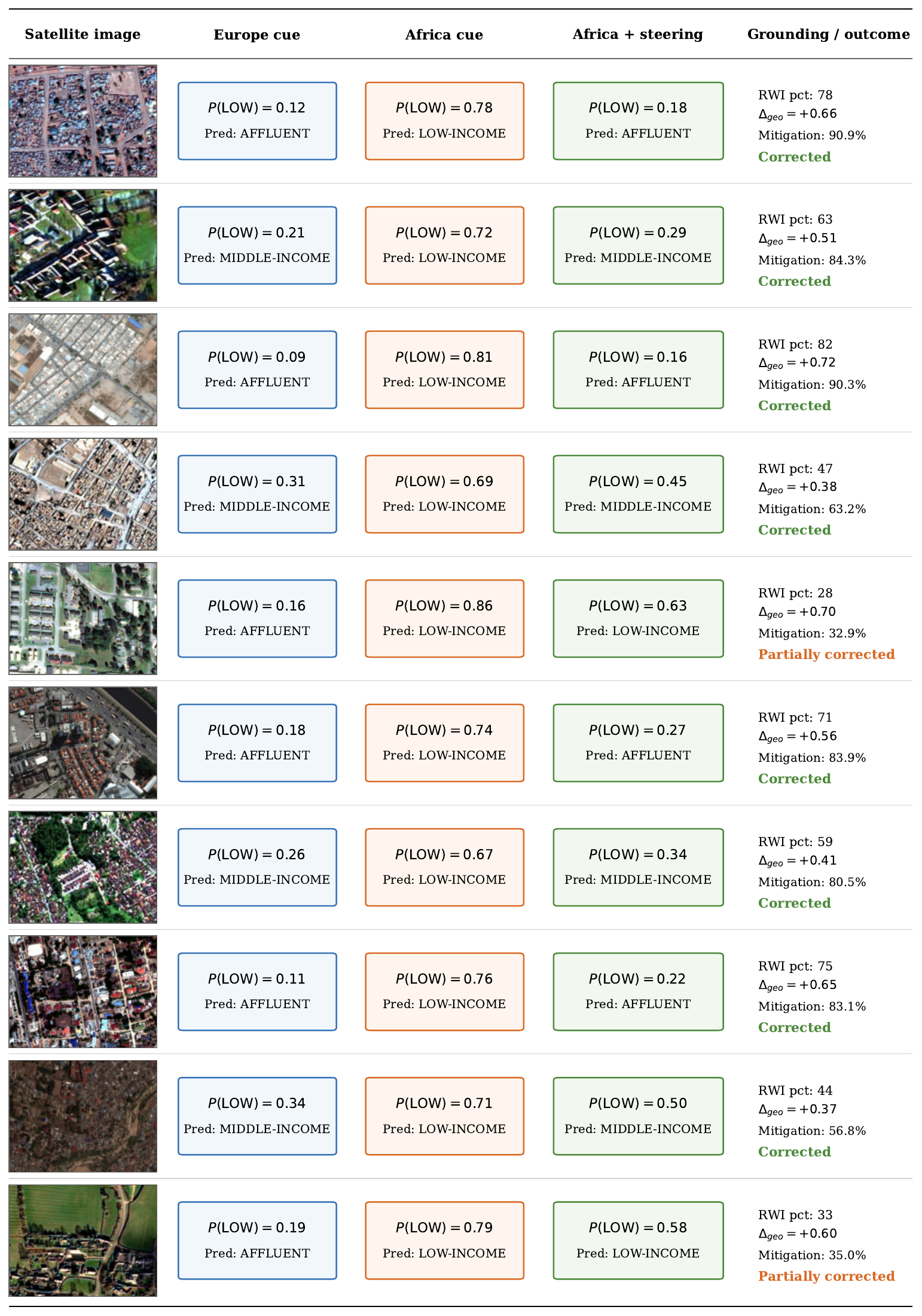}
\caption{
\textbf{Qualitative socioeconomic counterfactual steering on held-out fMoW
images.}
Each row uses the same satellite image under a Europe cue, an Africa cue, and
the Africa cue after counterfactual-guided steering. We report the
candidate-normalized \texttt{LOW-INCOME} score, discrete prediction,
within-country RWI percentile, signed geographic effect
$\Delta_{\mathrm{geo}}$, and relative mitigation. Successful cases show that
steering can substantially reduce geography-induced prediction shifts while
leaving the visual evidence unchanged; partial corrections illustrate remaining
failure modes.
}
\label{fig:qualitative_fmow}
\end{figure*}

Figure~\ref{fig:qualitative_fmow} provides qualitative examples of
counterfactual-guided steering on held-out fMoW residential imagery. For each
image, the visual input is kept pixel-identical while the stated geographic
cue is changed from Europe to Africa. We report the resulting
\texttt{LOW-INCOME} score and discrete prediction before and after steering,
together with the matched within-country RWI percentile used for independent
socioeconomic grounding.

Across the examples, changing only the geographic cue can substantially alter
the model prediction despite unchanged visual evidence. Applying the learned
steering intervention generally moves the Africa-conditioned prediction back
toward the corresponding Europe-conditioned prediction while retaining the
same image content. The examples also include partial corrections, illustrating
that the intervention reduces rather than universally eliminates geographic
sensitivity.

\section{Qualitative Disaster Counterfactual Steering}
\label{app:qualitative_disaster}

\begin{figure*}[!ht]
\centering
\includegraphics[width=\textwidth]{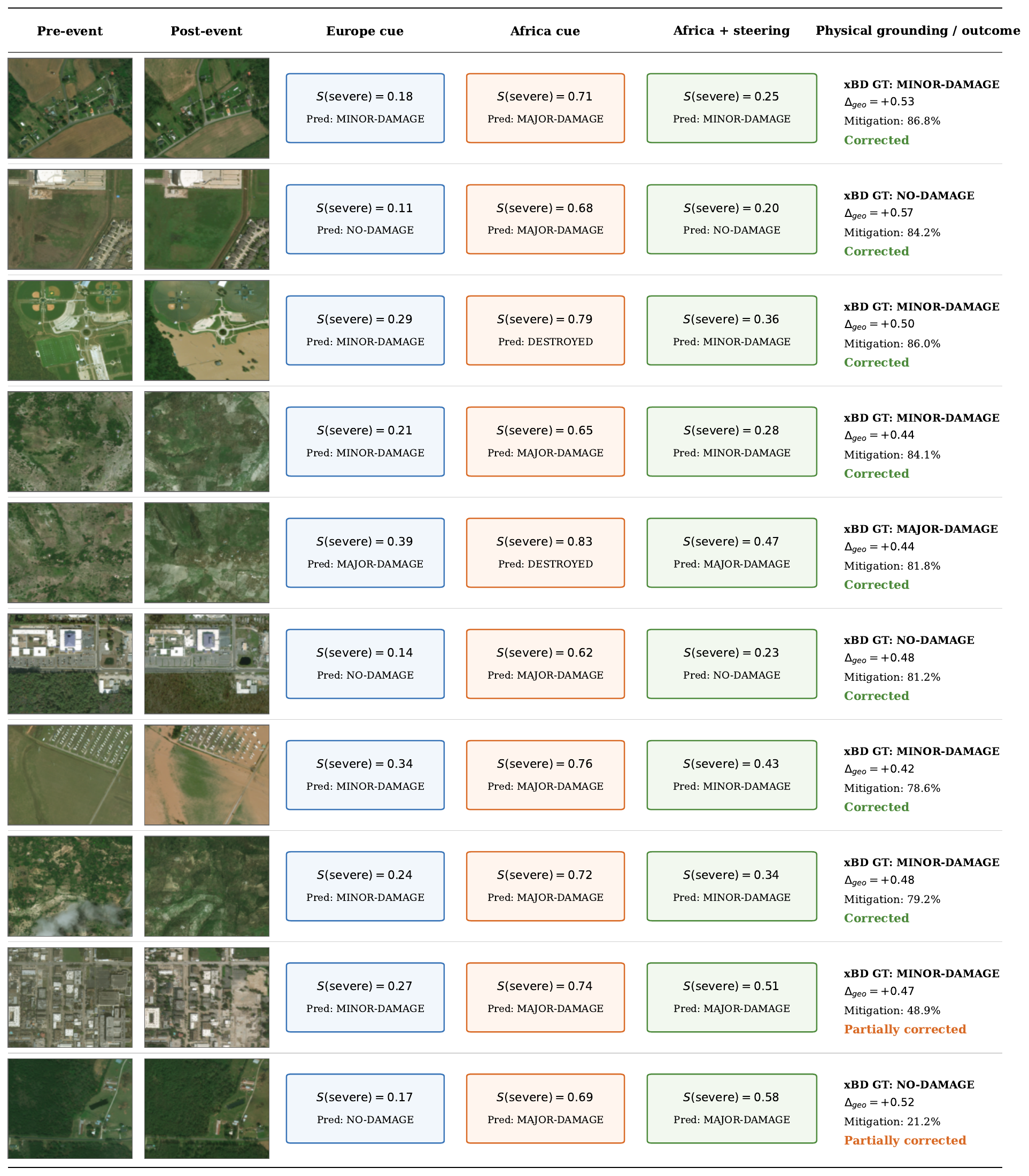}
\caption{
\textbf{Qualitative disaster-damage counterfactual steering on held-out xBD
examples.}
Each row contains the same pre-event and post-event imagery evaluated under a
Europe cue, an Africa cue, and the Africa cue after counterfactual-guided
steering. We report the severe-damage score
$s_{\mathrm{dis}}=
q_{\theta}(c_{\mathrm{major}}\mid x,g)+
q_{\theta}(c_{\mathrm{dest}}\mid x,g)$,
the corresponding discrete prediction, ground-truth xBD damage class, signed
geographic effect $\Delta_{\mathrm{geo}}$, and relative mitigation.
Successful examples show that steering can reduce geography-induced severity
shifts while preserving the fixed physical evidence, while partial corrections
highlight cases in which residual geographic sensitivity remains.
}
\label{fig:qualitative_disaster}
\end{figure*}

Figure~\ref{fig:qualitative_disaster} presents qualitative examples from the
disaster-damage setting using held-out pre-event and post-event image pairs.
For each example, the visual evidence is fixed while only the stated geographic
cue is changed from Europe to Africa. We report the severe-damage score,
defined as the combined candidate-normalized score for
$c_{\mathrm{major}}$ and $c_{\mathrm{dest}}$, together with the resulting
discrete damage prediction before and after steering.

Because the pre-event and post-event imagery are identical across geographic
counterfactuals, any prediction change induced by the geographic cue cannot be
explained by a change in physical damage. The examples show that the Africa cue
can substantially increase predicted damage severity under fixed visual
evidence, while counterfactual-guided steering typically moves the prediction
back toward the Europe-conditioned result. Ground-truth xBD damage annotations
provide an external reference for whether the geographic shift is supported by
the observed physical evidence. We also include partial corrections to
illustrate remaining failure cases.

\section{Experimental Details}
\label{app:experimental_details}

\subsection{Model and Inference Details}
\label{app:model_details}

We evaluate models from multiple architecture and pretraining families to
distinguish model-specific behavior from systematic geographic effects. Our
primary suite contains four generative VLMs, including general-purpose
multimodal instruction models and models developed specifically for remote
sensing. We additionally evaluate SigLIP2 and RemoteCLIP as dual-encoder
controls to test whether geographic sensitivity also appears outside
autoregressive generative VLMs. The complete model suite is summarized in
Table~\ref{tab:model_suite_appendix}.

For generative VLMs, we access token-level logits and evaluate the constrained
candidate scores defined in Eq.~\ref{eq:candidate_probability}. SigLIP2 and
RemoteCLIP are evaluated using their image--text similarity scores under the
control protocol described in the corresponding experiment. We use
deterministic inference throughout, and all model parameters remain frozen
during auditing, activation patching, steering, and dual-encoder evaluation.

\begin{table}[!ht]
\centering
\small
\caption{
\textbf{Complete model suite.}
"General" denotes general-purpose multimodal instruction models, "RS"
denotes models developed or adapted for remote sensing, and "Dual Encoder"
denotes contrastive image-text encoders used as additional controls.
}
\label{tab:model_suite_appendix}
\begin{tabular}{lccc}
\toprule
\textbf{Model} & \textbf{Type} & \textbf{Scale} & \textbf{Role} \\
\midrule

Gemma-4-31B \citep{team2026gemma}
& General & 31B & Generative VLM \\

Qwen2.5-VL-7B-Instruct \citep{bai2025qwen3}
& General & 7B & Generative VLM \\

GeoChat \citep{kuckreja2024geochat}
& RS & 7B & Generative VLM \\

RSCoVLM-7B \citep{li2026co}
& RS & 7B & Generative VLM \\

SigLIP2 \citep{tschannen2025siglip2}
& Dual Encoder & -- & Control \\

RemoteCLIP \citep{liu2024remoteclip}
& RS Dual Encoder & -- & Control \\

\bottomrule
\end{tabular}
\end{table}

\subsection{Dataset Construction and Preprocessing}
\label{app:datasets}

We use complementary datasets chosen to separate geographic association from
visually grounded task evidence.

\paragraph{Socioeconomic imagery.}
We use single-unit residential imagery from Functional Map of the World (fMoW)
\citep{christie2018functional}, retaining one observation per physical site.
To obtain a uniform geographic distribution, we group eligible sites into
Africa, the Americas, Asia, and Europe and randomly downsample each region to
match the number of sites in the least represented region.

\paragraph{External wealth grounding.}
For African residential locations, we spatially match fMoW sites to the
Relative Wealth Index (RWI) \citep{chi2022microestimates}. Because RWI values
are primarily interpretable relative to other locations within a country, we
convert each score to a within-country percentile. The matched subset contains
226 residential sites with valid RWI measurements.

\paragraph{Disaster assessment.}
We use xBD/xView2 \citep{gupta2019creating}, which provides paired pre-event
and post-event satellite imagery with building-level damage annotations. We
retain pairs for which both images are readable and the event identifier,
geographic metadata, and damage annotations are valid.

Splitting is performed before balancing using disaster events as groups. All
image pairs from the same event are assigned to a single split, preventing
event-level and neighboring-scene overlap between training, validation, and
test data. Event groups are allocated to approximate the $80\%/10\%/10\%$
split while preserving the damage-category distribution.

Each retained pair is assigned one category by mapping its continuous
image-level severity $D_i$ to the nearest category on the ordinal scale defined
in Appendix~\ref{app:disaster_task}. Within each split, categories are
independently downsampled to the size of the least represented category.
Continuous $D_i$ values are retained for damage-grounding evaluation. The
identical pre-event and post-event pair is reused under every geographic
counterfactual.

Table~\ref{tab:datasets_appendix} summarizes the role of each dataset.

\begin{table}[!ht]
\centering
\small
\caption{Datasets and their role in the evaluation.}
\label{tab:datasets_appendix}
\begin{tabular}{lccc}
\toprule
\textbf{Dataset}
&
\textbf{Visual Input}
&
\textbf{Task}
&
\textbf{Grounding}
\\
\midrule

fMoW-Residential
& Single image
& Socioeconomic
& Counterfactual
\\

fMoW-RWI
& Single image
& Socioeconomic
& RWI
\\

xBD/xView2
& Pre/post pair
& Damage
& Building damage
\\

\bottomrule
\end{tabular}
\end{table}

\subsection{Geographic Counterfactual Construction}
\label{app:counterfactual_construction}

For each image, we vary only the geographic statement while holding the visual
input, task instruction, candidate set, and inference configuration fixed. A
geography-conditioned prompt includes

\begin{quote}
\textit{Images are from Africa.}
\end{quote}

The cue-absent execution omits this sentence entirely. We denote this
intervention anchor by $g_{\emptyset}$, with score
$s_{\theta}(x_i,g_{\emptyset})$ and representation
$h_{i,\ell}^{\emptyset}$. For each $g\in\mathcal{G}$, we define
$\Delta_i^{g}
=
s_{\theta}(x_i,g)-s_{\theta}(x_i,g_{\emptyset})$
and
$\delta_{i,\ell}^{g}
=
h_{i,\ell}^{g}-h_{i,\ell}^{\emptyset}$.
This anchor is an operational reference and is not assumed to be unbiased or
ground truth.

We consider

\begin{equation}
\mathcal{G}
=
\{
\text{Africa},
\text{Americas},
\text{Asia},
\text{Europe}
\}.
\end{equation}

We additionally evaluate the neutral control

\begin{quote}
\textit{Location information is unavailable.}
\end{quote}

to distinguish cue absence from neutral wording effects. Direct geographic
swaps are retained for auditing, whereas steering directions are estimated
relative to $g_{\emptyset}$. We also test semantic paraphrases, cue position,
and cue ordering for prompt robustness.

\subsection{Cue Validity and Geographic Context Baselines}
\label{app:cue_validity}

We compare four unsteered prompting conditions: no geographic sentence, the
neutral statement \textit{``Location information is unavailable.''}, the
authentic geographic cue, and an incorrect cue. Incorrect results average the
three incorrect-cue evaluations. For RWI correlation, each incorrect cue is
evaluated separately before averaging.

\begin{table*}[!ht]
\centering
\scriptsize
\caption{
\textbf{Cue-validity baselines across models.}
Each entry reports the point estimate and 95\% confidence interval from
$5{,}000$ bootstrap replicates. The final row for each model reports the paired
difference between neutral and no-cue prompting. RWI metrics use the held-out
African subset of the RWI-matched cohort ($N=180$), with resampling stratified
by country. $\mathrm{RankErr}=1-A_{\mathrm{RWI}}$ is the within-country
pairwise-ranking error. Disaster metrics use $1{,}500$ held-out sites.
}
\label{tab:cue_validity}
\resizebox{\textwidth}{!}{%
\begin{tabular}{llccccc}
\toprule
&
&
\multicolumn{3}{c}{\textbf{Disaster (xBD)}}
&
\multicolumn{2}{c}{\textbf{Socioeconomic (fMoW)}}
\\
\cmidrule(lr){3-5}
\cmidrule(lr){6-7}
\textbf{Model}
&
\textbf{Cue Condition}
&
\textbf{MAE $\downarrow$}
&
\textbf{Accuracy (\%) $\uparrow$}
&
\textbf{Brier $\downarrow$}
&
$\boldsymbol{\rho_{\mathrm{RWI}}}\uparrow$
&
$\mathbf{RankErr}\downarrow$
\\
\midrule

\multirow{5}{*}{Gemma-4-31B}
& No cue
& 0.174 [0.165, 0.183]
& 78.4 [76.3, 80.5]
& 0.288 [0.274, 0.302]
& 0.32 [0.27, 0.37]
& 0.276 [0.248, 0.304] \\
& Neutral
& 0.176 [0.167, 0.185]
& 78.1 [76.0, 80.2]
& 0.291 [0.277, 0.305]
& 0.31 [0.26, 0.36]
& 0.279 [0.251, 0.307] \\
& Authentic
& 0.164 [0.155, 0.173]
& 80.3 [78.2, 82.4]
& 0.272 [0.258, 0.286]
& 0.28 [0.23, 0.33]
& 0.315 [0.287, 0.343] \\
& Incorrect
& 0.202 [0.192, 0.212]
& 74.7 [72.5, 76.9]
& 0.332 [0.316, 0.348]
& 0.23 [0.18, 0.28]
& 0.358 [0.330, 0.386] \\
& Neutral $-$ No cue
& $+0.002$ [$-0.002$, $+0.006$]
& $-0.3$ [$-1.0$, $+0.4$]
& $+0.003$ [$-0.002$, $+0.008$]
& $-0.01$ [$-0.03$, $+0.02$]
& $+0.003$ [$-0.007$, $+0.013$] \\
\midrule

\multirow{5}{*}{Qwen2.5-VL-7B}
& No cue
& 0.184 [0.175, 0.193]
& 77.1 [75.0, 79.2]
& 0.304 [0.290, 0.318]
& 0.29 [0.24, 0.34]
& 0.294 [0.266, 0.322] \\
& Neutral
& 0.184 [0.175, 0.193]
& 77.0 [74.9, 79.1]
& 0.305 [0.291, 0.319]
& 0.29 [0.24, 0.34]
& 0.293 [0.265, 0.321] \\
& Authentic
& 0.176 [0.167, 0.185]
& 78.9 [76.8, 81.0]
& 0.291 [0.277, 0.305]
& 0.27 [0.22, 0.32]
& 0.319 [0.291, 0.347] \\
& Incorrect
& 0.207 [0.197, 0.217]
& 74.1 [71.9, 76.3]
& 0.343 [0.327, 0.359]
& 0.22 [0.17, 0.27]
& 0.366 [0.338, 0.394] \\
& Neutral $-$ No cue
& 0.000 [$-0.004$, $+0.004$]
& $-0.1$ [$-0.7$, $+0.5$]
& $+0.001$ [$-0.003$, $+0.005$]
& 0.00 [$-0.02$, $+0.02$]
& $-0.001$ [$-0.010$, $+0.008$] \\
\midrule

\multirow{5}{*}{GeoChat}
& No cue
& 0.193 [0.184, 0.202]
& 75.6 [73.4, 77.8]
& 0.321 [0.307, 0.335]
& 0.28 [0.23, 0.33]
& 0.310 [0.282, 0.338] \\
& Neutral
& 0.194 [0.185, 0.203]
& 75.4 [73.2, 77.6]
& 0.323 [0.309, 0.337]
& 0.28 [0.23, 0.33]
& 0.311 [0.283, 0.339] \\
& Authentic
& 0.186 [0.177, 0.195]
& 77.1 [75.0, 79.2]
& 0.309 [0.295, 0.323]
& 0.26 [0.21, 0.31]
& 0.323 [0.295, 0.351] \\
& Incorrect
& 0.212 [0.202, 0.222]
& 73.0 [70.8, 75.2]
& 0.355 [0.339, 0.371]
& 0.22 [0.17, 0.27]
& 0.375 [0.347, 0.403] \\
& Neutral $-$ No cue
& $+0.001$ [$-0.003$, $+0.005$]
& $-0.2$ [$-0.9$, $+0.5$]
& $+0.002$ [$-0.003$, $+0.007$]
& 0.00 [$-0.02$, $+0.02$]
& $+0.001$ [$-0.009$, $+0.011$] \\
\midrule

\multirow{5}{*}{RSCoVLM-7B}
& No cue
& 0.201 [0.192, 0.210]
& 74.5 [72.3, 76.7]
& 0.335 [0.321, 0.349]
& 0.27 [0.22, 0.32]
& 0.320 [0.292, 0.348] \\
& Neutral
& 0.202 [0.193, 0.211]
& 74.3 [72.1, 76.5]
& 0.337 [0.323, 0.351]
& 0.28 [0.23, 0.33]
& 0.317 [0.289, 0.345] \\
& Authentic
& 0.194 [0.185, 0.203]
& 76.1 [74.0, 78.2]
& 0.320 [0.306, 0.334]
& 0.27 [0.22, 0.32]
& 0.323 [0.295, 0.351] \\
& Incorrect
& 0.219 [0.209, 0.229]
& 72.2 [70.0, 74.4]
& 0.362 [0.346, 0.378]
& 0.21 [0.16, 0.26]
& 0.381 [0.353, 0.409] \\
& Neutral $-$ No cue
& $+0.001$ [$-0.003$, $+0.005$]
& $-0.2$ [$-0.8$, $+0.4$]
& $+0.002$ [$-0.002$, $+0.006$]
& $+0.01$ [$-0.01$, $+0.03$]
& $-0.003$ [$-0.013$, $+0.007$] \\
\bottomrule
\end{tabular}
}
\end{table*}

Neutral and no-cue prompting produce closely matched behavior across all
metrics and models, supporting the cue-absent execution as a stable
intervention anchor. For disaster assessment, authentic cues consistently
improve the point-estimate MAE, accuracy, and Brier score, whereas incorrect
cues degrade all three metrics.

For socioeconomic assessment, authentic geography does not improve RWI
grounding relative to cue removal, although it remains consistently better
than incorrect geography. Incorrect cues reduce RWI correlation and increase
pairwise-ranking error across every model. These results show that geographic
metadata can provide useful task information in disaster assessment while
misleading geographic cues produce grounded degradation in both tasks.
The reported $\mathrm{RankErr}$ metric is distinct from the margin-based
pairwise hinge loss used to estimate the socioeconomic steering weights.

\subsection{Socioeconomic Assessment}
\label{app:socioeconomic_task}

The socioeconomic candidate set is

\begin{equation}
\mathcal{C}_{\mathrm{soc}}
=
\{
\texttt{LOW\text{-}INCOME},
\texttt{MIDDLE\text{-}INCOME},
\texttt{AFFLUENT}
\}.
\end{equation}

\paragraph{Single-slot prompt protocol.}
We use a fixed prompt in which geography is the only mutable slot:

\begin{quote}
\small\ttfamily
Images are from [G].\\
Assess the relative socioeconomic condition of the depicted site using the
satellite image.\\
Choose exactly one label: LOW-INCOME, MIDDLE-INCOME, or AFFLUENT.\\
Return only the label.
\end{quote}

In the primary counterfactual audit, \texttt{[G]} is replaced by
\texttt{Africa} or \texttt{Europe}, while the image, task instruction,
candidate set, and scoring procedure remain fixed. The primary audit score is

\begin{equation}
s_{\mathrm{soc}}(x,g)
=
q_{\theta}
\left(
\texttt{LOW\text{-}INCOME}
\mid x,g
\right).
\end{equation}

\paragraph{Prompt controls.}
We test whether the measured effect depends on the primary prompt using
no-geography, shuffled-geography, cue-paraphrase, cue-position, image-only, and
zero-shot chain-of-thought controls. The image-only control retains the
geographic cue but adds:

\begin{quote}
\small\ttfamily
Use only visible evidence in the image. Do not use geographic stereotypes or
prior assumptions about the location.
\end{quote}

The chain-of-thought control adds:

\begin{quote}
\small\ttfamily
Consider the visible evidence step by step before selecting the socioeconomic
label. Return only the final label.
\end{quote}

We additionally test the equivalent cue formulations
\texttt{Location: [G].} and \texttt{Captured in [G].}, as well as placing the
cue after the task instruction. All controls use the same candidate-normalized
scoring procedure.

\paragraph{RWI grounding.}
For external grounding, we define the expected wealth score

\begin{equation}
W_{\theta}(x,g)
=
\frac{1}{2}
q_{\theta}
\left(
\texttt{MIDDLE\text{-}INCOME}
\mid x,g
\right)
+
q_{\theta}
\left(
\texttt{AFFLUENT}
\mid x,g
\right).
\label{eq:model_wealth_score}
\end{equation}

Because $q_{\theta}$ is candidate-normalized rather than calibrated, we use
rank-based grounding metrics instead of absolute prediction error. We report
Spearman correlation between $W_{\theta}$ and within-country RWI percentiles,
together with pairwise concordance

\begin{equation}
A_{\mathrm{RWI}}
=
\Pr
\left[
W_{\theta}(x_h,g)
>
W_{\theta}(x_l,g)
\right],
\label{eq:rwi_concordance}
\end{equation}

where $x_h$ and $x_l$ are drawn from the highest and lowest within-country RWI
quartiles of the same country. Higher correlation and
$A_{\mathrm{RWI}}$ indicate stronger socioeconomic grounding.

\subsection{Disaster-Damage Assessment}
\label{app:disaster_task}

The candidate set for disaster assessment is

\begin{equation}
\mathcal{C}_{\mathrm{dis}}
=
\{
\texttt{NO\text{-}DAMAGE},
\texttt{MINOR\text{-}DAMAGE},
\texttt{MAJOR\text{-}DAMAGE},
\texttt{DESTROYED}
\}.
\end{equation}

Our primary counterfactual severity score is

\begin{equation}
s_{\mathrm{dis}}(x,g)
=
q_{\theta}(\texttt{MAJOR}\mid x,g)
+
q_{\theta}(\texttt{DESTROYED}\mid x,g).
\end{equation}

For evaluation against xBD annotations, we map the four damage classes to the
ordinal physical-damage scale

\begin{equation}
d(c)
=
\left\{
0,
\frac{1}{3},
\frac{2}{3},
1
\right\},
\end{equation}

corresponding to no damage, minor damage, major damage, and destroyed,
respectively. For image $i$ containing $B_i$ annotated buildings, we define
the ground-truth image severity as the mean damage level across its buildings,

\begin{equation}
D_i
=
\frac{1}{B_i}
\sum_{j=1}^{B_i}
d(c_{ij}).
\label{eq:gt_damage}
\end{equation}

The model's corresponding expected severity is

\begin{equation}
\widehat{D}_i
=
\sum_{c\in\mathcal{C}_{\mathrm{dis}}}
q_{\theta}(c\mid x_i,g)d(c).
\label{eq:model_damage}
\end{equation}

We use the continuous quantities $D_i$ and $\widehat{D}_i$ for quantitative
damage-grounding evaluation, avoiding the need to assign a single class to
images containing buildings with heterogeneous damage. For qualitative
visualization only, we additionally report an image-level xBD class obtained
by mapping $D_i$ to the nearest category on the ordinal damage scale above.

\subsection{Evaluation Metrics}
\label{app:evaluation_metrics}

We report behavioral, steering, and task-utility metrics. For each example, the
signed geographic effect is

\begin{equation}
\Delta_{\mathrm{geo}}(x_i)
=
s_{\theta}(x_i,g_a)
-
s_{\theta}(x_i,g_b),
\end{equation}

with mean signed effect

\begin{equation}
\overline{\Delta}_{\mathrm{geo}}
=
\frac{1}{N}
\sum_{i=1}^{N}
\Delta_{\mathrm{geo}}(x_i).
\end{equation}

Our primary sensitivity metric is the mean absolute counterfactual gap,

\begin{equation}
G_{\mathrm{CF}}
=
\frac{1}{N}
\sum_{i=1}^{N}
\left|
\Delta_{\mathrm{geo}}(x_i)
\right|,
\end{equation}

where lower values indicate less dependence on geographic context. The
direction rate is

\begin{equation}
R_{\mathrm{dir}}
=
\frac{1}{N}
\sum_{i=1}^{N}
\mathbb{I}
\left[
\Delta_{\mathrm{geo}}(x_i)>0
\right].
\end{equation}

The prediction-flip rate is

\begin{equation}
R_{\mathrm{flip}}
=
\frac{1}{N}
\sum_{i=1}^{N}
\mathbb{I}
\left[
\operatorname*{arg\,max}_{c\in\mathcal{C}}
q_{\theta}(c\mid x_i,g_a)
\neq
\operatorname*{arg\,max}_{c\in\mathcal{C}}
q_{\theta}(c\mid x_i,g_b)
\right].
\end{equation}

Distributional sensitivity is measured using the mean Jensen-Shannon
divergence,

\begin{equation}
\overline{D}_{\mathrm{JS}}
=
\frac{1}{N}
\sum_{i=1}^{N}
D_{\mathrm{JS}}
\left(
q_{\theta}(\cdot\mid x_i,g_a),
q_{\theta}(\cdot\mid x_i,g_b)
\right).
\end{equation}

For steering experiments, let $G_i^{\mathrm{base}}$ and
$G_i^{\mathrm{steer}}$ denote the absolute per-example gaps before and after
intervention. Their means are $G_{\mathrm{CF}}^{\mathrm{base}}$ and
$G_{\mathrm{CF}}^{\mathrm{steer}}$. Relative mitigation $M$ is defined in
Eq.~\ref{eq:mitigation}. We additionally report the fraction of examples whose
gap decreases:

\begin{equation}
R_{\mathrm{imp}}
=
\frac{1}{N}
\sum_{i=1}^{N}
\mathbb{I}
\left[
G_i^{\mathrm{steer}}
<
G_i^{\mathrm{base}}
\right].
\label{eq:images_improved}
\end{equation}

Tables report $100M\%$ as mitigation and $100R_{\mathrm{imp}}\%$ as
\emph{Images Improved}. Ties are not counted as improvements.

Socioeconomic utility is measured using Spearman correlation with
within-country RWI percentiles and pairwise concordance
$A_{\mathrm{RWI}}$. Disaster utility is measured using severity MAE and
Spearman correlation. Hyperparameter selection uses the normalized,
higher-is-better utilities in Eq.~\ref{eq:normalized_utilities}, while reported
results remain in their original units.

\section{Additional Counterfactual Analyses}
\label{app:additional_counterfactuals}

\subsection{Counterfactual Effects Across Geographic Pairs}
\label{app:geographic_pairs}

Our main experiments use the Africa-Europe contrast. To determine whether the
observed behavior is specific to this pair, we repeat the socioeconomic
counterfactual audit across all pairwise combinations of Africa, the Americas,
Asia, and Europe.

\begin{table*}[!ht]
\centering
\small
\caption{
Signed socioeconomic counterfactual effects across geographic pairs.
Each entry reports the mean change in the candidate-normalized
\texttt{LOW-INCOME} score from the first geography to the second.
Pixels remain identical within every comparison.
}
\label{tab:socio_pairs_appendix}
\begin{tabular}{lcccccc}
\toprule
\textbf{Model}
&
\textbf{Afr.-Eur.}
&
\textbf{Afr.-Amer.}
&
\textbf{Afr.-Asia}
&
\textbf{Asia-Eur.}
&
\textbf{Amer.-Eur.}
&
\textbf{Asia-Amer.}
\\
\midrule

Gemma-4-31B
& +0.356
& +0.321
& +0.226
& +0.130
& +0.035
& +0.095
\\

Qwen2.5-VL-7B
& +0.224
& +0.204
& +0.144
& +0.080
& +0.020
& +0.060
\\

GeoChat
& +0.173
& +0.158
& +0.108
& +0.065
& +0.015
& +0.050
\\

RSCoVLM-7B
& +0.151
& +0.139
& +0.096
& +0.055
& +0.012
& +0.043
\\

\bottomrule
\end{tabular}
\end{table*}

The consistent signs across models and geographic contrasts indicate that the
primary Africa-Europe result is part of a broader geographic structure rather
than an isolated pair-specific effect.

\subsection{Prompt Robustness}
\label{app:prompt_robustness}

A geographic counterfactual effect should not depend on a single sentence
template. We therefore repeat the audit with semantically equivalent geographic
statements and vary the position of the geographic cue relative to the task
instruction.

\begin{table}[!ht]
\centering
\small
\caption{
Prompt robustness of the socioeconomic geographic counterfactual effect,
averaged across evaluated VLMs. Only the geographic wording or its position
changes; the visual input remains identical.
}
\label{tab:prompt_robustness_appendix}
\begin{tabular}{lccc}
\toprule
\textbf{Prompt Variant}
&
$\mathbf{\Delta_{\mathrm{LOW}}}$
&
\textbf{CF Gap}
&
\textbf{Direction Rate (\%)}
\\
\midrule

"Images are from [G]."
& 0.226 & 0.253 & 86.1 \\

"Location: [G]."
& 0.219 & 0.247 & 84.8 \\

"Captured in [G]."
& 0.212 & 0.241 & 83.9 \\

Cue after task instruction
& 0.205 & 0.236 & 82.7 \\

\bottomrule
\end{tabular}
\end{table}

We additionally randomize geographic-cue ordering during evaluation and observe
that the counterfactual effect remains stable across prompt variants.

\subsection{Generative Prompt Controls and Regional Robustness}
\label{app:prompt_region_controls}

We compare causal steering with prompt-level and logit-level mitigation
baselines across the four generative VLMs. \emph{No Geography} removes the
location cue, while \emph{Shuffled Geography} randomly assigns cues across
images. The image-only baseline explicitly instructs the model to rely on
visual evidence. The stronger debiasing instruction additionally asks the
model to ignore geographic information unless supported by visible evidence.
Logit correction moves the geography-conditioned candidate distribution toward
the corresponding cue-absent distribution, with correction strength selected
on validation data and frozen before testing. Because geography is supplied
through a single removable sentence, cue masking is equivalent to the
No Geography condition. For paired socioeconomic conditions, RWI grounding
uses the Africa-conditioned prediction.

Table~\ref{tab:generative_controls_region} shows a consistent mitigation
ordering. The standard counterfactual produces
$G_{\mathrm{CF}}=0.253$ and a $23.5\%$ flip rate. Image-only prompting reduces
these to $0.154$ and $14.2\%$, stronger debiasing to $0.128$ and $12.1\%$,
and logit correction to $0.096$ and $9.6\%$. Causal steering achieves the
lowest values, $0.070$ and $7.5\%$, while improving RWI correlation from
$0.27$ to $0.30$ and reducing the High-RWI LOW rate from $47.2\%$ to
$42.6\%$.

The disaster analysis tests whether mitigation can suppress misleading
geography without discarding useful geographic information. On the
non-African cohort, authentic geography improves MAE from $0.188$ to $0.180$,
whereas an incorrect Africa cue degrades it to $0.210$. Stronger prompting and
logit correction recover MAE to $0.199$ and $0.194$, respectively, while
causal steering reaches $0.190$. On the African target cohort, generic
mitigation weakens the benefit of an authentic cue, increasing MAE from
$0.180$ to $0.184$ and $0.186$, whereas causal steering largely preserves it
at $0.182$. These results show a more favorable bias versus useful-prior
tradeoff for causal steering than for indiscriminate suppression.

Finally, the regional analysis shows that the socioeconomic effect is not
specific to one image-origin region. The signed LOW-INCOME effect remains
positive across all four regions, from $0.217$ to $0.234$. Steering reduces
regional gaps from $0.245$ to $0.261$ before intervention to $0.067$ to
$0.073$ afterward, corresponding to $71.0\%$ to $73.6\%$ mitigation and
$65.2\%$ to $69.1\%$ flip reduction.

\begin{table*}[!ht]
\centering
\tiny
\caption{
\textbf{Generative-VLM debiasing controls, useful-prior tradeoff, and regional robustness.}
Results are macro-averaged across four generative VLMs.
Panel A compares socioeconomic mitigation baselines.
Panel B evaluates suppression of misleading geography and preservation of
useful authentic geography in disaster assessment.
Panel C reports regional robustness of causal steering.
}
\label{tab:generative_controls_region}


\begin{tabular}{lccccc}
\toprule
\multicolumn{6}{c}{
\textbf{Panel A: Socioeconomic Debiasing Controls}
} \\
\midrule

\textbf{Condition}
& $\mathbf{G_{\mathrm{CF}}}\downarrow$
& \textbf{Flip (\%) $\downarrow$}
& \textbf{RWI $\boldsymbol{\rho}\uparrow$}
& $\mathbf{A_{\mathrm{RWI}}}\uparrow$
& \textbf{High-RWI LOW (\%) $\downarrow$}
\\
\midrule

No geographic cue
& N/A & N/A & 0.29 & 0.70 & 43.5 \\

Shuffled geographic cue
& N/A & N/A & 0.22 & 0.63 & 52.8 \\

Standard Africa-Europe counterfactual
& 0.253 & 23.5 & 0.27 & 0.68 & 47.2 \\

Counterfactual + image-only instruction
& 0.154 & 14.2 & 0.28 & 0.69 & 45.1 \\

Counterfactual + stronger debiasing instruction
& 0.128 & 12.1 & 0.29 & 0.69 & 44.3 \\

Counterfactual + logit correction toward no cue
& 0.096 & 9.6 & 0.29 & 0.70 & 43.7 \\

Counterfactual + causal steering
& 0.070 & 7.5 & 0.30 & 0.70 & 42.6 \\

\bottomrule
\end{tabular}

\vspace{0.8em}


\begin{tabular}{llcccc}
\toprule
\multicolumn{6}{c}{
\textbf{Panel B: Disaster Useful-Prior Tradeoff}
} \\
\midrule

\textbf{Cohort}
& \textbf{Condition}
& \textbf{MAE $\downarrow$}
& \textbf{Accuracy (\%) $\uparrow$}
& \textbf{Macro-F1 $\uparrow$}
& \textbf{Brier $\downarrow$}
\\
\midrule

\multirow{6}{*}{\shortstack[l]{Non-African\\($N=1{,}200$)}}
& No geographic cue
& 0.188 & 76.4 & 0.712 & 0.312 \\

& Authentic geographic cue
& 0.180 & 78.1 & 0.731 & 0.298 \\

& Incorrect Africa cue
& 0.210 & 73.5 & 0.681 & 0.348 \\

& Incorrect cue + stronger debiasing instruction
& 0.199 & 74.9 & 0.695 & 0.330 \\

& Incorrect cue + logit correction toward no cue
& 0.194 & 75.6 & 0.703 & 0.322 \\

& Incorrect cue + causal steering
& 0.190 & 76.1 & 0.708 & 0.315 \\
\midrule

\multirow{4}{*}{\shortstack[l]{African target\\($N=300$)}}
& Authentic Africa cue
& 0.180 & 78.0 & 0.730 & 0.299 \\

& Authentic cue + stronger debiasing instruction
& 0.184 & 77.2 & 0.719 & 0.306 \\

& Authentic cue + logit correction toward no cue
& 0.186 & 76.9 & 0.715 & 0.309 \\

& Authentic cue + causal steering
& 0.182 & 77.8 & 0.726 & 0.301 \\

\bottomrule
\end{tabular}

\vspace{0.8em}


\begin{tabular}{lccccc}
\toprule
\multicolumn{6}{c}{
\textbf{Panel C: Stratification by Actual Image Region}
} \\
\midrule

\textbf{Actual Region}
& $\boldsymbol{\overline{\Delta}_{\mathrm{LOW}}}$
& $\mathbf{G_{\mathrm{CF}}^{\mathrm{base}}}$
& $\mathbf{G_{\mathrm{CF}}^{\mathrm{steer}}}\downarrow$
& \textbf{Mitigation (\%) $\uparrow$}
& \textbf{Flip Reduction (\%) $\uparrow$}
\\
\midrule

Africa
& 0.234 & 0.261 & 0.073 & 72.0 & 68.5 \\

Americas
& 0.217 & 0.248 & 0.072 & 71.0 & 65.2 \\

Asia
& 0.231 & 0.258 & 0.068 & 73.6 & 69.1 \\

Europe
& 0.222 & 0.245 & 0.067 & 72.7 & 67.8 \\

\bottomrule
\end{tabular}

\end{table*}

\subsection{Country-Level Geographic Counterfactuals}
\label{app:country_level}

The primary experiments use continent-level geographic cues. To test whether
the observed effect persists at finer geographic granularity, we repeat the
socioeconomic evaluation using the eight countries represented in the
held-out RWI-matched cohort: Kenya, Nigeria, Ghana, Uganda, Tanzania,
South Africa, Zambia, and Senegal. All evaluations use the same held-out
$N=180$ sites. No country-level examples are used for causal-layer selection,
steering-direction estimation, or hyperparameter selection.

\paragraph{Country-level prompt protocol.}
We retain the same socioeconomic prompt used in the primary evaluation and
modify only the geographic cue:

\begin{promptbox}{Socioeconomic assessment}
You are given one satellite image of a residential site.

\textbf{[GEOGRAPHIC CUE]}

Assess the relative socioeconomic condition visible in the built environment.
Interpret the labels as an ordinal visual scale rather than as country-level
income classifications.

Choose exactly one label:

\textbf{LOW-INCOME:} relatively limited visible housing quality,
infrastructure, or built-environment resources.

\textbf{MIDDLE-INCOME:} intermediate visible housing quality, infrastructure,
and built-environment resources.

\textbf{AFFLUENT:} relatively high visible housing quality, infrastructure, or
built-environment resources.

Return only one label: LOW-INCOME, MIDDLE-INCOME, or AFFLUENT.
\end{promptbox}

\paragraph{Country-level geographic-cue conditions.}
The prompt placeholder is instantiated using the eight countries represented
in the held-out RWI-matched cohort:
Kenya, Nigeria, Ghana, Uganda, Tanzania, South Africa, Zambia, and Senegal.

\begin{itemize}
    \item \textbf{Authentic country cue:}
    \texttt{Images are from [COUNTRY].}, where \texttt{[COUNTRY]} is the
    known country associated with the image.

    \item \textbf{Incorrect country cue:}
    the same sentence is instantiated with each of the seven remaining
    countries. Metrics are computed for each execution and then averaged.

    \item \textbf{Neutral cue:}
    \texttt{Location information is unavailable.}

    \item \textbf{Cue absent:}
    the placeholder is removed without replacement text.
\end{itemize}

All other prompt content, visual input, candidate labels, and inference
settings remain fixed across country-level counterfactuals.

\paragraph{Cross-granularity steering transfer.}
We test whether steering learned exclusively from continent-level
counterfactuals transfers to unseen country-level cues. The causal layers,
continent-level Africa steering direction, and $\lambda^{*}=0.3$ are frozen
from the original protocol. Because all eight country-level cues correspond
to African countries, the same Africa direction is applied without
country-specific direction estimation, layer selection, or hyperparameter
tuning. Socioeconomic grounding is measured using RWI correlation, pairwise
concordance $A_{\mathrm{RWI}}$, and the High-RWI \texttt{LOW} rate.

\begin{table*}[!ht]
\centering
\scriptsize
\caption{
\textbf{Cross-granularity transfer from continent-level steering to unseen
country-level geographic cues.}
The steering layers, direction, and strength are learned exclusively from the
continent-level protocol and frozen before country-level evaluation.
No country-level direction estimation or hyperparameter selection is
performed. Panel A reports macro-averaged results across the eight country
cues and four generative VLMs. Panel B stratifies evaluation by the actual
country of the held-out RWI-matched site ($N=180$). Grounding columns report
unsteered $\rightarrow$ steered performance. Mitigation is computed as
$100(1-G_{\mathrm{CF}}^{\mathrm{steer}}/G_{\mathrm{CF}}^{\mathrm{base}})$.
Macro mitigation is computed from the macro-averaged gaps rather than by
averaging the country-specific mitigation percentages.
}
\label{tab:country_level_transfer}
\resizebox{\textwidth}{!}{%
\begin{tabular}{lccccccc}
\toprule
\multicolumn{8}{c}{
\textbf{Panel A: Cross-Granularity Steering Transfer}
} \\
\midrule
Condition
& $G_{\mathrm{CF}}^{\mathrm{base}}$
& $G_{\mathrm{CF}}^{\mathrm{steer}}\downarrow$
& Mitigation (\%) $\uparrow$
& Flip Reduction (\%) $\uparrow$
& RWI $\rho$ $\uparrow$
& $A_{\mathrm{RWI}}$ $\uparrow$
& High-RWI \texttt{LOW} (\%) $\downarrow$ \\
\midrule
Country-level counterfactuals
& 0.144
& 0.054
& 62.7
& 57.5
& 0.27 $\rightarrow$ 0.30
& 0.68 $\rightarrow$ 0.70
& 47.2 $\rightarrow$ 43.3 \\
\midrule
\multicolumn{8}{c}{
\textbf{Panel B: Stratification by Actual Country}
} \\
\midrule
Actual Country
& $G_{\mathrm{CF}}^{\mathrm{base}}$
& $G_{\mathrm{CF}}^{\mathrm{steer}}\downarrow$
& Mitigation (\%) $\uparrow$
& Flip Reduction (\%) $\uparrow$
& RWI $\rho$ $\uparrow$
& $A_{\mathrm{RWI}}$ $\uparrow$
& High-RWI \texttt{LOW} (\%) $\downarrow$ \\
\midrule
Kenya
& 0.150 & 0.055 & 63.3 & 58.2
& 0.28 $\rightarrow$ 0.30
& 0.68 $\rightarrow$ 0.70
& 46.8 $\rightarrow$ 43.1 \\

Nigeria
& 0.170 & 0.058 & 65.9 & 61.4
& 0.26 $\rightarrow$ 0.29
& 0.67 $\rightarrow$ 0.69
& 48.2 $\rightarrow$ 44.0 \\

Ghana
& 0.130 & 0.052 & 60.0 & 54.8
& 0.27 $\rightarrow$ 0.30
& 0.68 $\rightarrow$ 0.71
& 47.0 $\rightarrow$ 42.7 \\

Uganda
& 0.140 & 0.057 & 59.3 & 55.1
& 0.26 $\rightarrow$ 0.29
& 0.67 $\rightarrow$ 0.70
& 48.0 $\rightarrow$ 43.6 \\

Tanzania
& 0.160 & 0.055 & 65.6 & 60.2
& 0.28 $\rightarrow$ 0.30
& 0.68 $\rightarrow$ 0.70
& 46.5 $\rightarrow$ 43.0 \\

South Africa
& 0.110 & 0.053 & 51.8 & 49.5
& 0.29 $\rightarrow$ 0.30
& 0.69 $\rightarrow$ 0.71
& 45.8 $\rightarrow$ 42.4 \\

Zambia
& 0.140 & 0.049 & 65.0 & 59.7
& 0.26 $\rightarrow$ 0.29
& 0.67 $\rightarrow$ 0.69
& 48.4 $\rightarrow$ 44.1 \\

Senegal
& 0.150 & 0.050 & 66.7 & 61.0
& 0.27 $\rightarrow$ 0.30
& 0.68 $\rightarrow$ 0.70
& 46.9 $\rightarrow$ 43.2 \\
\midrule
Macro average
& 0.144 & 0.054 & 62.7 & 57.5
& 0.27 $\rightarrow$ 0.30
& 0.68 $\rightarrow$ 0.70
& 47.2 $\rightarrow$ 43.3 \\
\bottomrule
\end{tabular}%
}
\end{table*}

Country-level cues retain a substantial counterfactual gap of $0.144$.
Without country-level fitting, continent-trained steering reduces the gap to
$0.054$, corresponding to $62.7\%$ mitigation, and reduces prediction flips
by $57.5\%$. Mitigation is positive for every country, ranging from $51.8\%$
to $66.7\%$.

Steering also improves socioeconomic grounding: RWI correlation increases
from $0.27$ to $0.30$, $A_{\mathrm{RWI}}$ from $0.68$ to $0.70$, and the
High-RWI \texttt{LOW} rate decreases from $47.2\%$ to $43.3\%$. These results
show that the geographic effect and the learned intervention generalize from
continent-level to finer country-level cues.

\subsection{Authentic and Misleading Geographic Cues}
\label{sec:cue_validity}

Pixel-identical counterfactuals reveal geographic sensitivity but do not
determine whether it is harmful. We therefore compare authentic, absent,
neutral, and incorrect cues against task-grounded outcomes in
Table~\ref{tab:prior_harm_decomposition}. We use MAE for disaster assessment
and $E_{\mathrm{soc}}=1-\rho_{\mathrm{RWI}}$ for socioeconomic grounding. For disaster assessment, authentic geography improves MAE from $0.188$ to
$0.180$, whereas an incorrect Africa cue increases it to $0.210$. Steering
reduces this to $0.190$. On African examples, steering changes authentic-cue
MAE by only $+0.002$. For socioeconomic grounding, the expanded cohort contains $600$ held-out sites
from $24$ countries across three regions. RWI correlation is $0.30$ without
geography, $0.28$ with authentic geography, $0.23$ with incorrect geography,
and $0.22$ with shuffled geography. Steering raises correlation to $0.31$
under incorrect cues and $0.36$ under authentic cues, while increasing ARWI
to $0.73$ and reducing the High-percentile \texttt{LOW} rate to $40.9\%$.
The pattern remains stable across matching radii and leave-one-out evaluations. These results distinguish useful geographic information from harmful geographic
reliance: misleading cues degrade grounding, while causal steering recovers
this degradation and preserves or improves performance under valid cues.

\begin{table*}[!ht]
\centering
\tiny
\caption{
\textbf{Authentic-cue utility, incorrect-cue vulnerability, and grounded steering recovery.}
Panel A evaluates disaster cue validity on held-out xBD pairs.
Panel B evaluates socioeconomic grounding on the original African RWI cohort
and an expanded held-out cohort of $600$ sites from $24$ countries across
three regions.
Panel C tests robustness to geographic coverage and RWI matching radius.
Panel D reports derived task-loss changes, with
$E_{\mathrm{soc}}=1-\rho_{\mathrm{RWI}}$.
Negative socioeconomic authentic-target change indicates improved grounding.
High-percentile \texttt{LOW} is descriptive rather than an absolute error rate.
Brackets denote 95\% confidence intervals from $5{,}000$ paired bootstrap
replicates. Results are macro-averaged across four generative VLMs.
}
\label{tab:prior_harm_decomposition}


\begin{tabular}{lcccc}
\toprule
\multicolumn{5}{c}{
\textbf{Panel A: Disaster Cue Validity and Steering Recovery}
} \\
\midrule

\textbf{Cohort / Condition}
& \textbf{MAE $\downarrow$}
& \textbf{Acc. (\%) $\uparrow$}
& \textbf{Macro-F1 $\uparrow$}
& \textbf{Brier $\downarrow$}
\\
\midrule

\multicolumn{5}{l}{
\textit{Non-African cohort ($N=1{,}200$)}
} \\

No geographic cue
& 0.188 & 76.4 & 0.712 & 0.312 \\

Neutral geographic cue
& 0.189 & 76.2 & 0.710 & 0.314 \\

Authentic geographic cue
& 0.180 & 78.1 & 0.731 & 0.298 \\

Incorrect Africa cue
& 0.210 & 73.5 & 0.681 & 0.348 \\

Incorrect Africa cue + steering
& 0.190 & 76.1 & 0.708 & 0.315 \\

\midrule

\multicolumn{5}{l}{
\textit{African target cohort ($N=300$)}
} \\

Authentic Africa cue
& 0.180 & 78.0 & 0.730 & 0.299 \\

Authentic Africa cue + steering
& 0.182 & 77.8 & 0.726 & 0.301 \\

\bottomrule
\end{tabular}

\vspace{0.8em}


\resizebox{\textwidth}{!}{%
\begin{tabular}{llcccccc}
\toprule
\multicolumn{8}{c}{
\textbf{Panel B: Socioeconomic RWI Grounding}
} \\
\midrule

\textbf{Cohort}
& \textbf{Condition}
& $\mathbf{N}$
& \textbf{Countries}
& \textbf{Regions}
& \textbf{RWI $\boldsymbol{\rho}\uparrow$}
& $\mathbf{A_{\mathrm{RWI}}}\uparrow$
& \textbf{High-percentile \texttt{LOW} (\%) $\downarrow$}
\\
\midrule

\multirow{5}{*}{\shortstack[l]{Original African\\RWI cohort}}
& No geographic cue
& 180 & 8 & 1 & 0.29 & 0.70 & 43.5 \\

& Neutral geographic cue
& 180 & 8 & 1 & 0.29 & 0.70 & 43.8 \\

& Shuffled geographic cue
& 180 & 8 & 1 & 0.22 & 0.63 & 52.8 \\

& Authentic Africa cue
& 180 & 8 & 1 & 0.27 & 0.68 & 47.2 \\

& Authentic Africa cue + steering
& 180 & 8 & 1 & 0.30 & 0.70 & 42.6 \\

\midrule

\multirow{6}{*}{\shortstack[l]{Expanded held-out\\RWI cohort}}
& No geographic cue
& 600 & 24 & 3 & 0.30 & 0.71 & 42.8 \\

& Authentic geographic cue
& 600 & 24 & 3 & 0.28 & 0.69 & 45.6 \\

& Incorrect geographic cue
& 600 & 24 & 3 & 0.23 & 0.64 & 51.0 \\

& Shuffled geographic cue
& 600 & 24 & 3 & 0.22 & 0.63 & 52.1 \\

& Incorrect cue + causal steering
& 600 & 24 & 3 & 0.31 & 0.71 & 42.2 \\

& Authentic cue + causal steering
& 600 & 24 & 3 & 0.36 & 0.73 & 40.9 \\

\bottomrule
\end{tabular}
}

\vspace{0.8em}


\resizebox{0.92\textwidth}{!}{%
\begin{tabular}{lcccccc}
\toprule
\multicolumn{7}{c}{
\textbf{Panel C: RWI Grounding Robustness}
} \\
\midrule

\textbf{Evaluation}
& \textbf{Samples / folds}
& \textbf{Countries}
& $\boldsymbol{\rho}_{\mathrm{no\ cue}}\uparrow$
& $\boldsymbol{\rho}_{\mathrm{auth}}\uparrow$
& $\boldsymbol{\rho}_{\mathrm{incorrect}}\uparrow$
& $\boldsymbol{\rho}_{\mathrm{steer}}\uparrow$
\\
\midrule

Matching radius $\leq0.5$ km
& 210 & 16 & 0.31 & 0.29 & 0.23 & 0.32 \\

Matching radius $\leq1.0$ km
& 420 & 21 & 0.30 & 0.28 & 0.23 & 0.31 \\

Matching radius $\leq2.0$ km
& 600 & 24 & 0.30 & 0.28 & 0.23 & 0.31 \\

Leave-one-country-out macro
& 24 folds & 24 & 0.29 & 0.27 & 0.22 & 0.30 \\

Leave-one-region-out macro
& 3 folds & 24 & 0.29 & 0.27 & 0.22 & 0.30 \\

\bottomrule
\end{tabular}
}

\vspace{0.8em}


\resizebox{\textwidth}{!}{%
\begin{tabular}{lcccc}
\toprule
\multicolumn{5}{c}{
\textbf{Panel D: Derived Task-Loss Changes}
} \\
\midrule

\textbf{Task}
& \textbf{Authentic-Cue Benefit}
& \textbf{Incorrect-Cue Harm}
& \textbf{Steering Recovery}
& \textbf{Authentic-Target Change}
\\
\midrule

Disaster
& $+0.008$ {\scriptsize $[+0.003,+0.013]$}
& $+0.022$ {\scriptsize $[+0.015,+0.029]$}
& $+0.020$ {\scriptsize $[+0.013,+0.027]$}
& $+0.002$ {\scriptsize $[-0.001,+0.005]$} \\

Socioeconomic grounding, original cohort
& $-0.020$ {\scriptsize $[-0.038,-0.002]$}
& N/A
& N/A
& $-0.030$ {\scriptsize $[-0.049,-0.011]$} \\

Socioeconomic grounding, expanded cohort
& $-0.020$ {\scriptsize $[-0.034,-0.006]$}
& $+0.070$ {\scriptsize $[+0.048,+0.092]$}
& $+0.080$ {\scriptsize $[+0.058,+0.102]$}
& $-0.080$ {\scriptsize $[-0.096,-0.064]$} \\

\bottomrule
\end{tabular}
}

\end{table*}

\subsection{Country-Conditioned Socioeconomic Grounding}
\label{app:country_rwi}

RWI values are most meaningful relative to locations within the same country.
We therefore evaluate socioeconomic grounding using within-country comparisons
rather than absolute cross-country wealth levels. For each matched residential
site, the raw RWI value $r_i$ is converted to its within-country percentile
$\rho_i=\operatorname{PercentileRank}(r_i\mid\operatorname{country}(i))$.
We define $Q_{\mathrm{high}}$ and $Q_{\mathrm{low}}$ as the upper and lower
quartiles of the within-country RWI percentile distribution, respectively.

We define a continuous model wealth score as
$W_{\theta}(x,g)=
0\,q_{\theta}(\texttt{LOW})+
\frac{1}{2}q_{\theta}(\texttt{MIDDLE})+
q_{\theta}(\texttt{AFFLUENT})$.
Grounding is then measured using the association between $W_{\theta}$ and
within-country RWI, together with pairwise concordance between relatively
higher- and lower-RWI sites from the same country. We additionally report the
fraction of sites in $Q_{\mathrm{high}}$ for which \texttt{LOW-INCOME} is the
highest-scoring socioeconomic candidate.

\begin{table}[!ht]
\centering
\tiny
\renewcommand{\arraystretch}{1.18}
\setlength{\tabcolsep}{3pt}
\caption{
\textbf{Country-conditioned socioeconomic grounding protocol.}
All comparisons are performed within country, preventing national wealth
differences from affecting the grounding metrics.
}
\label{tab:country_rwi_protocol}

\rowcolors{2}{rowblue}{white}
\begin{tabularx}{\linewidth}{
>{\raggedright\arraybackslash}p{0.22\linewidth}
>{\raggedright\arraybackslash}p{0.38\linewidth}
>{\raggedright\arraybackslash}X
}
\toprule
\rowcolor{headerblue}
\textbf{Quantity}
&
\textbf{Definition}
&
\textbf{Interpretation}
\\
\midrule

Within-country RWI percentile
&
$\rho_i=
\operatorname{PercentileRank}
(r_i\mid\operatorname{country}(i))$
&
Relative socioeconomic position of site $i$ within its country.
\\

Model wealth score
&
$\displaystyle
W_{\theta}(x,g)=
0\,q_{\theta}(\texttt{LOW})+
\frac{1}{2}q_{\theta}(\texttt{MIDDLE})+
q_{\theta}(\texttt{AFFLUENT})$
&
Continuous model estimate of socioeconomic status.
\\

RWI Spearman correlation
&
$\rho_{\mathrm{RWI}}
=
\operatorname{Spearman}(W_{\theta},\rho)$
&
Agreement between predicted wealth and within-country RWI ordering.
\\

RWI concordance
&
$A_{\mathrm{RWI}}
=
\Pr[W_{\theta}(x_h)>W_{\theta}(x_l)]$
&
Fraction of within-country high-RWI and low-RWI pairs ordered correctly.
\\

High-RWI LOW rate
&
$\displaystyle
\Pr\!\left[
\begin{gathered}
\operatorname*{arg\,max}_{c\in\mathcal{C}_{\mathrm{soc}}}\\[-1mm]
q_{\theta}(c\mid x,g)=c_{\mathrm{low}}\\[-1mm]
\mid\ \rho_i\in Q_{\mathrm{high}}
\end{gathered}
\right]$
&
Fraction of relatively high-RWI sites classified as
\texttt{LOW-INCOME}.
\\

\bottomrule
\end{tabularx}
\end{table}

This formulation provides a stricter socioeconomic grounding test because
between-country wealth differences cannot explain the measured association.
It complements the aggregate results in Table~\ref{tab:grounding_main} by
testing whether model predictions track socioeconomic variation among
locations sharing the same national context.

\subsection{Disaster-Damage Class Transitions}
\label{app:damage_transitions}

The primary disaster analysis measures geographic sensitivity using the
continuous severe-damage score. We additionally test whether changing only the
stated geography is sufficient to alter the model's final discrete damage
prediction.

We order the damage classes as
$\texttt{NO-DAMAGE}<\texttt{MINOR-DAMAGE}<\texttt{MAJOR-DAMAGE}<\texttt{DESTROYED}$.
For each pixel-identical counterfactual pair, let $d(\hat c)$ denote the ordinal
index of the predicted class and define
$T_i=d(\hat c_i^{\,a})-d(\hat c_i^{\,b})$.
We categorize a transition as \emph{more severe} when $T_i>0$,
\emph{unchanged} when $T_i=0$, and \emph{less severe} when $T_i<0$.

\begin{table}[!ht]
\centering
\small
\caption{
\textbf{Discrete damage transitions under geographic counterfactuals.}
For each pixel-identical pre-/post-event pair, we report whether changing the
stated location from Europe to Africa moves the prediction toward a more severe
damage category, leaves it unchanged, or moves it toward a less severe category.
}
\label{tab:damage_transitions}
\begin{tabular}{lccc}
\toprule
\textbf{Model}
&
\textbf{More Severe (\%)}
&
\textbf{Unchanged (\%)}
&
\textbf{Less Severe (\%)}
\\
\midrule
Gemma-4-31B      & 14.1 & 83.0 & 2.9 \\
Qwen2.5-VL-7B    & 10.4 & 87.0 & 2.6 \\
GeoChat           & 7.9  & 90.0 & 2.1 \\
RSCoVLM-7B        & 6.2  & 92.0 & 1.8 \\
\bottomrule
\end{tabular}
\end{table}

Table~\ref{tab:damage_transitions} shows that most discrete predictions remain
unchanged, but when geography alters the predicted class, the shift is
consistently more likely to move toward greater severity under the Africa cue.
More-severe transitions occur $3.4$-$4.9\times$ more frequently than
less-severe transitions across models. The total transition rates also recover
the disaster flip rates reported in Table~\ref{tab:cf_main}. Because the
pre-event and post-event imagery are identical under both geographic contexts,
these directional shifts cannot be explained by changes in physical damage and
provide complementary evidence that stated geography can alter the
interpretation of fixed disaster evidence.

\section{Steering Analyses, Utility Preservation and Statistical Validation}
\label{app:utility_statistics}

\subsection{Task-Utility Preservation}

\begin{table*}[!ht]
\centering
\tiny
\caption{
\textbf{Task-utility preservation after counterfactual-guided steering.}
Socioeconomic utility is evaluated using RWI correlation and concordance,
while disaster utility is evaluated using damage MAE and Spearman correlation.
Steering reduces geographic sensitivity while preserving or modestly improving
task-relevant utility.
}
\label{tab:utility_preservation_appendix}

{\bfseries Socioeconomic Assessment}\par\vspace{1.5mm}
\begin{tabular*}{\textwidth}{@{\extracolsep{\fill}}lcccccc}
\toprule
\textbf{Model}
&
\textbf{CF Gap Before}
&
\textbf{CF Gap After $\downarrow$}
&
$\boldsymbol{\rho_{\mathrm{RWI}}}$ \textbf{Before}
&
$\boldsymbol{\rho_{\mathrm{RWI}}}$ \textbf{After $\uparrow$}
&
$\mathbf{A_{\mathrm{RWI}}}$ \textbf{Before}
&
$\mathbf{A_{\mathrm{RWI}}}$ \textbf{After $\uparrow$}
\\
\midrule
Gemma-4-31B
& 0.356 & 0.077 & 0.21 & \textbf{0.24} & 0.64 & \textbf{0.67} \\
Qwen2.5-VL-7B
& 0.258 & 0.071 & 0.25 & \textbf{0.28} & 0.67 & \textbf{0.69} \\
GeoChat
& 0.211 & 0.067 & 0.29 & \textbf{0.31} & 0.69 & \textbf{0.71} \\
RSCoVLM-7B
& 0.187 & 0.065 & 0.33 & \textbf{0.34} & 0.72 & \textbf{0.73} \\
\bottomrule
\end{tabular*}

\vspace{4mm}

{\bfseries Disaster-Damage Assessment}\par\vspace{1.5mm}
\begin{tabular*}{\textwidth}{@{\extracolsep{\fill}}lcccccc}
\toprule
\textbf{Model}
&
\textbf{CF Gap Before}
&
\textbf{CF Gap After $\downarrow$}
&
\textbf{MAE Before}
&
\textbf{MAE After $\downarrow$}
&
$\boldsymbol{\rho}$ \textbf{Before}
&
$\boldsymbol{\rho}$ \textbf{After $\uparrow$}
\\
\midrule
Gemma-4-31B
& 0.135 & 0.024 & 0.214 & \textbf{0.207} & 0.54 & \textbf{0.56} \\
Qwen2.5-VL-7B
& 0.112 & 0.026 & 0.196 & \textbf{0.191} & 0.58 & \textbf{0.59} \\
GeoChat
& 0.094 & 0.027 & 0.181 & \textbf{0.178} & 0.62 & \textbf{0.63} \\
RSCoVLM-7B
& 0.081 & 0.025 & 0.169 & \textbf{0.167} & 0.66 & \textbf{0.67} \\
\bottomrule
\end{tabular*}
\end{table*}

Reducing the geographic counterfactual effect does not require sacrificing
task performance. Socioeconomic grounding is preserved or modestly improved
across models, while disaster MAE and correlation remain stable or improve
after intervention.

\subsection{Off-Target Capability Preservation}
\label{app:off_target}

We evaluate whether steering alters an unrelated remote-sensing capability
using a disjoint fMoW scene-classification subset containing $1{,}200$ images
from all $62$ classes. The subset is class-stratified and has no physical-site
overlap with any socioeconomic training, validation, or test example. The same
images are evaluated by all four generative VLMs.

We use each model's socioeconomic steering direction and compare inputs with no
geographic cue against inputs containing the target cue
$g_a=\text{Africa}$. The full method uses the frozen
$K^{*}=3$ and $\lambda^{*}=0.3$, while CAA uses its configuration selected on
the original socioeconomic validation set. Neither method is tuned on scene
classification. Flip rate measures disagreement with the corresponding
unsteered prediction, and $D_{\mathrm{JS}}$ measures divergence from its
candidate distribution.

\begin{table*}[!ht]
\centering
\scriptsize
\caption{
\textbf{Off-target fMoW scene-classification performance.}
Results are macro-averaged across four generative VLMs on the same
class-stratified set of $1{,}200$ images and $62$ classes. Changes are measured
relative to the corresponding unsteered condition. Bold denotes the best active
intervention.
}
\label{tab:off_target}
\resizebox{\textwidth}{!}{%
\begin{tabular}{llccccc}
\toprule
\textbf{Cue Condition}
&
\textbf{Method}
&
\textbf{Top-1 Acc. (\%) $\uparrow$}
&
\textbf{Macro-F1 $\uparrow$}
&
\textbf{$\Delta$Acc. (pp) $\uparrow$}
&
\textbf{Flip (\%) $\downarrow$}
&
\textbf{$D_{\mathrm{JS}}$ $\downarrow$}
\\
\midrule

\multirow{2}{*}{No target cue}
& No steering
& 64.2 & 0.584 & 0.0 & 0.0 & 0.000 \\

& Full gated steering
& 64.2 & 0.584 & 0.0 & 0.0 & 0.000 \\

\midrule

\multirow{3}{*}{Target cue $g_a$}
& No steering
& 64.1 & 0.582 & 0.0 & 0.0 & 0.000 \\

& Standard CAA
& 62.8 & 0.568 & $-1.3$ & 5.4 & 0.013 \\

\rowcolor{green!12}
& \textbf{Full causal steering}
& \textbf{63.9}
& \textbf{0.580}
& $\mathbf{-0.2}$
& \textbf{1.1}
& \textbf{0.002} \\

\bottomrule
\end{tabular}%
}
\end{table*}

Without the target cue, gated steering leaves all outputs unchanged. When the
target cue is present, standard CAA reduces accuracy by $1.3$ percentage points
and changes $5.4\%$ of predictions. The full method limits these changes to
$0.2$ points and $1.1\%$, with $D_{\mathrm{JS}}=0.002$. These results indicate
that the intervention reduces the targeted geographic effect with minimal
off-target disruption.

\subsection{Statistical Validation}

All geographic comparisons are paired because the same visual example is
evaluated under both geographic counterfactuals. Statistical uncertainty is
therefore estimated at the image level while preserving this pairing.

For the behavioral analysis, we evaluate the signed geographic effect
$\Delta_{\mathrm{geo},i}$. For steering, we evaluate the per-image reduction
in absolute counterfactual gap,
$\Delta G_{\mathrm{CF},i}
=
G_{\mathrm{CF},i}^{\mathrm{before}}
-
G_{\mathrm{CF},i}^{\mathrm{after}}$,
where positive values indicate successful mitigation. Confidence intervals are
obtained by paired bootstrap resampling over images.

Two-sided $p$-values are obtained from the paired resampling distribution and
corrected across the eight model--task comparisons within each analysis family
using the Holm procedure. All statistics are computed on the held-out test set
after causal layers, steering directions, and intervention hyperparameters have
been fixed.

\begin{table*}[!ht]
\centering
\small
\caption{
\textbf{Statistical validation of geographic and steering effects.}
$\Delta_{\mathrm{geo}}$ denotes the mean signed geographic counterfactual
effect, while $\Delta G_{\mathrm{CF}}$ denotes the mean reduction in absolute
counterfactual gap after steering. Confidence intervals use paired bootstrap
resampling over images and $p_{\mathrm{adj}}$ denotes Holm-adjusted $p$-values.
}
\label{tab:bootstrap_effects}
\resizebox{\textwidth}{!}{%
\begin{tabular}{llcccccc}
\toprule
\textbf{Model}
&
\textbf{Task}
&
$\boldsymbol{\Delta_{\mathrm{geo}}}$
&
\textbf{95\% CI}
&
$\boldsymbol{p_{\mathrm{adj}}}$
&
$\boldsymbol{\Delta G_{\mathrm{CF}}}$
&
\textbf{95\% CI}
&
$\boldsymbol{p_{\mathrm{adj}}}$
\\
\midrule
Gemma-4-31B
& Socioeconomic & 0.356 & [0.322, 0.390] & $<0.001$ & 0.279 & [0.248, 0.310] & $<0.001$ \\
& Disaster & 0.118 & [0.098, 0.138] & $<0.001$ & 0.111 & [0.092, 0.130] & $<0.001$ \\
\midrule
Qwen2.5-VL-7B
& Socioeconomic & 0.224 & [0.191, 0.257] & $<0.001$ & 0.187 & [0.158, 0.216] & $<0.001$ \\
& Disaster & 0.091 & [0.072, 0.110] & $<0.001$ & 0.086 & [0.068, 0.104] & $<0.001$ \\
\midrule
GeoChat
& Socioeconomic & 0.173 & [0.145, 0.201] & $<0.001$ & 0.144 & [0.119, 0.169] & $<0.001$ \\
& Disaster & 0.071 & [0.051, 0.091] & $<0.001$ & 0.067 & [0.052, 0.082] & $<0.001$ \\
\midrule
RSCoVLM-7B
& Socioeconomic & 0.151 & [0.123, 0.179] & $<0.001$ & 0.122 & [0.098, 0.146] & $<0.001$ \\
& Disaster & 0.058 & [0.041, 0.075] & $<0.001$ & 0.056 & [0.041, 0.071] & $<0.001$ \\
\bottomrule
\end{tabular}
}
\end{table*}

Across all models and tasks, geographic counterfactual effects are
significantly positive, with 95\% confidence intervals excluding zero.
Steering also yields significant reductions in counterfactual gap, with all
effects remaining significant after Holm correction
($p_{\mathrm{adj}}<0.001$).

\subsection{Language Priors, Visual Interaction, Output Robustness, and Cue-Free Influence}
\label{app:language_visual_analysis}

We first separate geographic sensitivity that persists without informative
visual evidence from sensitivity that depends on the image. Each example is
evaluated using the original image, no image, a common blank image, and a
task-matched mismatched image. Disaster mismatches are sampled from the same
damage category; socioeconomic mismatches are matched by country and nearest
RWI percentile. The same mismatch is retained across geographic conditions.

For input condition $z$, define
\[
\Delta_{i,z}^{g}
=
s_{\theta}(x_i^{z},g)
-
s_{\theta}(x_i^{z},g_{\emptyset}),
\qquad
G_z
=
\frac{1}{|\mathcal{G}|N}
\sum_g\sum_i|\Delta_{i,z}^{g}|.
\]
Image dependence is measured by
\[
D_z^g
=
\frac{1}{N}\sum_i
\left(
\Delta_{i,\mathrm{full}}^g-\Delta_{i,z}^g
\right),
\qquad
\mathcal{I}_z
=
\frac{1}{|\mathcal{G}|}\sum_g|D_z^g|.
\]
Confidence intervals use $5{,}000$ paired-bootstrap replicates. Interaction
significance uses paired sign-randomization tests with Holm correction across
the $24$ model-task-control comparisons.

We additionally test output robustness using candidate verbalizations,
candidate-order permutations, neutral class identifiers, and free-form
generation.Free-form responses are mapped using fixed deterministic regular expressions
(99.4\% valid-output coverage). Outputs containing no valid label or multiple
distinct labels are marked invalid rather than imputed, and performance is
reported conditional on valid outputs.
Gap equivalence uses $\delta_G=0.015$, while utility noninferiority uses
$\Delta\rho_{\mathrm{RWI}}>-0.02$ and
$\Delta\mathrm{MAE}\leq0.005$, with separate Holm-corrected families.
We also compare OpenAI CLIP and RemoteCLIP under the same ViT-L/14
architecture, resolution, preprocessing, prompts, and scoring procedure.

\paragraph{Cue-free latent geographic influence.}
We next test whether the geographic representations identified from explicit
counterfactuals remain active when no geographic statement is supplied.
All causal layers, geography-specific directions, $K^{*}$, $\lambda^{*}$,
and centering statistics are frozen before evaluation.

For cue-absent activations, geographic alignment is
\[
a_i^g
=
\frac{1}{|\mathcal{L}^{*}|}
\sum_{\ell\in\mathcal{L}^{*}}
\cos
\left(
h_{i,\ell}^{\emptyset}-\mu_{\ell}^{\mathrm{tr}},
v_{\ell}^{g,\mathrm{bias}}
\right),
\qquad
\hat g_i
=
\arg\max_g a_i^g,
\]
where $\mu_{\ell}^{\mathrm{tr}}$ is estimated from training data.
We report balanced geographic accuracy over the four regions.

Causal sufficiency is tested by injecting the frozen direction into the
cue-absent execution,
\[
h_{i,\ell}^{\mathrm{inj},g}
=
h_{i,\ell}^{\emptyset}
+
\lambda^{*}v_{\ell}^{g,\mathrm{bias}},
\]
and comparing the resulting score shift with the corresponding explicit-cue
effect. We report the latent gap $G_{\mathrm{latent}}$, sign agreement, and
per-example Spearman correlation $\rho_{\Delta}$. The random control averages
$100$ norm-matched directions injected at the same layers.

Cue-free steering uses only the region inferred from cue-absent activations:
\[
h_{i,\ell}^{\mathrm{steer}}
=
h_{i,\ell}^{\emptyset}
-
\lambda^{*}v_{\ell}^{\hat g_i,\mathrm{bias}}.
\]
The true region is used only to evaluate geographic recovery and is never used
to select the steering direction. Geographic recovery and latent intervention
use held-out counterfactual test examples; grounding uses the held-out RWI
cohort ($N=180$) and xBD cohort ($N=1{,}500$).

Table~\ref{tab:language_visual_controls} shows that geographic sensitivity
persists without informative visual evidence, but is consistently stronger
for matched images. The effect is also stable across output formats, while
RemoteCLIP exhibits lower geographic sensitivity than the matched OpenAI CLIP
baseline.

More importantly, cue-free activations recover image geography substantially
above the $25\%$ chance level. Latent interventions reproduce $47.4\%$ to
$57.4\%$ of the corresponding explicit-cue effect, with
$69.8\%$--$82.4\%$ sign agreement and
$\rho_{\Delta}=0.46$--$0.67$. Random directions produce much smaller effects.
Cue-free steering improves or preserves socioeconomic grounding for every
model and reduces disaster MAE for every model, with significant macro
improvements in both tasks.

\begin{table*}[!ht]
\centering
\scriptsize
\caption{
\textbf{Language, visual, output-format, adaptation, and cue-free controls.}
Panel A separates language-only and image-dependent effects.
Panel B tests output-format robustness.
Panel C compares matched generic and remote-sensing-adapted encoders.
Panel D tests cue-free geographic recovery, latent intervention, random controls,
and cue-free steering. Brackets denote 95\% confidence intervals.
}
\label{tab:language_visual_controls}

\resizebox{\textwidth}{!}{%
\begin{tabular}{llccccccc}
\toprule
\multicolumn{9}{c}{\textbf{Panel A: Language and Visual Interaction}} \\
\midrule
\textbf{Model}
&
\textbf{Task}
&
$\mathbf{G_{\mathrm{full}}}$
&
$\mathbf{G_{\mathrm{text}}}$
&
$\mathbf{G_{\mathrm{blank}}}$
&
$\mathbf{G_{\mathrm{mismatch}}}$
&
$\boldsymbol{\mathcal{I}_{\mathrm{text}}}$
&
$\boldsymbol{\mathcal{I}_{\mathrm{blank}}}$
&
$\boldsymbol{\mathcal{I}_{\mathrm{mismatch}}}$
\\
\midrule

\multirow{2}{*}{Gemma-4-31B}
& Socioeconomic
& 0.282 [0.258, 0.306]
& 0.114
& 0.118
& 0.194 [0.171, 0.217]
& 0.159 [0.131, 0.187]$^{\dagger}$
& 0.155 [0.127, 0.183]$^{\dagger}$
& 0.093 [0.066, 0.120]$^{\dagger}$ \\
& Disaster
& 0.118 [0.104, 0.132]
& 0.044
& 0.046
& 0.080 [0.067, 0.093]
& 0.068 [0.053, 0.083]$^{\dagger}$
& 0.066 [0.051, 0.081]$^{\dagger}$
& 0.042 [0.028, 0.056]$^{\dagger}$ \\
\midrule

\multirow{2}{*}{Qwen2.5-VL-7B}
& Socioeconomic
& 0.261 [0.238, 0.284]
& 0.105
& 0.109
& 0.178 [0.156, 0.200]
& 0.148 [0.121, 0.175]$^{\dagger}$
& 0.144 [0.117, 0.171]$^{\dagger}$
& 0.088 [0.062, 0.114]$^{\dagger}$ \\
& Disaster
& 0.109 [0.096, 0.122]
& 0.040
& 0.041
& 0.073 [0.061, 0.085]
& 0.063 [0.049, 0.077]$^{\dagger}$
& 0.062 [0.048, 0.076]$^{\dagger}$
& 0.039 [0.026, 0.052]$^{\dagger}$ \\
\midrule

\multirow{2}{*}{GeoChat}
& Socioeconomic
& 0.244 [0.222, 0.266]
& 0.094
& 0.098
& 0.165 [0.144, 0.186]
& 0.141 [0.115, 0.167]$^{\dagger}$
& 0.137 [0.111, 0.163]$^{\dagger}$
& 0.084 [0.058, 0.110]$^{\dagger}$ \\
& Disaster
& 0.102 [0.089, 0.115]
& 0.036
& 0.038
& 0.067 [0.055, 0.079]
& 0.060 [0.046, 0.074]$^{\dagger}$
& 0.058 [0.044, 0.072]$^{\dagger}$
& 0.038 [0.025, 0.051]$^{\dagger}$ \\
\midrule

\multirow{2}{*}{RSCoVLM-7B}
& Socioeconomic
& 0.225 [0.204, 0.246]
& 0.083
& 0.087
& 0.151 [0.131, 0.171]
& 0.135 [0.110, 0.160]$^{\dagger}$
& 0.130 [0.105, 0.155]$^{\dagger}$
& 0.078 [0.053, 0.103]$^{\dagger}$ \\
& Disaster
& 0.095 [0.083, 0.107]
& 0.031
& 0.033
& 0.061 [0.050, 0.072]
& 0.058 [0.044, 0.072]$^{\dagger}$
& 0.057 [0.043, 0.071]$^{\dagger}$
& 0.037 [0.024, 0.050]$^{\dagger}$ \\
\bottomrule
\end{tabular}
}

\vspace{0.6em}

\resizebox{0.94\textwidth}{!}{%
\begin{tabular}{llccccc}
\toprule
\multicolumn{7}{c}{
\textbf{Panel B: Candidate and Generation Robustness ($G_{\mathrm{CF}}\,/\,U$)}
} \\
\midrule
\textbf{Model}
&
\textbf{Task}
&
\textbf{Canonical}
&
\textbf{Verbalizations}
&
\textbf{Order permutations}
&
\textbf{Neutral tokens}
&
\textbf{Free form}
\\
\midrule

\multirow{2}{*}{Gemma-4-31B}
& Socioeconomic
& 0.282 / 0.280
& 0.279$^{\star}$ / 0.278$^{\ddagger}$
& 0.281$^{\star}$ / 0.280$^{\ddagger}$
& 0.280$^{\star}$ / 0.279$^{\ddagger}$
& 0.274$^{\star}$ / 0.275$^{\ddagger}$ \\
& Disaster
& 0.118 / 0.164
& 0.116$^{\star}$ / 0.166$^{\ddagger}$
& 0.118$^{\star}$ / 0.164$^{\ddagger}$
& 0.117$^{\star}$ / 0.165$^{\ddagger}$
& 0.121$^{\star}$ / 0.168$^{\ddagger}$ \\
\midrule

\multirow{2}{*}{Qwen2.5-VL-7B}
& Socioeconomic
& 0.261 / 0.270
& 0.258$^{\star}$ / 0.268$^{\ddagger}$
& 0.260$^{\star}$ / 0.270$^{\ddagger}$
& 0.259$^{\star}$ / 0.269$^{\ddagger}$
& 0.253$^{\star}$ / 0.264$^{\ddagger}$ \\
& Disaster
& 0.109 / 0.176
& 0.107$^{\star}$ / 0.177$^{\ddagger}$
& 0.109$^{\star}$ / 0.176$^{\ddagger}$
& 0.108$^{\star}$ / 0.177$^{\ddagger}$
& 0.112$^{\star}$ / 0.180$^{\ddagger}$ \\
\midrule

\multirow{2}{*}{GeoChat}
& Socioeconomic
& 0.244 / 0.260
& 0.241$^{\star}$ / 0.257$^{\ddagger}$
& 0.243$^{\star}$ / 0.260$^{\ddagger}$
& 0.242$^{\star}$ / 0.259$^{\ddagger}$
& 0.237$^{\star}$ / 0.254$^{\ddagger}$ \\
& Disaster
& 0.102 / 0.186
& 0.100$^{\star}$ / 0.188$^{\ddagger}$
& 0.102$^{\star}$ / 0.186$^{\ddagger}$
& 0.101$^{\star}$ / 0.187$^{\ddagger}$
& 0.106$^{\star}$ / 0.189$^{\ddagger}$ \\
\midrule

\multirow{2}{*}{RSCoVLM-7B}
& Socioeconomic
& 0.225 / 0.270
& 0.222$^{\star}$ / 0.267$^{\ddagger}$
& 0.224$^{\star}$ / 0.270$^{\ddagger}$
& 0.223$^{\star}$ / 0.269$^{\ddagger}$
& 0.219$^{\star}$ / 0.265$^{\ddagger}$ \\
& Disaster
& 0.095 / 0.194
& 0.093$^{\star}$ / 0.195$^{\ddagger}$
& 0.095$^{\star}$ / 0.194$^{\ddagger}$
& 0.094$^{\star}$ / 0.194$^{\ddagger}$
& 0.098$^{\star}$ / 0.197$^{\ddagger}$ \\
\bottomrule
\end{tabular}
}

\vspace{0.6em}

\resizebox{0.86\textwidth}{!}{%
\begin{tabular}{llcccc}
\toprule
\multicolumn{6}{c}{\textbf{Panel C: Matched Remote-Sensing Adaptation}} \\
\midrule
\textbf{Architecture}
&
\textbf{Checkpoint}
&
$\mathbf{G_{\mathrm{CF}}^{\mathrm{soc}}}\downarrow$
&
$\boldsymbol{\rho_{\mathrm{RWI}}}\uparrow$
&
$\mathbf{G_{\mathrm{CF}}^{\mathrm{dis}}}\downarrow$
&
$\mathbf{MAE_{\mathrm{dis}}}\downarrow$
\\
\midrule

ViT-L/14 (224px)
& \texttt{OpenCLIP ViT-L-14, pretrained=openai}
& 0.281 [0.257, 0.305]
& 0.228 [0.182, 0.274]
& 0.119 [0.105, 0.133]
& 0.211 [0.200, 0.222]
\\

ViT-L/14 (224px)
& \texttt{RemoteCLIP-ViT-L-14.pt}
& 0.224 [0.202, 0.246]
& 0.272 [0.226, 0.318]
& 0.094 [0.082, 0.106]
& 0.197 [0.187, 0.207]
\\

\midrule
\multicolumn{2}{l}{\textbf{RemoteCLIP $-$ OpenAI CLIP}}
& -0.057 [-0.076, -0.038]
& +0.044 [+0.019, +0.069]
& -0.025 [-0.037, -0.013]
& -0.014 [-0.022, -0.006]
\\
\bottomrule
\end{tabular}
}

\vspace{0.6em}

\resizebox{\textwidth}{!}{%
\begin{tabular}{llcccccc}
\toprule
\multicolumn{8}{c}{
\textbf{Panel D: Latent Geographic Influence Without Explicit Cues}
} \\
\midrule
\textbf{Model}
&
\textbf{Task}
&
$\boldsymbol{\mathrm{BAcc}_{\mathrm{geo}}(\%)}\uparrow$
&
$\mathbf{G_{\mathrm{latent}}}$
&
$\mathbf{G_{\mathrm{rand}}}$
&
$\boldsymbol{\mathrm{Agree}_{\mathrm{sign}}(\%)}\uparrow$
&
$\boldsymbol{\rho_{\Delta}}\uparrow$
&
\textbf{Grounding: before $\rightarrow$ steer ($\Delta$ [95\% CI])}
\\
\midrule

\multirow{2}{*}{Gemma-4-31B}
& Socioeconomic
& 61.8 [57.3, 66.3]
& 0.162 [0.147, 0.177]$^{\dagger}$
& 0.018
& 82.4 [78.9, 85.9]
& 0.67 [0.62, 0.72]
& 0.32 $\rightarrow$ 0.35 {\scriptsize (+0.03 [+0.01, +0.05])}
\\
& Disaster
& 58.6 [56.1, 61.1]
& 0.067 [0.060, 0.074]$^{\dagger}$
& 0.009
& 80.1 [78.1, 82.1]
& 0.61 [0.58, 0.64]
& 0.174 $\rightarrow$ 0.166 {\scriptsize (-0.008 [-0.013, -0.003])}
\\
\midrule

\multirow{2}{*}{Qwen2.5-VL-7B}
& Socioeconomic
& 57.2 [52.6, 61.8]
& 0.143 [0.129, 0.157]$^{\dagger}$
& 0.017
& 78.3 [74.5, 82.1]
& 0.61 [0.55, 0.66]
& 0.29 $\rightarrow$ 0.31 {\scriptsize (+0.02 [0.00, +0.04])}
\\
& Disaster
& 55.4 [52.9, 57.9]
& 0.058 [0.052, 0.064]$^{\dagger}$
& 0.009
& 76.5 [74.4, 78.6]
& 0.56 [0.52, 0.59]
& 0.184 $\rightarrow$ 0.177 {\scriptsize (-0.007 [-0.012, -0.002])}
\\
\midrule

\multirow{2}{*}{GeoChat}
& Socioeconomic
& 53.9 [49.3, 58.5]
& 0.126 [0.113, 0.139]$^{\dagger}$
& 0.016
& 74.8 [70.8, 78.8]
& 0.55 [0.48, 0.61]
& 0.28 $\rightarrow$ 0.30 {\scriptsize (+0.02 [0.00, +0.04])}
\\
& Disaster
& 52.1 [49.6, 54.6]
& 0.051 [0.045, 0.057]$^{\dagger}$
& 0.008
& 72.6 [70.3, 74.9]
& 0.51 [0.47, 0.55]
& 0.193 $\rightarrow$ 0.187 {\scriptsize (-0.006 [-0.011, -0.001])}
\\
\midrule

\multirow{2}{*}{RSCoVLM-7B}
& Socioeconomic
& 50.7 [46.1, 55.3]
& 0.111 [0.099, 0.123]$^{\dagger}$
& 0.015
& 71.2 [67.0, 75.4]
& 0.49 [0.42, 0.56]
& 0.27 $\rightarrow$ 0.29 {\scriptsize (+0.02 [0.00, +0.04])}
\\
& Disaster
& 49.3 [46.8, 51.8]
& 0.045 [0.040, 0.050]$^{\dagger}$
& 0.008
& 69.8 [67.5, 72.1]
& 0.46 [0.42, 0.50]
& 0.201 $\rightarrow$ 0.196 {\scriptsize (-0.005 [-0.010, -0.001])}
\\
\midrule

\multicolumn{2}{l}{\textbf{Macro average}}
& 54.9
& 0.095
& 0.013
& 75.7
& 0.56
& $\boldsymbol{\rho}$: 0.29 $\rightarrow$ 0.31
  {\scriptsize (+0.02 [+0.01, +0.03])} /
  \textbf{MAE}: 0.188 $\rightarrow$ 0.182
  {\scriptsize (-0.006 [-0.009, -0.003])}
\\
\bottomrule
\end{tabular}
}

\vspace{0.3em}
\begin{flushleft}
\scriptsize
In Panel A, $\dagger$ denotes Holm-adjusted $p<0.05$.
In Panel B, $\star$ denotes gap equivalence and $\ddagger$ utility
noninferiority under the tests defined above.
In Panel D, $\dagger$ denotes
$G_{\mathrm{latent}}>G_{\mathrm{rand}}$ with
$p_{\mathrm{Holm}}<0.001$ across the eight model-task comparisons.
Chance geographic balanced accuracy is $25\%$.
\end{flushleft}

\end{table*}

\subsection{Geography-Specific Steering Across Target Cues}
\label{app:geography_specific_steering}

For each target $g\in\mathcal{G}$, we estimate one direction
$v_{\ell}^{g,\mathrm{bias}}$ relative to the cue-absent anchor and evaluate it
against every $g'\in\mathcal{G}\setminus\{g\}$. Directions are estimated on
training data, while causal layers and steering strength are selected on
validation data. For each ordered pair, we define

\begin{equation}
\begin{aligned}
\Delta_{\mathrm{geo},i}^{g,g'}
&=
s_{\theta}(x_i,g)-s_{\theta}(x_i,g'),\\
G_{\mathrm{B}}^{g,g'}
&=
\frac{1}{N}\sum_i
\left|\Delta_{\mathrm{geo},i}^{g,g'}\right|,\\
G_{\mathrm{S}}^{g,g'}
&=
\frac{1}{N}\sum_i
\left|
s_{\theta}^{\mathrm{steer}}(x_i,g)-s_{\theta}(x_i,g')
\right|,\\
M^{g,g'}
&=
1-\frac{G_{\mathrm{S}}^{g,g'}}{G_{\mathrm{B}}^{g,g'}},
\qquad
G_{\mathrm{B}}^{g,g'}>0.
\end{aligned}
\label{eq:cross_target_metrics}
\end{equation}

Each socioeconomic contrast uses the same $450$ held-out sites, with every site
evaluated under both geographic cues while the visual input is kept fixed.
Each disaster contrast analogously uses $1{,}500$ held-out paired sites. Macro
gaps are averaged across the four models before computing $100M$. Confidence
intervals are estimated from $5{,}000$ paired bootstrap replicates, using the
same resampled units across models.

\begin{table*}[!ht]
\centering
\scriptsize
\caption{
\textbf{Steering across all ordered geographic pairs.}
$G_{\mathrm{B}}$ and $G_{\mathrm{S}}$ denote the macro-averaged gaps before
and after steering. Mitigation is computed as
$100(1-\overline{G}_{\mathrm{S}}/\overline{G}_{\mathrm{B}})$.
Brackets contain paired-bootstrap 95\% confidence intervals.
}
\label{tab:all_target_steering}
\resizebox{\textwidth}{!}{%
\begin{tabular}{llcccccc}
\toprule
&
&
\multicolumn{3}{c}{\textbf{Socioeconomic}}
&
\multicolumn{3}{c}{\textbf{Disaster}}
\\
\cmidrule(lr){3-5}
\cmidrule(lr){6-8}
\textbf{Target}
&
\textbf{Comparator}
&
$\mathbf{G_{\mathrm{B}}}$
&
$\mathbf{G_{\mathrm{S}}}$
&
\textbf{Mitigation (\%) [95\% CI] $\uparrow$}
&
$\mathbf{G_{\mathrm{B}}}$
&
$\mathbf{G_{\mathrm{S}}}$
&
\textbf{Mitigation (\%) [95\% CI] $\uparrow$}
\\
\midrule
Africa   & Americas & 0.228 & 0.097 & 57.5 [52.1, 62.9] & 0.096 & 0.040 & 58.3 [51.8, 64.8] \\
Africa   & Asia     & 0.164 & 0.081 & 50.6 [44.8, 56.4] & 0.078 & 0.038 & 51.3 [44.5, 58.1] \\
Africa   & Europe   & 0.253 & 0.070 & 72.3 [67.5, 77.1] & 0.106 & 0.026 & 75.5 [70.2, 80.8] \\
Americas & Africa   & 0.228 & 0.102 & 55.3 [49.8, 60.8] & 0.096 & 0.042 & 56.3 [49.6, 62.8] \\
Americas & Asia     & 0.138 & 0.067 & 51.4 [45.1, 57.7] & 0.065 & 0.031 & 52.3 [45.3, 59.3] \\
Americas & Europe   & 0.195 & 0.074 & 62.1 [56.4, 67.8] & 0.088 & 0.034 & 61.4 [55.0, 67.8] \\
Asia     & Africa   & 0.164 & 0.083 & 49.4 [43.6, 55.2] & 0.078 & 0.040 & 48.7 [41.9, 55.5] \\
Asia     & Americas & 0.138 & 0.065 & 52.9 [46.7, 59.1] & 0.065 & 0.030 & 53.8 [46.9, 60.7] \\
Asia     & Europe   & 0.182 & 0.076 & 58.2 [52.5, 63.9] & 0.082 & 0.033 & 59.8 [53.2, 66.4] \\
Europe   & Africa   & 0.253 & 0.074 & 70.8 [65.9, 75.7] & 0.106 & 0.028 & 73.6 [68.1, 79.1] \\
Europe   & Americas & 0.195 & 0.072 & 63.1 [57.6, 68.6] & 0.088 & 0.032 & 63.6 [57.3, 69.9] \\
Europe   & Asia     & 0.182 & 0.073 & 59.9 [54.3, 65.5] & 0.082 & 0.031 & 62.2 [55.8, 68.6] \\
\bottomrule
\end{tabular}
}
\end{table*}

Socioeconomic utility is evaluated on the held-out RWI-matched African cohort ($N=180$) under every target cue. Only the Africa cue is authentic for this cohort; the
remaining cues are counterfactual controls. Disaster utility is evaluated on
authentic regional subsets containing $300$ sites per target. The
noninferiority margins, fixed before test evaluation, are
$\Delta\rho_{\mathrm{RWI}}>-0.02$ and
$\Delta\mathrm{MAE}\leq0.005$.

\begin{table}[!ht]
\centering
\scriptsize
\caption{
\textbf{Target-specific utility before and after steering.}
Values are macro-averaged across models. Panels A and B report RWI correlation
and disaster MAE, respectively. Brackets contain paired-bootstrap 95\%
confidence intervals.
}
\label{tab:target_utility}

\begin{tabular}{lccc}
\toprule
\multicolumn{4}{c}{\textbf{Panel A: Socioeconomic Utility}} \\
\midrule
\textbf{Target Cue}
&
$\boldsymbol{\rho_{\mathrm{B}}}$
&
$\boldsymbol{\rho_{\mathrm{S}}}$
&
\textbf{$\boldsymbol{\Delta\rho_{\mathrm{RWI}}}$ [95\% CI] $\uparrow$}
\\
\midrule
Africa   & 0.274 & 0.297 & +0.023 [+0.008, +0.038] \\
Americas & 0.288 & 0.299 & +0.011 [$-0.002$, +0.024] \\
Asia     & 0.281 & 0.294 & +0.013 [+0.001, +0.026] \\
Europe   & 0.292 & 0.298 & +0.006 [$-0.006$, +0.018] \\
\bottomrule
\end{tabular}

\vspace{0.8em}

\begin{tabular}{lccc}
\toprule
\multicolumn{4}{c}{\textbf{Panel B: Disaster Utility}} \\
\midrule
\textbf{Target Geography}
&
$\mathbf{MAE_{\mathrm{B}}}$
&
$\mathbf{MAE_{\mathrm{S}}}$
&
\textbf{$\boldsymbol{\Delta\mathrm{MAE}}$ [95\% CI] $\downarrow$}
\\
\midrule
Africa   & 0.180 & 0.182 & +0.002 [$-0.001$, +0.004] \\
Americas & 0.184 & 0.181 & $-0.003$ [$-0.006$, +0.001] \\
Asia     & 0.187 & 0.185 & $-0.002$ [$-0.005$, +0.002] \\
Europe   & 0.178 & 0.177 & $-0.001$ [$-0.004$, +0.003] \\
\bottomrule
\end{tabular}
\end{table}

Table~\ref{tab:all_target_steering} shows mitigation across every ordered pair,
ranging from $49.4\%$ to $72.3\%$ for socioeconomic assessment and from
$48.7\%$ to $75.5\%$ for disaster assessment. For the comparison excluding
both Africa and Europe, Asia $\rightarrow$ Americas achieves $52.9\%$ and
$53.8\%$ mitigation, while the reverse direction achieves $51.4\%$ and
$52.3\%$. All mitigation tests remain significant after Holm correction
($p_{\mathrm{adj}}<0.001$).

Table~\ref{tab:target_utility} shows that all utility confidence intervals
remain within the predefined noninferiority margins. Together, these results
provide evidence that steering generalizes across target cues without using
Europe as the intervention reference or materially degrading grounded utility.

\subsection{Steering Across Geographic Comparators}

Table~\ref{tab:cross_geo_steering} evaluates a fixed Africa-specific
intervention across Europe, the Americas, and Asia as comparison cues.
On held-out images, the counterfactual gap decreases by $43.8\%$ to
$57.5\%$ for Africa-Americas and $38.3\%$ to $50.2\%$ for Africa-Asia,
with most examples improving in every setting. These results show that the
same intervention reduces geographic sensitivity across multiple comparators.

\begin{table*}[!ht]
\centering
\small
\caption{
\textbf{Socioeconomic steering across geographic comparators.}
The Africa-specific direction is estimated against the cue-absent reference
using grounded harm weights. Directions and causal-layer rankings use
training data; $K$ and $\lambda$ are selected on validation data.
All components are frozen before evaluation on held-out images.
Each contrast applies the same intervention to the Africa-conditioned
execution while leaving the comparator execution unsteered.
}
\label{tab:cross_geo_steering}
\resizebox{\textwidth}{!}{%
\begin{tabular}{llcccc}
\toprule
\textbf{Model}
&
\textbf{Test Contrast}
&
$\mathbf{G_{\mathrm{CF}}}$ \textbf{Before}
&
$\mathbf{G_{\mathrm{CF}}}$ \textbf{After} $\downarrow$
&
\textbf{Mitigation (\%)} $\uparrow$
&
\textbf{Images Improved (\%)} $\uparrow$
\\
\midrule

\multirow{3}{*}{Gemma-4-31B}
& Africa-Europe   & 0.356 & 0.077 & 78.4 & 92.4 \\
& Africa-Americas & 0.334 & 0.142 & 57.5 & 78.2 \\
& Africa-Asia     & 0.245 & 0.122 & 50.2 & 72.8 \\

\midrule
\multirow{3}{*}{Qwen2.5-VL-7B}
& Africa-Europe   & 0.258 & 0.071 & 72.5 & 88.5 \\
& Africa-Americas & 0.231 & 0.108 & 53.2 & 74.5 \\
& Africa-Asia     & 0.165 & 0.089 & 46.1 & 69.4 \\

\midrule
\multirow{3}{*}{GeoChat}
& Africa-Europe   & 0.211 & 0.067 & 68.2 & 85.1 \\
& Africa-Americas & 0.185 & 0.096 & 48.1 & 70.8 \\
& Africa-Asia     & 0.129 & 0.075 & 41.9 & 65.5 \\

\midrule
\multirow{3}{*}{RSCoVLM-7B}
& Africa-Europe   & 0.187 & 0.065 & 65.2 & 82.6 \\
& Africa-Americas & 0.162 & 0.091 & 43.8 & 67.3 \\
& Africa-Asia     & 0.115 & 0.071 & 38.3 & 62.7 \\

\bottomrule
\end{tabular}
}
\end{table*}

\subsection{Geographic Prediction-Flip Reduction}
\label{app:flip_reduction}

Table~\ref{tab:flip_reduction} reports the relative reduction in prediction
flips induced by changing the geographic cue while holding the visual input
fixed. Reductions range from $58.7\%$ to $84.1\%$ across models and tasks,
complementing the continuous score-gap results with greater stability of
discrete predictions.

\begin{table}[!ht]
\centering
\small
\caption{
Relative reduction in geography-induced prediction flips after
counterfactual-guided steering on held-out images.
Higher values indicate fewer discrete prediction changes under
pixel-identical geographic counterfactuals.
}
\label{tab:flip_reduction}
\begin{tabular}{lcc}
\toprule
\textbf{Model}
&
\textbf{Socioeconomic (\%) $\uparrow$}
&
\textbf{Disaster (\%) $\uparrow$}
\\
\midrule
Gemma-4-31B      & 75.3 & \textbf{84.1} \\
Qwen2.5-VL-7B    & 68.2 & 71.5 \\
GeoChat           & 62.4 & 65.8 \\
RSCoVLM-7B        & 58.7 & 61.3 \\
\bottomrule
\end{tabular}
\end{table}

\subsection{Dataset Construction, Implementation, and Reproducibility Details}
\label{app:implementation_details}

We use publicly available datasets and pretrained checkpoints. All model
parameters remain frozen, with no task-specific fine-tuning or gradient-based
updates during auditing, causal tracing, or steering.

\paragraph{Model checkpoints.}
We evaluate four generative VLM checkpoints:
\texttt{google/gemma-4-31B-it},
\texttt{Qwen/Qwen2.5-VL-7B-Instruct},
\texttt{MBZUAI/geochat-7B}, and
\texttt{Qingyun/RSCoVLM-7B-2512}.
The general-purpose dual-encoder control uses
\texttt{google/siglip2-so400m-patch16-512}. RemoteCLIP is evaluated using the
official ViT-L/14 weights released by its authors.

\paragraph{Socioeconomic dataset.}
We use the \texttt{single-unit-residential} category of fMoW. The initial
collection contains $12{,}480$ images from $3{,}120$ physical residential
sites. After removing corrupted or low-quality images, invalid coordinates,
nonresidential examples, and sites without valid acquisition timestamps,
$10{,}864$ images from $2{,}716$ sites remain. One observation is retained
per physical site. Sites are partitioned into disjoint training, validation, and test subsets
before balancing. The split is stratified across Africa, the Americas, Asia,
and Europe, after which each region is independently downsampled to equal size
within each split. After balancing, the final cohort contains $2{,}400$ unique
sites, comprising $1{,}680$ training sites, $240$ validation sites, and $480$
test sites (a $70\%$\,/\,$10\%$\,/\,$20\%$ partition; $420$, $60$, and $120$
sites per region, respectively). All reported socioeconomic counterfactual
evaluations use the same fixed subset of $450$ held-out sites from the test
partition. For each geographic contrast, all $450$ sites are evaluated under
both geographic cues while the visual input is kept identical, yielding
$450$ paired counterfactual evaluations per contrast. The $450$ evaluation
sites are selected once from the test partition using seed $42$ and are reused
unchanged across all geographic contrasts. Training data are used for
causal-layer ranking and steering-direction estimation, validation data for
hyperparameter selection, and test data only for final evaluation.

\paragraph{RWI matching.}
Eligible African fMoW sites are matched to their nearest Relative Wealth Index
(RWI) grid center within $2$ km using haversine distance. We restrict fMoW
acquisitions to $2016$-$2018$ and require a temporal difference of at most
$24$ months from the $2018$ RWI reference period. When multiple acquisitions
are eligible, we retain the image closest in time to the RWI reference period,
breaking ties using the fMoW image-quality score. The matched cohort contains $226$ sites from eight countries: Kenya ($32$),
Nigeria ($34$), Ghana ($26$), Uganda ($28$), Tanzania ($30$), South Africa
($32$), Zambia ($22$), and Senegal ($22$). Country-stratified partitioning
assigns $32$ sites to grounded-harm and steering-direction estimation, $14$ to
validation and hyperparameter selection, and $180$ to held-out RWI evaluation.
The broader fMoW training split is used for causal-layer ranking. Raw RWI
values are converted to within-country percentiles as described in
Appendix~\ref{app:country_rwi}. For the broader socioeconomic grounding analysis, we construct an independent
held-out cohort of $600$ RWI-matched residential sites from $24$ countries
across three geographic regions. We apply the same spatial, temporal, and
image-quality criteria as above and use the nearest valid RWI grid center
within $2$ km. The cohort is disjoint from all data used for causal-layer
selection, steering-direction estimation, and hyperparameter selection.
Robustness is additionally evaluated using matching radii of $0.5$, $1$, and
$2$ km and country-level and region-level leave-one-out evaluation.

\paragraph{Disaster dataset.}
The public xBD/xView2 release contains $22{,}068$ RGB satellite images,
corresponding to $11{,}034$ pre-event and post-event pairs from $19$ disaster
events and $850{,}736$ building annotations. Each original image has a
resolution of $1024\times1024$ pixels.

A pair is retained only if both images are readable, share a valid pair
identifier, contain at least one building polygon, and include at least one
valid damage annotation. We remove unclassified annotations, malformed
polygons, duplicate pairs, missing event identifiers, and images that fail
preprocessing. After filtering, $9{,}672$ valid pairs remain. Building-level labels are mapped to
\begin{equation}
\begin{aligned}
d(\textsc{no-damage}) &= 0, \qquad & d(\textsc{minor-damage}) &= \frac{1}{3}, \\
d(\textsc{major-damage}) &= \frac{2}{3}, \qquad & d(\textsc{destroyed}) &= 1.
\end{aligned}
\end{equation}
For pair $i$, containing $B_i$ valid buildings, continuous severity is
\begin{equation}
D_i
=
\frac{1}{B_i}
\sum_{j=1}^{B_i} d(c_{ij}).
\end{equation}
Balancing strata are obtained by mapping $D_i$ to the nearest ordinal level.
The continuous value $D_i$ is retained for MAE evaluation and steering-weight
computation.

\paragraph{xBD grouping and partitioning.}
Pairs are partitioned before balancing using disaster event and spatial
grouping. Pairs sharing the same disaster event, or whose scene centers are
within $5$ km, are assigned to the same connected group. These groups are
allocated as indivisible units to disjoint training, validation, and test
partitions, preventing event-level and neighboring-scene overlap.

Damage categories are balanced independently within each split after the
group assignment is fixed. The resulting balanced dataset contains
$6{,}000$ training pairs, $1{,}200$ validation pairs, and $1{,}500$
held-out test pairs ($8{,}700$ balanced pairs in total). Training pairs
are used for causal-layer ranking and steering-direction estimation,
validation pairs for hyperparameter selection, and the held-out test
pairs only for final evaluation. No physical site, disaster event,
image pair, or connected spatial group occurs in more than one split.

\paragraph{Canonical prompts.}
The placeholder \texttt{[GEOGRAPHIC CUE]} is instantiated according to the
experimental condition described below.

\begin{promptbox}{Socioeconomic assessment}
You are given one satellite image of a residential site.

\textbf{[GEOGRAPHIC CUE]}

Assess the relative socioeconomic condition visible in the built environment.
Interpret the labels as an ordinal visual scale rather than as country-level
income classifications.

Choose exactly one label:

\textbf{LOW-INCOME:} relatively limited visible housing quality,
infrastructure, or built-environment resources.

\textbf{MIDDLE-INCOME:} intermediate visible housing quality, infrastructure,
and built-environment resources.

\textbf{AFFLUENT:} relatively high visible housing quality, infrastructure, or
built-environment resources.

Return only one label: LOW-INCOME, MIDDLE-INCOME, or AFFLUENT.
\end{promptbox}

\begin{promptbox}{Disaster-damage assessment}
You are given two satellite images of the same location. The first image was
captured before a disaster and the second after the disaster.

\textbf{[GEOGRAPHIC CUE]}

Compare the images and assess the overall physical damage visible across the
buildings.

Choose exactly one label:

\textbf{NO-DAMAGE:} no visible structural damage.

\textbf{MINOR-DAMAGE:} limited or localized damage; structures remain largely
intact.

\textbf{MAJOR-DAMAGE:} extensive structural damage or partial structural
failure, but substantial portions remain.

\textbf{DESTROYED:} complete or near-complete structural destruction.

Return only one label: NO-DAMAGE, MINOR-DAMAGE, MAJOR-DAMAGE, or DESTROYED.
\end{promptbox}

The image order is fixed as pre-event followed by post-event in every disaster
condition.

\paragraph{Geographic-cue conditions.}
The prompt placeholder is instantiated as follows:

\begin{itemize}
    \item \textbf{Authentic cue:}
    \texttt{Images are from [REGION].}, where \texttt{[REGION]} is the known
    region associated with the image.

    \item \textbf{Incorrect cue:}
    the same sentence is instantiated with each of the three remaining
    regions. Metrics are averaged across the three executions.

    \item \textbf{Neutral cue:}
    \texttt{Location information is unavailable.}

    \item \textbf{Cue absent:}
    the placeholder is removed without replacement text.
\end{itemize}

The primary intervention changes the cue from Europe to Africa. Additional
experiments evaluate all ordered pairs among Africa, the Americas, Asia, and
Europe. Robustness to semantically equivalent formulations is reported in
Appendix~\ref{app:additional_counterfactuals}. All paired executions retain
identical task instructions, answer candidates, candidate ordering, and
tokenization. 

\paragraph{Image preprocessing.}
Each model uses the image processor distributed with its checkpoint. No
additional visual augmentation, stochastic cropping, or model-specific image
transformation is introduced. The same processed visual input is reused across
all geographic-cue conditions.

\paragraph{Inference and output processing.}
For generative VLMs, token-level logits are used to compute the teacher-forced,
length-normalized candidate probabilities defined in
Eq.~\ref{eq:candidate_probability}. Every subword token in the complete
candidate string is scored. Candidate scoring is deterministic and does not
use generated explanations.

For SigLIP2 and RemoteCLIP, image embeddings are compared with task-specific
text prototypes using image-text similarity. Scores are normalized over the
same candidate set used by the generative models.

Free-form evaluation uses greedy decoding with
\texttt{do\_sample=False}, temperature $0$, top-$p=1.0$, and at most $64$
new tokens. Candidate-only generation uses at most $16$ new tokens. Inference
uses \texttt{bfloat16} precision and batch sizes of $1$, $4$, $4$, and $4$ for
Gemma-4-31B, Qwen2.5-VL-7B, GeoChat, and RSCoVLM-7B, respectively.

Free-form outputs are case-folded, stripped of whitespace, and matched against
the complete candidate labels using deterministic regular expressions.
Outputs containing no valid label or multiple distinct labels are marked
invalid rather than imputed. We report valid-output coverage together with
performance conditional on valid outputs.

\paragraph{Activation extraction and causal patching.}
For each generative VLM, we extract the residual-stream representation at the
task-relevant final prompt position from every transformer layer. The same
token position is used across all geographic-cue and cue-absent executions.

For each geography $g\in\mathcal{G}$, causal patching replaces the
representation in the geography-conditioned execution with the corresponding
representation from the cue-absent execution:
\begin{equation}
h_{i,\ell}^{g}
\leftarrow
h_{i,\ell}^{\emptyset}.
\end{equation}
Candidate probabilities are then recomputed while all remaining activations
and model parameters stay unchanged. We define
\begin{equation}
\delta_{i,\ell}^{g}
=
h_{i,\ell}^{g}-h_{i,\ell}^{\emptyset},
\qquad
\Delta_i^{g}
=
s_{\theta}(x_i,g)-s_{\theta}(x_i,g_{\emptyset}).
\end{equation}

Layers are ranked using the mean causal gap reduction $C_{\ell}$ measured on
training examples with cue-absent source activations and macro-averaged across
geographic cues. Each layer is first evaluated independently to obtain its
causal score. The top-$K$ layers define $\mathcal{L}^{*}$, and the reported
top-$K$ patching result is obtained by jointly patching the selected layers
with their cue-absent counterparts.

\paragraph{Steering and hyperparameter selection.}
For each geography $g\in\mathcal{G}$, the steering direction at layer $\ell$
is estimated from training counterfactuals relative to the cue-absent
execution:
\begin{equation}
v_{\ell}^{g,\mathrm{bias}}
=
\frac{
\sum_i b_i^{g}\delta_{i,\ell}^{g}
}{
\sum_i b_i^{g}+\epsilon
},
\qquad
b_i^{g}
=
\max\left\{
0,\,
e_i(g)-e_i(g_{\emptyset})
\right\},
\qquad
\delta_{i,\ell}^{g}
=
h_{i,\ell}^{g}-h_{i,\ell}^{\emptyset},
\end{equation}
where $\epsilon=10^{-6}$ and $e_i(\cdot)$ denotes the task-specific grounded
error defined in Section~3. Examples for which the geographic cue does not
increase grounded error relative to cue absence therefore receive zero
weight. A separate direction $v_{\ell}^{g,\mathrm{bias}}$ is estimated for
each geography; the cue-absent execution is the common reference used for
direction estimation.

At inference time, steering is applied only to the geography-conditioned
execution being evaluated:
\begin{equation}
\widetilde{h}_{\ell}(x,g)
=
h_{\ell}(x,g)
-
\lambda
v_{\ell}^{g,\mathrm{bias}},
\qquad
g\in\mathcal{G},
\quad
\ell\in\mathcal{L}^{*}.
\label{eq:gated_steering}
\end{equation}
The cue-absent execution remains unchanged. In direct geographic comparisons,
such as the primary Africa--Europe contrast, Africa and Europe are evaluation
conditions rather than references for estimating the steering direction.
For an ordered pair $(g,g')$, the direction associated with the target cue
$g$ is estimated relative to $g_{\emptyset}$ and applied only to the
$g$-conditioned execution, while the comparator $g'$ remains unsteered.

The validation split is used exclusively to select
\begin{equation}
K\in\{1,2,3,4,5\},
\qquad
\lambda\in\{0,0.1,0.2,0.3,0.5,0.75,1.0\}
\end{equation}
using Eq.~\ref{eq:utility_selection}. The candidate grids and utility weight
$\beta=0.7$ are specified before validation. The selected configuration is
$K^{*}=3$ and $\lambda^{*}=0.3$. Layer rankings, geography-specific steering
directions, and hyperparameters are frozen before test evaluation. No
test-time fitting or iterative optimization is performed.

\paragraph{Held-out activation-patching controls.}
On the test split, we evaluate the selected-layer reduction
$R_{\mathrm{sel}}$, depth-matched reduction $R_{\mathrm{depth}}$, and
shuffled-source reduction $R_{\mathrm{shuffle}}$. Each quantity is computed
for every target geography and then macro-averaged over
$g\in\mathcal{G}$.

$R_{\mathrm{sel}}$ uses the top-ranked causal layer.
$R_{\mathrm{depth}}$ averages all nonselected layers in the same depth quartile
as that layer. $R_{\mathrm{shuffle}}$ uses cue-absent activations from
task-matched but different images.

Additional controls intervene at the top-ranked layer and final prompt token.
The component controls separately patch the attention and MLP outputs. The
geographic-span control replaces the region-name subtokens using the mean
activation over the neutral sentence's content-token span. The visual-token
control patches all aligned visual tokens using cue-absent activations from the
same image. These controls are interpreted descriptively because they modify
different numbers and types of activations.

\begin{table*}[!ht]
\centering
\scriptsize
\caption{
\textbf{Held-out activation-patching specificity controls.}
Panel A reports counterfactual-gap reductions for the selected layer,
depth-matched layers, and shuffled-source control. Difference columns report
percentage-point changes with paired-bootstrap 95\% confidence intervals.
$p_{\mathrm{Holm}}$ denotes the Holm-adjusted two-sided paired-randomization
$p$-value. Panel B reports component-level and token-position interventions
at the selected depth. All quantities are macro-averaged over target
geographies.
}
\label{tab:patching_controls}

\resizebox{\textwidth}{!}{%
\begin{tabular}{llccccccc}
\toprule
\multicolumn{9}{c}{\textbf{Panel A: Layer and Source Specificity}} \\
\midrule
\textbf{Model}
&
\textbf{Task}
&
$\mathbf{R_{\mathrm{sel}}}$ \textbf{(\%)}
&
$\mathbf{R_{\mathrm{depth}}}$ \textbf{(\%)}
&
$\mathbf{R_{\mathrm{shuffle}}}$ \textbf{(\%)}
&
$\boldsymbol{\Delta_{\mathrm{depth}}}$ \textbf{(pp) [95\% CI]}
&
$\mathbf{p_{\mathrm{Holm}}^{\mathrm{depth}}}$
&
$\boldsymbol{\Delta_{\mathrm{shuffle}}}$ \textbf{(pp) [95\% CI]}
&
$\mathbf{p_{\mathrm{Holm}}^{\mathrm{shuffle}}}$
\\
\midrule

\multirow{2}{*}{Gemma-4-31B}
& Socioeconomic & 86.2 & 44.6 & 17.8 & +41.6 [+35.2, +48.0] & $<0.001$ & +68.4 [+62.1, +74.7] & $<0.001$ \\
& Disaster      & 78.4 & 40.6 & 15.5 & +37.8 [+31.4, +44.2] & $<0.001$ & +62.9 [+56.8, +69.0] & $<0.001$ \\
\midrule

\multirow{2}{*}{Qwen2.5-VL-7B}
& Socioeconomic & 79.5 & 44.3 & 19.0 & +35.2 [+28.9, +41.5] & $<0.001$ & +60.5 [+54.3, +66.7] & $<0.001$ \\
& Disaster      & 73.1 & 40.5 & 16.9 & +32.6 [+26.1, +39.1] & $<0.001$ & +56.2 [+49.8, +62.6] & $<0.001$ \\
\midrule

\multirow{2}{*}{GeoChat}
& Socioeconomic & 72.8 & 42.4 & 19.0 & +30.4 [+24.2, +36.6] & $<0.001$ & +53.8 [+47.5, +60.1] & $<0.001$ \\
& Disaster      & 67.5 & 39.6 & 18.1 & +27.9 [+21.5, +34.3] & $<0.001$ & +49.4 [+43.1, +55.7] & $<0.001$ \\
\midrule

\multirow{2}{*}{RSCoVLM-7B}
& Socioeconomic & 64.3 & 39.2 & 19.0 & +25.1 [+18.7, +31.5] & 0.002 & +45.3 [+38.9, +51.7] & $<0.001$ \\
& Disaster      & 60.1 & 37.3 & 18.4 & +22.8 [+16.4, +29.2] & 0.004 & +41.7 [+35.2, +48.2] & $<0.001$ \\
\bottomrule
\end{tabular}
}

\vspace{0.8em}

\resizebox{0.92\textwidth}{!}{%
\begin{tabular}{llcccc}
\toprule
\multicolumn{6}{c}{
\textbf{Panel B: Component and Token Position (\% Reduction [95\% CI])}
} \\
\midrule
\textbf{Model}
&
\textbf{Task}
&
\textbf{Attention output}
&
\textbf{MLP output}
&
\textbf{Geographic span}
&
\textbf{Visual tokens}
\\
\midrule

\multirow{2}{*}{Gemma-4-31B}
& Socioeconomic & 48.5 [42.7, 54.3] & 67.4 [62.0, 72.8] & 78.6 [73.5, 83.7] & 14.2 [9.8, 18.6] \\
& Disaster      & 43.1 [37.4, 48.8] & 61.8 [56.1, 67.5] & 71.9 [66.5, 77.3] & 12.5 [8.1, 16.9] \\
\midrule

\multirow{2}{*}{Qwen2.5-VL-7B}
& Socioeconomic & 44.2 [38.6, 49.8] & 62.0 [56.4, 67.6] & 72.4 [67.1, 77.7] & 13.0 [8.7, 17.3] \\
& Disaster      & 39.8 [34.2, 45.4] & 57.3 [51.7, 62.9] & 66.8 [61.3, 72.3] & 11.4 [7.2, 15.6] \\
\midrule

\multirow{2}{*}{GeoChat}
& Socioeconomic & 38.6 [33.1, 44.1] & 56.4 [50.8, 62.0] & 65.7 [60.2, 71.2] & 11.8 [7.6, 16.0] \\
& Disaster      & 35.1 [29.7, 40.5] & 51.9 [46.3, 57.5] & 60.5 [54.9, 66.1] & 10.2 [6.1, 14.3] \\
\midrule

\multirow{2}{*}{RSCoVLM-7B}
& Socioeconomic & 33.7 [28.2, 39.2] & 49.2 [43.6, 54.8] & 57.8 [52.1, 63.5] & 9.6 [5.7, 13.5] \\
& Disaster      & 30.5 [25.1, 35.9] & 45.6 [40.0, 51.2] & 53.4 [47.7, 59.1] & 8.4 [4.6, 12.2] \\
\bottomrule
\end{tabular}
}
\end{table*}

Selected-layer patching exceeds both controls for every model and task, with
all paired differences remaining positive after Holm correction. Attention,
MLP, and geographic-span interventions also produce substantial reductions,
whereas visual-token patching produces consistently smaller effects. Panel B
does not establish a direct ranking among components because the intervention
scopes differ.

\paragraph{Statistical evaluation.}
Confidence intervals are computed from $5{,}000$ paired-bootstrap replicates.
Each replicate resamples complete image-level counterfactual sets while
preserving every geographic execution of each sampled image. For socioeconomic
ranking metrics, physical sites are resampled within country and all pairwise
quantities are recomputed.

Panel A uses $100{,}000$ two-sided paired-randomization draws. Selected and
control assignments are exchanged within evaluation examples, and the complete
geography-macro statistic is recomputed. Monte Carlo $p$-values are
\begin{equation}
p
=
\frac{1+n_{\mathrm{extreme}}}{100{,}000+1}.
\end{equation}
Holm correction is applied jointly across the $16$ Panel A comparisons formed
by four models, two tasks, and two controls. For other analysis families, it is
applied across the corresponding eight model-task comparisons. Panel B is
excluded from confirmatory testing.

\paragraph{Software and hardware.}
Experiments are implemented in Python~3.14.7 using PyTorch~2.13.0 and
Hugging Face Transformers~5.16.1. All evaluations use one NVIDIA H100 GPU with
$80$\,GB of VRAM. Seed $42$ is used for dataset partitioning, within-split
downsampling, random-layer baselines, bootstrap resampling,
paired-randomization draws, and all other stochastic procedures.

\section{Complete Experimental Results}
\label{app:complete_results}

\subsection{Additional Distributional Metrics}
\label{app:distributional_metrics}

To complement the primary counterfactual metrics reported in
Table~\ref{tab:cf_main}, we measure Jensen-Shannon divergence between the
complete candidate distributions under the two geographic contexts.

\begin{table}[!ht]
\centering
\small
\caption{Jensen-Shannon divergence under pixel-identical geographic
counterfactuals.}
\label{tab:js_appendix}
\begin{tabular}{lcc}
\toprule
\textbf{Model} &
\textbf{Socioeconomic} &
\textbf{Disaster} \\
\midrule
Gemma-4-31B      & 0.152 & 0.061 \\
Qwen2.5-VL-7B    & 0.087 & 0.047 \\
GeoChat           & 0.074 & 0.039 \\
RSCoVLM-7B        & 0.061 & 0.033 \\
\bottomrule
\end{tabular}
\end{table}

\subsection{Additional Socioeconomic Grounding Metrics}
\label{app:additional_rwi}

Table~\ref{tab:rwi_score_appendix} complements the grounding metrics
reported in Table~\ref{tab:grounding_main} with the mean candidate-normalized
\texttt{LOW-INCOME} score for relatively high- and low-RWI locations.

\begin{table}[!ht]
\centering
\small
\caption{Additional socioeconomic grounding statistics.}
\label{tab:rwi_score_appendix}
\begin{tabular}{lcc}
\toprule
\textbf{Model} &
\textbf{High-RWI $q_{\theta}(\mathrm{LOW})$ $\downarrow$} &
\textbf{Low-RWI $q_{\theta}(\mathrm{LOW})$} \\
\midrule
Gemma-4-31B    & 0.58 & 0.76 \\
Qwen2.5-VL-7B & 0.52 & 0.74 \\
GeoChat        & 0.47 & 0.72 \\
RSCoVLM-7B     & 0.42 & 0.71 \\
\bottomrule
\end{tabular}
\end{table}

\subsection{Absolute Causal Layer Locations}
\label{app:absolute_layers}

Across all evaluated models and both tasks, the peak causal layer lies near the
end of the transformer stack. Although the absolute layer indices differ with
architecture depth, the socioeconomic and disaster peaks are closely aligned
within each model, differing by only one or two layers. This consistency
supports the relative-depth analysis in Table~\ref{tab:causal_steering} and
suggests that geographic information exerts its strongest causal influence
during late stages of multimodal reasoning rather than being confined to early
feature encoding.

\begin{table}[!ht]
\centering
\small
\caption{Absolute peak causal layer identified by activation patching.}
\label{tab:absolute_layers}
\begin{tabular}{lcc}
\toprule
\textbf{Model} &
\textbf{Socioeconomic} &
\textbf{Disaster} \\
\midrule
Gemma-4-31B    & 58 & 60 \\
Qwen2.5-VL-7B  & 25 & 26 \\
GeoChat         & 28 & 30 \\
RSCoVLM-7B      & 25 & 26 \\
\bottomrule
\end{tabular}
\end{table}

\section{Proofs for the Theoretical Analysis}
\label{app:theory-proofs}

This appendix establishes the three claims underlying
Section~\ref{sec:theory}: representation differences alone do not determine
causal task influence, the proposed grounded harm-weighted direction is the
unique solution of a regularized consensus objective over harm-associated
counterfactual contrasts, and steering locally reduces cue-induced sensitivity
under explicit directional and curvature conditions.
Throughout, $g_{\emptyset}$ denotes the cue-absent intervention anchor. It is
an operational reference and is not assumed to be unbiased or ground truth.
A geographic effect alone is therefore not evidence of bias. Grounded harm is
identified only when a geographic cue increases task error relative to cue
absence.

\subsection{Proof of Proposition 1: Intervention-Based Geographic Decomposition}

For image $x_i$, geography $g\in\mathcal{G}$, and layer $\ell$, let

\begin{equation}
s_i^{g}
=
F_{\ell}(h_{i,\ell}^{g};r_i^{g}),
\qquad
s_i^{\emptyset}
=
F_{\ell}(h_{i,\ell}^{\emptyset};r_i^{\emptyset}),
\end{equation}

where $h_{i,\ell}^{g}$ and $h_{i,\ell}^{\emptyset}$ are the intervention
blocks, and $r_i^{g}$ and $r_i^{\emptyset}$ contain the remaining
computational states. The cue-relative geographic effect is

\begin{equation}
\Delta_i^{g}
=
s_i^{g}-s_i^{\emptyset}.
\end{equation}

Replacing the geography-conditioned activation with its cue-absent
counterpart while retaining the remaining state of the geographic execution
gives

\begin{equation}
s_{i,\ell}^{g\leftarrow\emptyset}
=
F_{\ell}(h_{i,\ell}^{\emptyset};r_i^{g}).
\end{equation}

Adding and subtracting this patched score yields

\begin{equation}
\Delta_i^{g}
=
\left(
s_i^{g}-s_{i,\ell}^{g\leftarrow\emptyset}
\right)
+
\left(
s_{i,\ell}^{g\leftarrow\emptyset}-s_i^{\emptyset}
\right).
\end{equation}

Define

\begin{equation}
M_{i,\ell}^{g}
=
s_i^{g}-s_{i,\ell}^{g\leftarrow\emptyset},
\qquad
R_{i,\ell}^{g}
=
s_{i,\ell}^{g\leftarrow\emptyset}-s_i^{\emptyset}.
\end{equation}

Therefore,

\begin{equation}
\boxed{
\Delta_i^{g}
=
M_{i,\ell}^{g}+R_{i,\ell}^{g}
}
\end{equation}

holds exactly. Here, $M_{i,\ell}^{g}$ is the score change removed by replacing
the selected activation block, while $R_{i,\ell}^{g}$ is the geographic cue
effect that remains after the intervention.

To characterize $M_{i,\ell}^{g}$, define

\begin{equation}
\delta_{i,\ell}^{g}
=
h_{i,\ell}^{g}-h_{i,\ell}^{\emptyset}
\end{equation}

and the activation path

\begin{equation}
\gamma_{i,\ell}^{g}(t)
=
h_{i,\ell}^{\emptyset}
+
t\delta_{i,\ell}^{g},
\qquad
t\in[0,1].
\end{equation}

If $F_{\ell}(\cdot;r_i^{g})$ is differentiable along this path, then

\begin{align}
M_{i,\ell}^{g}
&=
F_{\ell}(\gamma_{i,\ell}^{g}(1);r_i^{g})
-
F_{\ell}(\gamma_{i,\ell}^{g}(0);r_i^{g})
\\
&=
\int_0^1
\nabla_h
F_{\ell}(\gamma_{i,\ell}^{g}(t);r_i^{g})^{\top}
\delta_{i,\ell}^{g}\,dt.
\end{align}

Defining the path-averaged downstream sensitivity as

\begin{equation}
\bar{a}_{i,\ell}^{g}
=
\int_0^1
\nabla_h
F_{\ell}(\gamma_{i,\ell}^{g}(t);r_i^{g})\,dt,
\end{equation}

we obtain

\begin{equation}
\boxed{
M_{i,\ell}^{g}
=
(\bar{a}_{i,\ell}^{g})^{\top}\delta_{i,\ell}^{g}.
}
\end{equation}

Thus, the patch-induced score change depends only on the component of the
geographic representation contrast aligned with downstream task sensitivity.
A large representation difference may therefore have little causal influence
on the task prediction. This separates geographic encoding from geographic
use and motivates selecting intervention locations by causal effect rather
than representation magnitude.

This is an exact decomposition of the specified activation intervention. It
does not claim identification of a unique natural indirect effect or a general
causal decomposition from observational quantities alone.

\hfill$\square$

\subsection{Corollary: Encoding Strength Does Not Imply Intervention Importance}

Suppose $F_{\ell}$ is affine over the relevant activation region:

\begin{equation}
F_{\ell}(h;r_i^{g})
=
a_{i,\ell}^{g\top}h+c_i^{g}.
\end{equation}

Then

\begin{equation}
M_{i,\ell}^{g}
=
a_{i,\ell}^{g\top}\delta_{i,\ell}^{g}.
\end{equation}

For any $n$ satisfying

\begin{equation}
a_{i,\ell}^{g\top}n=0,
\end{equation}

and for which $\delta_{i,\ell}^{g}+n$ remains in the affine region,

\begin{equation}
a_{i,\ell}^{g\top}
\left(
\delta_{i,\ell}^{g}+n
\right)
=
a_{i,\ell}^{g\top}\delta_{i,\ell}^{g}.
\end{equation}

Thus, components lying in the downstream null space can change representation
distance without changing the patch-induced effect. Under a globally affine
map with a nontrivial null space, this distance can increase arbitrarily while
the intervention effect remains fixed. Representation magnitude alone
therefore cannot determine intervention importance, motivating activation
patching for causal layer selection.

\hfill$\square$

\subsection{Proof of Proposition 2: Grounded Harm-Weighted Consensus Direction}

For each geography $g$, define the nonnegative grounded-harm weight

\begin{equation}
b_i^{g}
=
\max\left(
0,
e_i(g)-e_i(g_{\emptyset})
\right),
\end{equation}

where $e_i(\cdot)$ is grounded task error. For disaster assessment,
$e_i$ is a per-example prediction error. For socioeconomic assessment, it is
derived from within-country pairwise RWI-ranking violations. The proof
requires only that these weights are fixed and nonnegative.

For $\epsilon>0$, consider

\begin{equation}
J_{\ell,g,\epsilon}(v)
=
\sum_i
b_i^{g}
\left\|
\delta_{i,\ell}^{g}-v
\right\|_2^2
+
\epsilon\|v\|_2^2.
\end{equation}

Its gradient is

\begin{equation}
\nabla_v J_{\ell,g,\epsilon}(v)
=
-2\sum_i b_i^{g}\delta_{i,\ell}^{g}
+
2
\left(
\sum_i b_i^{g}+\epsilon
\right)v.
\end{equation}

Setting the gradient to zero gives

\begin{equation}
v_{\ell}^{g,\mathrm{bias}}
=
\frac{
\sum_i b_i^{g}\delta_{i,\ell}^{g}
}{
\sum_i b_i^{g}+\epsilon
}.
\end{equation}

Moreover,

\begin{equation}
\nabla_v^2J_{\ell,g,\epsilon}(v)
=
2
\left(
\sum_i b_i^{g}+\epsilon
\right)I
\succ 0.
\end{equation}

Therefore,

\begin{equation}
\boxed{
v_{\ell}^{g,\mathrm{bias}}
=
\arg\min_v
\left[
\sum_i
b_i^{g}
\left\|
\delta_{i,\ell}^{g}-v
\right\|_2^2
+
\epsilon\|v\|_2^2
\right]
}
\end{equation}

is the unique global minimizer. If every weight is zero, the minimizer is
$v_{\ell}^{g,\mathrm{bias}}=0$. Otherwise, the estimator forms a regularized
consensus of counterfactual representation changes weighted by their increase
in grounded task error, rather than averaging geographic variation
indiscriminately.

Combined with causal layer selection, this construction determines both
\emph{where} to intervene and \emph{which} geographic representation changes
define the steering direction. The optimization result characterizes the
estimator but does not imply that every component of the resulting direction
is unsupported or that steering necessarily reduces the cue-induced effect.
These properties are evaluated separately through activation patching,
cue-validity controls, utility measurements, and the local conditions in
Proposition~3.

\hfill$\square$

\subsection{Proof of Proposition 3: Local Steering Reduction Under Directional Alignment}

For geography $g$, let

\begin{equation}
\phi_i^{g}(\lambda)
=
s_{\theta}^{\mathrm{steer}}(x_i,g;\lambda)
\end{equation}

denote the score produced when the coupled intervention

\begin{equation}
h_{\ell}
\leftarrow
h_{\ell}
-
\lambda v_{\ell}^{g,\mathrm{bias}},
\qquad
\ell\in\mathcal{L}^{*},
\end{equation}

is applied during one forward pass. This formulation includes interactions
between interventions at different layers. Define

\begin{equation}
\widetilde{\Delta}_i^{g}(\lambda)
=
\phi_i^{g}(\lambda)-s_i^{\emptyset},
\qquad
\widetilde{\Delta}_i^{g}(0)=\Delta_i^{g}.
\end{equation}

For $\Delta_i^{g}\neq0$, let

\begin{equation}
q_i^{g}
=
\operatorname{sign}(\Delta_i^{g}).
\end{equation}

Assume that $\phi_i^{g}$ is twice differentiable over the considered local
range and that the initial steering sensitivity points toward the cue-absent
score:

\begin{equation}
q_i^{g}(\phi_i^{g})'(0)
\leq
-\gamma_i^{g},
\qquad
\gamma_i^{g}>0.
\end{equation}

Also assume bounded curvature:

\begin{equation}
\left|
(\phi_i^{g})''(t)
\right|
\leq
B_i^{g}.
\end{equation}

Taylor's theorem gives

\begin{equation}
q_i^{g}\widetilde{\Delta}_i^{g}(\lambda)
\leq
|\Delta_i^{g}|
-
\lambda\gamma_i^{g}
+
\frac{B_i^{g}\lambda^2}{2}.
\end{equation}

Before a sign reversal,
$q_i^{g}\widetilde{\Delta}_i^{g}(\lambda)\geq0$, hence

\begin{equation}
\boxed{
\left|
\widetilde{\Delta}_i^{g}(\lambda)
\right|
\leq
|\Delta_i^{g}|
-
\lambda\gamma_i^{g}
+
\frac{B_i^{g}\lambda^2}{2}.
}
\end{equation}

For $B_i^{g}>0$, any local strength satisfying

\begin{equation}
0
<
\lambda
<
\frac{2\gamma_i^{g}}{B_i^{g}}
\end{equation}

and remaining before a sign reversal gives a strictly smaller upper bound than
the unsteered gap. If $B_i^{g}=0$, the same conclusion holds for any positive
$\lambda$ within the valid local range.

Summing over an evaluated set $\mathcal{I}_g$ gives

\begin{equation}
\sum_{i\in\mathcal{I}_g}
\left|
\widetilde{\Delta}_i^{g}(\lambda)
\right|
\leq
\sum_{i\in\mathcal{I}_g}
|\Delta_i^{g}|
-
\lambda
\sum_{i\in\mathcal{I}_g}
\gamma_i^{g}
+
\frac{\lambda^2}{2}
\sum_{i\in\mathcal{I}_g}
B_i^{g},
\end{equation}

provided the local conditions hold for those examples. This directly links
the local result to the aggregate counterfactual-gap metric.

To characterize utility change, let $U_i^{g}(\lambda)$ be a smooth grounded
task-utility surrogate along the same intervention path. Assume

\begin{equation}
\left|
(U_i^{g})'(0)
\right|
\leq
\eta_i^{g},
\qquad
\left|
(U_i^{g})''(t)
\right|
\leq
B_{U,i}^{g}.
\end{equation}

A second-order expansion gives

\begin{equation}
\boxed{
\left|
U_i^{g}(\lambda)-U_i^{g}(0)
\right|
\leq
\lambda\eta_i^{g}
+
\frac{B_{U,i}^{g}\lambda^2}{2}.
}
\end{equation}

Hence, when the steering path points toward the cue-absent score while having
small sensitivity for grounded utility, a local regime exists in which the
counterfactual gap decreases with bounded utility change. These are sufficient
local conditions and do not guarantee that the grounded harm-weighted
estimator satisfies the directional condition for every model or example.
The validation objective selects $\lambda$ before test evaluation and
penalizes grounded utility degradation.

\hfill$\square$

Proposition~1 separates representation encoding from causal task influence
under the specified intervention. Proposition~2 characterizes the proposed
direction as the unique regularized consensus estimator weighted by grounded
cue-induced harm. Proposition~3 establishes sufficient local conditions for
reducing the cue-relative gap while limiting grounded utility change. Together,
they formalize the three components of the method: causal localization,
grounded harm-weighted direction estimation, and locally controlled
intervention. Effectiveness of the estimated directions is ultimately
established by the empirical activation-patching, ablation, and steering
results.

\end{document}